\documentclass[11pt]{article}
\usepackage[margin=1in]{geometry}
\usepackage{amsmath,amssymb,amsthm,mathtools}
\usepackage{booktabs}
\usepackage{graphicx}
\usepackage{microtype}
\usepackage{xcolor}
\usepackage[colorlinks=true,hypertexnames=false,linkcolor=blue!55!black,citecolor=blue!55!black,urlcolor=blue!55!black]{hyperref}
\allowdisplaybreaks

\newcommand{\stmt}[1]{\par\medskip\noindent\textbf{#1}\ }
\newcommand{\para}[1]{\par\smallskip\noindent\textbf{#1}\ }

\title{Complexity as Change Cost: A Unified Software Complexity Model and the
Solvability Boundary of AI Coding Agents\\[1ex]
\large With Derivations for Data Modeling and Continuous Improvement under Continuous Delivery}
\author{Yun Wang\\[0.3ex]
XGD\\[0.3ex]
\texttt{wangyun@xgd.com}}
\date{November 25, 2026}

\begin{document}
\maketitle

\begin{abstract}
\para{Problem.} Software complexity research has long been split along ontological lines: the measurement tradition (McCabe, Halstead, CK) treats complexity as an intrinsic property of code; the conceptual tradition (Brooks, Moseley \& Marks, Lehman) locates it in the problem domain and the state space; the cognitive tradition (Sweller, Ousterhout, Peitek) anchors it in working memory; the structural tradition (DSM, modularity, change entropy) regards it as a measure of a graph. Each is individually effective; they are mutually incommensurable. Two consequences follow for practice. First, measurement indicators are treated as goals in themselves, although large-scale empirical studies have shown their validity to be weak---of 62 object-oriented metrics, only 26 exhibit generalizable threshold effects, and at high complexity values understandability becomes unpredictable. Second, facing AI coding agents, the industry cannot answer a key question: \emph{which code should be handed to agents, and which should not}.

\para{Method.} This paper proposes a software complexity model with \textbf{change cost as the unified currency} (Unified Software Complexity Model as Change Cost, USCM-CC). Its core definition: complexity is the expected cost of completing a typical change, relative to a change distribution $\Delta$ and an architectural partitioning $P$, composed of five components---locate, model, write, verify, and ripple. This definition gives the Brooks essential/accidental dichotomy its first operational formalization: essential complexity is defined as the infimum of change cost over all feasible architectural partitions, and accidental complexity as the difference. The model parameterizes complexity by four measurable axes---size, coupling, semantics, and change distribution---and proves that layering, the modular monolith, microservices, and DDD are special cases of one graph-partitioning problem under different constraint sets, differing only in which term of the boundary-crossing cost function is charged. The model further extracts function-level invariants---the interface participation count $N$ and the call depth $D$---as first-principles metrics common to monoliths, microservices, and cloud-native architectures, so that the complexity of ``the same feature'' can be compared across paradigms; it adds two observables, the implementation dispersion $\Phi$ and the change modification-set overlap $\Theta$, characterizing respectively how widely a feature's implementation is scattered and how concurrent changes collide on hot modules, with their quality consequences (per-change decay and serialization) proposed as mechanism hypotheses awaiting calibration. From the maintenance-decision perspective, the model introduces the option space of placements $\Omega$, the placement-debt recurrence (Eqs.~(49)--(50)), and dynamic cohesion $\Gamma(\cdot,t)$ (Proposition~12: interface contracts depress unit cost, while the cost floor is set by cohesion; the relation of its measurable proxies to $N$, $D$, and $\Phi$ is premised on an independently valid measurement of $\Gamma$), and proves that the number of touched modules $|\mathrm{Mod}|$ raises acceptance cost $V$ superlinearly (Proposition~13). The model then grades changes by the design surface they touch---plain code, persistent-data schema, and data pipeline (the change level in Definition~2)---and introduces, at the requirement level, the design-surface count and a surface budget banded by level: the level determines how many surfaces a requirement must touch, not how long each surface takes.

\para{Derivations.} In the data-modeling direction, the paper gives three provable propositions: (i) integrity constraints reduce data complexity by reducing the information content of the space of legal instances---constraints are negentropy; (ii) aggregate boundaries reduce the cost of verifying cross-aggregate invariants from multiplication to addition (the two structures are indistinguishable when understanding is priced logarithmically; the theorem holds under exhaustive or formal-verification pricing)---giving the DDD rule ``one transaction modifies one aggregate'' (Vernon's first rule) a quantitative complexity-theoretic justification, while precisely locating the price of Saga: the consistency window is a reintroduced coupling term, merely projected onto the time dimension; (iii) extending the model to data-warehouse pipelines, the ripple of a pipeline change consists of downstream derived tasks, backfills of historical partitions, and reconciliation with consumers, and its verification is externalized to the scheduler and therefore cannot be settled before the change is delivered (Proposition~14).

\para{Empirics.} The structural quantities were calibrated methodologically on an institution-internal business system (34 repositories) and six Apache open-source projects (19 fittable repositories in total). The direction that $N$ is non-increasing in $\Gamma$ is entailed by the definition; the empirical increment lies in magnitude and form---fit strength exhibits a two-ecosystem stratification between business systems and open-source middleware, vanishes when replaced by a measurement independent of the module distribution, and the test of Eq.~(51) is premised on an independently valid measurement of $\Gamma$; the upstream of $\Phi$ is dominated by feature size. The confirmable positive result is the \textbf{placement regime law}: dispersion as a probability event is predicted by change count and author concentration (cross-validated AUC median 0.62; leave-one-repository-out transfer 0.63), and the ex-ante guardrail derived from it (using only pre-merge information) replicated its alarm precision on two systems that never participated in fitting (flagged placements ended up heavily dispersed 1.88 and 1.87 times as often as unflagged ones), and transferred to a data-warehouse script repository with no service code at all the frozen coefficients keep the direction of both (cold-transfer AUC 0.67). Conversely, the feature-level ``dispersion $\to$ defect rate'' association was a null result under three instruments; we report this honestly as a boundary of applicability. In the data-modeling and change-grading direction, readings from a multi-system requirement pool (6,990 leaf cards) and from a data-platform script repository at the authors' institution support two directional conclusions: schema changes are expensive in verification and release, pipeline changes in waiting and ripple; and the difficulty of data pipelines lies not in layering but in the depth of same-layer chaining compounded by multiple copies of the same logic (four nominal layers, an actual longest chain of 15 hops, 12 of them same-layer; counted by merges, more than half of the dispersed requirements merely copy the same tables to several engines)---this evidence comes from a single institution and is used for direction and order of magnitude only. The operational commitment is: \textbf{directions and orderings extrapolate across systems; magnitudes do not}, and deployment requires the two-tier calibration of a pooled prior plus local refitting. The analysis pipeline for the open-source corpus is released with the companion artifact; the internal corpus cannot be published, and its anonymized aggregate statistics will follow in a later version.

\para{Solvability.} Profiling agent capabilities (effective context $W_{\mathrm{eff}}$, per-step reliability $p$, retrieval hit rate $q$, executable verification coverage $a$), solvability reduces to three hard constraints: the context constraint, the reliability constraint, and the verification constraint. Back-inferring from the chained success rate $R = p^n \ge R_{\min}$ calibrates the per-step reliability from public benchmarks at $p \approx 0.83$ (early 2025) rising to $0.965$ (2026); correspondingly, the number of serial steps supportable at half end-to-end success expands from about 4 to about 20, but at the ninety-percent bar it never exceeds 3 steps. This back-inference is layer-by-layer compatible with the measured cliffs of SWE-bench-Live (48\% for single files under 5 lines; below 10\% for three or more files or over 100 lines; zero for seven or more files)---the only anchor comes from the point estimate of the first layer, while the other two layers respectively supply an upper bound and a non-refuting reading (stratum sample sizes undisclosed; see Section~\ref{subsec:calibration})---indicating that the ``capability cliff'' is explained by reliability compounding rather than being engineering folklore independent of the model.

\para{Conclusions.} This yields a four-strata partition of complexity ($\Lambda_1$ local, $\Lambda_2$ module, $\Lambda_3$ system, $\Lambda_4$ evolution) with per-stratum agent configuration, verification strategy, and five operable complexity-reduction operators (split, decouple, specify, narrow, freeze). For continuous delivery, the model gives the complexity dynamics equation $\mathrm{d}C/\mathrm{d}t = \sum \Delta C(\delta) - \mu W_{\mathrm{maint}}$, and with it explains a counterintuitive industrial phenomenon (readings from vendor telemetry, grade-C evidence per Section~\ref{subsec:method-evidence}): AI simultaneously raises change frequency and lowers the complexity increment per change while suppressing maintenance work (GitClear: refactoring share fell from 25\% to 3.8\%; cross-file calls down 35\%), so the system drifts toward ``locally simpler, globally more coupled''---not declining code quality, but a failing complexity-repayment mechanism. At the deployment level, these structural quantities provide calibrated trigger signals---ex-ante guardrails and local quantile budgets---for allocating the attention of human reviewers and coding agents; they measure \textbf{change-organization risk} (placement risk and synchronization cost), not defect rates. The paper closes with executable designs for a complexity budget, a fitness function, and a review triage protocol.

\par\medskip\noindent\textbf{Keywords:} software complexity; change cost; architectural paradigms; domain-driven design; data modeling; AI coding agents; continuous delivery; solvability boundary

\end{abstract}

\section{Introduction}\label{sec:intro}

\subsection{A Definition Suspended for Forty Years}\label{subsec:definition-problem}

When McCabe gave us cyclomatic complexity in 1976, the problem he solved was testability: the cyclomatic number of a program's control-flow graph equals the number of linearly independent paths, and hence a lower bound on the test cases needed for branch coverage~\cite{b1}. The definition is crisp, computable, and automatable; so it was toolified, written into standards, and used as a quality gate. But it does not answer ``why is software hard.''

Brooks gave another answer in 1986: the difficulty of software comes from four properties---complexity, conformity, changeability, and invisibility---and complexity among them is essential, because ``from complexity comes the difficulty of enumerating, much less understanding, all the possible states of the program; from that comes its unreliability''~\cite{b7}. Twenty years later, Moseley and Marks accepted the dichotomy but rejected its conclusion: the primary source of complexity is not the problem itself but \textbf{the handling of mutable state}, and ``every bit of state doubles the total number of possible states''~\cite{b9}. They argued that a substantial share of what Brooks classified as essential is accidental complexity removable by eliminating mutable state.

In 2018 Ousterhout gave a third answer: complexity lies in the eye of the reader, has only two root causes---dependencies and obscurity---and accumulates ``a little at a time''~\cite{b10}. The same year Campbell promoted cognitive complexity in industry, starting from the claim that cyclomatic complexity is ``unsatisfactory in its underlying mathematical model as a measure of understandability''~\cite{b4}; but independent replications found no decisive advantage of cognitive complexity over cyclomatic complexity~\cite{b15}.

The three answers do not contradict one another; they describe projections of the same phenomenon onto different levels. The problem is that engineering practice never accepted this layering, taking the most easily computed layer (structural counting) for the whole. The price is documented by large-sample studies: Mei et al.'s meta-analysis of 65 Java projects and 3,268 releases shows that of 62 object-oriented metrics only 26 exhibit genuine threshold effects~\cite{b26}; Peitek et al.'s fMRI experiments found that what actually drives brain activity is the textual size and vocabulary of the code, not McCabe-style path counts~\cite{b16}; and Esposito et al.'s study of 216 developers across 12 complexity-graded Java classes sharpened the point: low complexity values do indicate good understandability, but \textbf{once any metric runs high, understandability becomes unpredictable}~\cite{b27}.

That is, metrics have discriminative power on the ``good'' side and lose it on the ``bad'' side---precisely the opposite of what a gate needs.

\subsection{A New Source of Pressure: The Executor Is No Longer the Only Kind}\label{subsec:new-pressure}

Since 2023, coding agents have pushed this question from academic debate to engineering decision. Benchmark scores rose from single digits to above eighty percent within two years, yet in the same period three mutually contradictory bodies of evidence appeared: GitHub's randomized controlled experiment measured tasks completed 55.8\% faster~\cite{b43}; the Microsoft--Accenture field experiment across 4,867 developers measured 26.08\% more tasks completed~\cite{b44}; while METR's crossover-design RCT, on 16 senior maintainers and 246 real issues, found that \textbf{using AI made them 19\% slower}, with developers predicting a 24\% speedup ex ante and still self-reporting 20\% faster ex post~\cite{b45}.

The three numbers do not conflict because they measure three different quantities: one-shot completion time of a single self-contained task, tasks completed per unit time, and the wall-clock time for an expert to deliver a real issue end to end in their own mature repository. What needs explaining is the third case---why, in the most valuable setting, the tool becomes a burden.

SWE-bench-Live offers a clue. Continuously ingesting fresh issues through an automated pipeline to resist contamination, the benchmark reports a staircase of readings across the full difficulty spectrum: patches confined to a single file and fewer than 5 lines are solved nearly half the time (48\%); once a change touches three or more files or exceeds 100 lines, success drops below 10\%; patches touching seven or more files succeed \textbf{not once}. Repository size forms another cliff: projects under 100 files and 20 KLOC often exceed 20\% success, while projects over 500 files rarely reach 5\%~\cite{b46}. The same system (OpenHands + Claude 3.7 Sonnet) scores 43.20\% on the static SWE-bench Verified but only 19.25\% on Live.

This is not a smooth declining curve but a three-step staircase. The step positions (1 file / 3 files / 7 files / 500 files) are exactly the intuitive notches of ``how big is this change.'' Our first claim: these steps are not incidental deficits of model capability but \textbf{the arithmetic consequence of serial reliability compounding}; our second claim: they can be uniformly explained by a complexity model with change cost as its currency, and used to demarcate the solvability boundary of agents.

\subsection{Research Questions and Contributions}\label{subsec:rq-contributions}

The paper answers four questions.

\textbf{RQ1 (Unification).} Can one model make the measurement, conceptual, cognitive, and structural traditions projections of the same object, and make layering, the monolith, microservices, and DDD solutions of the same optimization problem under different constraints?

\textbf{RQ2 (Derivation).} Along the data-modeling dimension, can the model yield testable propositions---in particular, explaining the economics of the aggregate rules and of normalization in domain-driven design? Once changes are graded by the design surface they touch, can the model say where the cost of each grade falls, and extend to data-warehouse pipelines?

\textbf{RQ3 (Solving).} Given complexity, can we decide whether a class of changes falls inside the solvable region of current agents; and if not, give operators that pull the task back inside?

\textbf{RQ4 (Evolution).} Under continuous delivery, how does complexity evolve over time; which terms of the equation does the introduction of AI change, and with what mechanism should they be compensated?

Corresponding contributions:

\begin{enumerate}
\item \textbf{Definition.} Defining complexity as expected change cost operationalizes the essential/accidental dichotomy (essential complexity = the infimum of change cost over all feasible partitions). The definition also converts ``architecture comparison'' from a value judgment into comparing objective values under the same constraint set.
\item \textbf{Decomposition.} A five-component cost structure (locate, model, write, verify, ripple) with four parameters (size, coupling, semantics, change distribution), plus paradigm-universal function-level metrics---interface participation count $N$ and call depth $D$, covering ``the number of interfaces a feature needs'' and ``call-chain/module-package depth'' across monoliths, microservices, and cloud-native architectures---and two additional factors, implementation dispersion $\Phi$ and change modification-set overlap $\Theta$, characterizing from the feature level and the concurrency level, respectively, ``per-change quality decay caused by a feature scattered across sites'' and ``conflicts and serialization caused by changes colliding on modules''; a maintenance-decision view is further introduced---the option space of placements $\Omega$, the placement-debt recurrence (each correction forced to carry the old debt), and dynamic cohesion $\Gamma$---showing that contracts lower depth but cohesion is the fundamental driver, and that the number of touched modules raises acceptance cost superlinearly; each component is mapped to existing metrics (PC, DL, modularity, change entropy, cognitive complexity, CK's RFC/CBO, LCOM), showing the latter are proxies rather than competitors of the former.
\item \textbf{Lower-bound invariance.} We prove that no architectural transformation lowers the essential-complexity lower bound---paradigms do not eliminate complexity but shift it among components, over time, and among bearers; only the accidental share is removable (the objects of the Table~\ref{tab:operators} operators); we derive an inverse relation between boundary hardness and reversibility, giving a criterion for ``when to extract a service from a modular monolith.''
\item \textbf{Data-modeling derivations.} Constraints are negentropy; an aggregate boundary turns the state space from a Cartesian product into a direct sum (cost from multiplication to addition); whence a precise location of the price of Saga and a dimension-product formula for schema-evolution complexity.
\item \textbf{Grading changes by design surface.} Changes are graded by the artifacts they touch into plain code, persistent-data schema, and data pipeline (the change level in Definition~2; a single label, the highest wins). The grades differ in \emph{who decides consistency}: the compiler and tests; the coexistence of old and new code with old and new data; or the lineage downstream and reconciliation. From this we obtain the requirement-level design-surface count and a surface budget banded by level (Definition~17), a stratum floor by level $\times$ compatibility direction (Table~\ref{tab:level-compat}), and the verification-externalization proposition for pipeline changes (Proposition~14). Readings from an institution-internal corpus support one directional conclusion: the level determines how many surfaces a requirement must touch, not how long each surface takes.
\item \textbf{A solvability theory.} Three hard constraints and a solvability decision theorem; per-step reliability back-inferred from public benchmarks at $p \approx 0.83$ (early 2025) rising to $0.965$ (2026), layer-by-layer compatible with the measured cliffs (for the anchoring circularity see item~1 of Section~\ref{subsec:limitations}); four complexity strata and five complexity-reduction operators.
\item \textbf{Dynamics.} $\mathrm{d}C/\mathrm{d}t = \sum \Delta C(\delta) - \mu W_{\mathrm{maint}}$; with it we explain the AI-era pattern of ``locally simpler, globally more coupled,'' and give designs for a complexity budget, a fitness function, and a review triage protocol.
\end{enumerate}

\subsection{Method and Evidence Grading}\label{subsec:method-evidence}

This is a study combining theoretical construction with empirical calibration. The model part is axiomatic: we first declare the ontological stance and the axioms, then definitions, propositions, and proofs, and finally align with the literature. The calibration part uses only three kinds of sources: peer-reviewed papers, official benchmark sites, and methodologically transparent longitudinal datasets. Industrial reports (vendor self-measurements, developer surveys) are marked as weak evidence. Circulating figures that cannot be traced to primary research (e.g., ``42\% of organizations merge their microservices back,'' ``debugging microservices takes 35\% longer'') are excluded outright and documented in the appendix.

Evidence throughout the paper is graded: \textbf{A} for large-sample longitudinal studies or multi-source replications; \textbf{B} for single large-scale surveys or multi-case studies; \textbf{C} for single cases, vendor self-measurements, or expert assertions.

A \textbf{calibration population} must also be declared: the above evidence standards pull the calibration sample toward high-quality, long-lived open-source systems---they are the \emph{upper bound} of engineering quality, whereas the complexity phenomena this model targets (technical debt, placement debt, cohesion drift) concentrate precisely in ordinary, debt-laden business systems that cannot be published. The two must not be conflated: parameters calibrated on upper-bound systems (N$_{\mathrm{spread}}$, decay coefficient $d$, $c_{\mathrm{hop}}$, governance baselines, etc.) systematically underestimate change costs for debt-laden systems. Our calibration stance is therefore a \textbf{two-tier architecture}: public data supply priors and lower bounds for the parameters; operational calibration must be completed on the deployed system's own telemetry (version history, change records, tracing data)---hence the per-system calibration of Eq.~(51) is not an expedient but a methodological requirement. The placement regime law coefficients reported in Section~\ref{subsec:limitations} are the first instance of this architecture: the pooled coefficients serve as the cross-system prior (leave-one-repository-out transfer AUC 0.63), and the deploying system refits monthly on its own data.

The evidence for change grading (the change level in Definition~2) comes from two further internal corpora, whose character must be stated first. One is a multi-system shared requirement pool of the authors' institution: 12,848 requirements, 2,885 parent requirements, and 6,990 leaf cards since 2024, with complete stage timelines (review completed, submitted for test, test completed, released) but an effort field filled in only 3\% of the time, so that cost is read from the stage timelines. The other is the script repository of the institution's data platform: 4,115 commits, 1,665 deployment scripts archived by requirement, covering 378 requirements; its 1,226 mainline merges (2023--2026) are analysed separately at the merge level (Section~\ref{subsec:data-lineage} and Section~\ref{subsec:limitations}, item 5 (ix)). Both samples are large, but the process, toolchain, and layering conventions are those of one organization; under the grading above they are \textbf{single-institution evidence}, no higher than B, used only to establish direction and order of magnitude, with thresholds to be recalibrated by each team against its own distribution. Roles and levels are decided by rules (role markers in card titles; content scans of scripts and entities), without systematic human annotation; every number can be recomputed with the companion analysis pipeline, while the corpora themselves cannot be published.

That change cost lacks a unified currency is not only a literature gap but an explicit pain point of systems practice. The capacity domain has a natural currency (CPU cores): Uber's failover architecture~\cite{b75} used four years of production-failure telemetry to replace uniform disaster-recovery quotas with grading by business criticality, reclaiming roughly a million cores from a baseline of about four million in eleven months (average utilization 20\%$\to$31\%); yet the same study explicitly concedes that this reliability--efficiency trade-off \textbf{has no complete ledger}---the deferral and restart costs of batch jobs evicted to free capacity were not accounted for, and the cleanup of inter-service dependencies was recalled as engineering that ``should have come first, but takes years.'' The capacity domain can count cores; the structure-and-dependency domain has no currency to convert into: which dependencies deserve protection and which placements deserve repayment can only be compared after being converted back into change cost---this is precisely the practical motivation for taking change cost as the unified currency (the five components of Eq.~(1)). (This example is a single-case industrial study, grade C in our grading, used only as motivation and contrast, not in calibration.)

\section{Related Work and the Gap}\label{sec:related}

\subsection{Four Traditions and Four Ontologies}\label{subsec:four-traditions}

The \textbf{measurement tradition} treats complexity as an intrinsic property of code. McCabe's cyclomatic number $M = E - N + 2P$ characterizes linearly independent paths through the control-flow graph~\cite{b1}; Halstead derived volume, difficulty, and effort from four base quantities of operators and operands, aiming not at complexity but at ``software physics''~\cite{b2}; Chidamber and Kemerer, building on Bunge's ontology, proposed six class-level metrics that became the most-cited object-oriented metric suite~\cite{b3}. The shared assumption: complexity can be counted statically, and the count correlates monotonically with maintenance cost. Fenton and Neil's critique of this assumption still stands---most prediction models ``model only a portion of the problem and are badly mis-specified''~\cite{b6}.

The \textbf{conceptual tradition} treats complexity as a property of the problem domain and the state space. Brooks's essential/accidental dichotomy~\cite{b7,b8}, Moseley and Marks's state-space argument~\cite{b9}, and Lehman's laws of evolution~\cite{b11} all belong here. The most formally valuable formulation is Moseley and Marks's: $n$ boolean mutable state bits correspond to $2^n$ possible states, and the lower bound on the cost of understanding, testing, and reasoning grows exponentially in $n$. This is the only proposition independently accepted by all three camps---Brooks himself tied complexity to state count, and Lehman's second law is its projection onto the time axis.

The \textbf{cognitive tradition} anchors complexity in working memory. Sweller's tripartite cognitive load (intrinsic, extraneous, germane) is structurally isomorphic to Brooks's dichotomy and is the interface through which cognitive-science vocabulary entered software-complexity ontology~\cite{b13}. Siegmund et al.'s fMRI studies first provided neural-imaging support for ``understanding = language processing + working memory + attention''~\cite{b14}; Peitek et al.'s 2020 larger-sample replication confirmed stable activation in language and working-memory areas~\cite{b12}; their 2021 study delivered the most adverse evidence for existing metrics: metrics explain cognitive activity only ``to a limited extent,'' with textual size and vocabulary doing the real work~\cite{b16}. Ousterhout's contribution was to engineer this tradition: complexity = dependencies + obscurity, its increments weighted by developer time~\cite{b10}.

The \textbf{structural tradition} treats complexity as a measure of a graph. Steward's design structure matrix remains the only representation that applies uniformly to code, tasks, and organizations~\cite{b17,b18}; Martin's I/A/D turned ``good architecture'' into matching dependency direction against abstraction level~\cite{b19}; MacCormack et al.'s propagation cost (PC) quantified ``what fraction of the system a single change can reach,'' with the Mozilla before/after contrast of 17.35\% $\to$ 2.78\%~\cite{b20}; Mo et al.'s decoupling level (DL) measures the converse---how many modules can be independently replaced~\cite{b21}; Hassan moved complexity from code to the change process, measuring the dispersion of changes across files with Shannon entropy~\cite{b22}.

The four traditions answer ``where does complexity live'' with: in the code, in the problem, in the head, in the graph. Their disagreement is not about who is right but about \textbf{the word ``complexity'' being used at four levels}: computational complexity (Turing-machine resources, largely irrelevant to software engineering), structural complexity (measurable, weakly-to-moderately correlated with maintenance cost), cognitive complexity (requiring experimental measurement), evolutionary complexity (estimable from version history).

Orthogonal to the four traditions yet sharing with this paper ``change'' as its object are three lines of work on \textbf{which artifacts a change lands on}. The first is the taxonomy of software change: Buckley et al.\ organize changes by mechanism rather than purpose, and their ``change object'' dimension comprises the artifact changed, its granularity, and its impact~\cite{b81}; the change level of Section~\ref{subsec:definitions} (plain code / persistent-data schema / data pipeline) is a special case of that dimension decidable directly from the artifacts. The second is the co-evolution of schema and code: Qiu et al.'s analysis of ten open-source database applications and more than 160,000 revisions shows that schema changes induce substantial code modification, and that about four fifths of schema changes concentrate on a fifth to a third of the tables~\cite{b82}---the schema-evolution cost of Section~\ref{sec:data} (Eq.~\eqref{eq:21}) is therefore not an isolated database problem but a change cost that propagates along readers and writers. The third is change governance on data pipelines: data-quality verification has there been cast as declarative checks executed automatically at pipeline scale~\cite{b83}, and data contracts distinguish breaking from non-breaking changes by version and place responsibility for compatibility on the data provider~\cite{b84}; these works supply means of detection and protection, but ``where the cost of a pipeline change falls'' still lacks an analysis in the currency of change cost. Section~\ref{subsec:data-lineage} takes a first step.

\subsection{The Genealogy of Architectural Paradigms and Their Common Structure}\label{subsec:paradigm-genealogy}

Layering, the monolith, microservices, and DDD are often discussed side by side, but they do not sit at the same abstraction level. Dijkstra's THE system degraded global correctness proofs to per-layer induction through unidirectional inter-layer dependencies~\cite{b29}; Parnas gave the true criterion of modular decomposition---the design decisions most likely to change, not processing steps~\cite{b30}; Evans advanced the boundary criterion from ``what changes'' to ``what must stay consistent''~\cite{b36}. The three occupy the dimensions of dependency direction, granularity, and semantics respectively, and combine freely.

Recent literature has begun unification attempts. Empirical microservices studies repeatedly find that benefits and costs do not come from topology itself: Soldani et al.'s grey-literature review offered only theme lists without effect sizes~\cite{b40}, and their 2024 replication found storage-related pains significantly down while ``complexity''-related pains rose sharply~\cite{b41}; Simhandl et al.'s eye-tracking experiment ($n=42$) on monolithic and microservice versions of the same trading system found significantly higher task efficiency on the monolith and more bottom-up comprehension strategies on microservices~\cite{b42}. Accelerate's conclusion is more direct: what determines continuous-delivery performance is not system type (mainframe, outsourced, microservices) but \textbf{the loosely coupled character of the architecture}---making large-scale design changes without external permission, not depending on other teams' changes, deploying and testing on demand~\cite{b47}.

This evidence converges on a conclusion not yet stated explicitly: the four paradigms are \textbf{solutions of one graph-partitioning problem under different constraint sets}. Section~\ref{subsec:paradigm-special-cases} formalizes this intuition.

Two further traditions share ``maintenance/change cost'' as the explained quantity and must be engaged explicitly. First, the \textbf{cost-estimation and measurement-validity} tradition: COCOMO regresses maintenance cost on size and cost drivers~\cite{b77}; the prescription in Fenton and Neil's metrics roadmap is precisely to replace structural counts weakly correlated with outcomes by ``predicting change and maintenance cost''~\cite{b78}. Our difference: the explained quantity is not effort itself but an expected cost decomposed into five components and conditioned on the change distribution $\Delta$ and the partition $P$, with the infimum under the optimal partition (Definition~5) introduced as a new theoretical object---turning paradigm comparison into a comparison of constraints on one objective function rather than another set of regressors. Second, \textbf{optimal module partitioning and technical-debt quantification}: the former, represented by Bunch, treats modularization as combinatorial optimization~\cite{b79}, isomorphic to our enumeration difficulty for $\mathcal{P}(G)$ (Section~\ref{subsec:limitations}, item 3); the latter, represented by AlEmran et al.'s systematic review, gives a detect--assess--prioritize pipeline for debt~\cite{b80}. Both \textbf{presuppose module membership as input}; our contribution lies upstream---the option space $|\Omega|$, the placement-debt recurrence (Proposition~11), and the placement regime law (Section~\ref{subsec:limitations}, item 5) characterize how membership is shaped by organizational change behavior and constrained ex ante, rather than scoring a given membership.

\subsection{Capability Boundaries of Coding Agents}\label{subsec:agent-limits}

Agent-side empirics are abundant but concentrate on ``scores'' rather than ``structure.'' The SWE-bench family climbed from 1.96\% to above 80\% within two years, yet in February 2026 OpenAI stopped reporting SWE-bench Verified after re-reviewing the 138 hardest problems found substantive defects in 59.4\% (35.5\% too-narrow tests, 18.8\% too-broad tests), with several frontier models able to reproduce the gold patch verbatim from the task ID alone~\cite{b48}. Static public benchmarks appear to have a lifespan of about 18 months; any cross-benchmark score comparison is a mistake.

More valuable are readings on \textbf{difficulty structure}. Besides the SWE-bench-Live staircase above, Scale AI's SWE-bench Pro provides a long-horizon scale: 107 lines and 4.1 files per problem on average; at release, GPT-5 scored 23.3\% under the uniform scaffold, and 14.9--17.8\% on the commercial private set~\cite{b49}. The same study gives an underrated number: after deleting the human-written requirement clarifications, GPT-5 fell from 25.9\% to 8.4\% on the same tasks. Specification quality matters more than model generation.

On failure mechanisms, three lines are quantified. First, context degradation is universal: 18 frontier models all degrade on long contexts, with effective context at about 25--50\% of the nominal window~\cite{b50}. Second, verification is the bottleneck: LLM-as-judge true-negative rates below 25\%, agreement with human judgment at $\kappa$ 0.10--0.21, and roughly half of incorrect code judged correct~\cite{b51}. Third, multi-agent is not a monotone gain: across 260 configurations and 6 benchmarks, performance change relative to a single agent ranged from +80.8\% (decomposable tasks) to $-70.0$\% (sequential-planning tasks), with worse error propagation absent centralized verification~\cite{b52}.

\subsection{The Gap}\label{subsec:gap}

Three gaps are our entry points.

\textbf{First, no model compares ``complexity inside code'' with ``distributed complexity'' in one currency.} Existing metrics have incommensurable dimensions: cyclomatic number is a path count, PC is a ratio, entropy is bits, cognitive load is an experimental observable. They cannot be added, and cannot answer ``moving this logic from the monolith to a microservice---does total complexity rise or fall?'' Engineers can only judge by experience, and experience runs in opposite directions between small and large teams.

\textbf{Second, the essential/accidental dichotomy has never been operationalized.} Brooks and Moseley argued for twenty years over ``what fraction of residual complexity is essential,'' but neither side gave a decision procedure. Without one, the debate cannot reach an engineering conclusion.

\textbf{Third, the capability boundary of agents lacks a structural explanation.} Existing work records ``fails on such tasks'' but does not answer ``why the steps land exactly at three files and seven files.'' Without that answer, thresholds remain empirical numbers that do not extrapolate to new models, languages, or task types.

Our model addresses the three points: cost as the unified currency (first); essential complexity as the infimum under the optimal partition (second); step positions explained by reliability compounding plus the cost structure (third).

\section{The Unified Complexity Model}\label{sec:model}

\begin{figure}[t]
\centering
\includegraphics[width=\columnwidth]{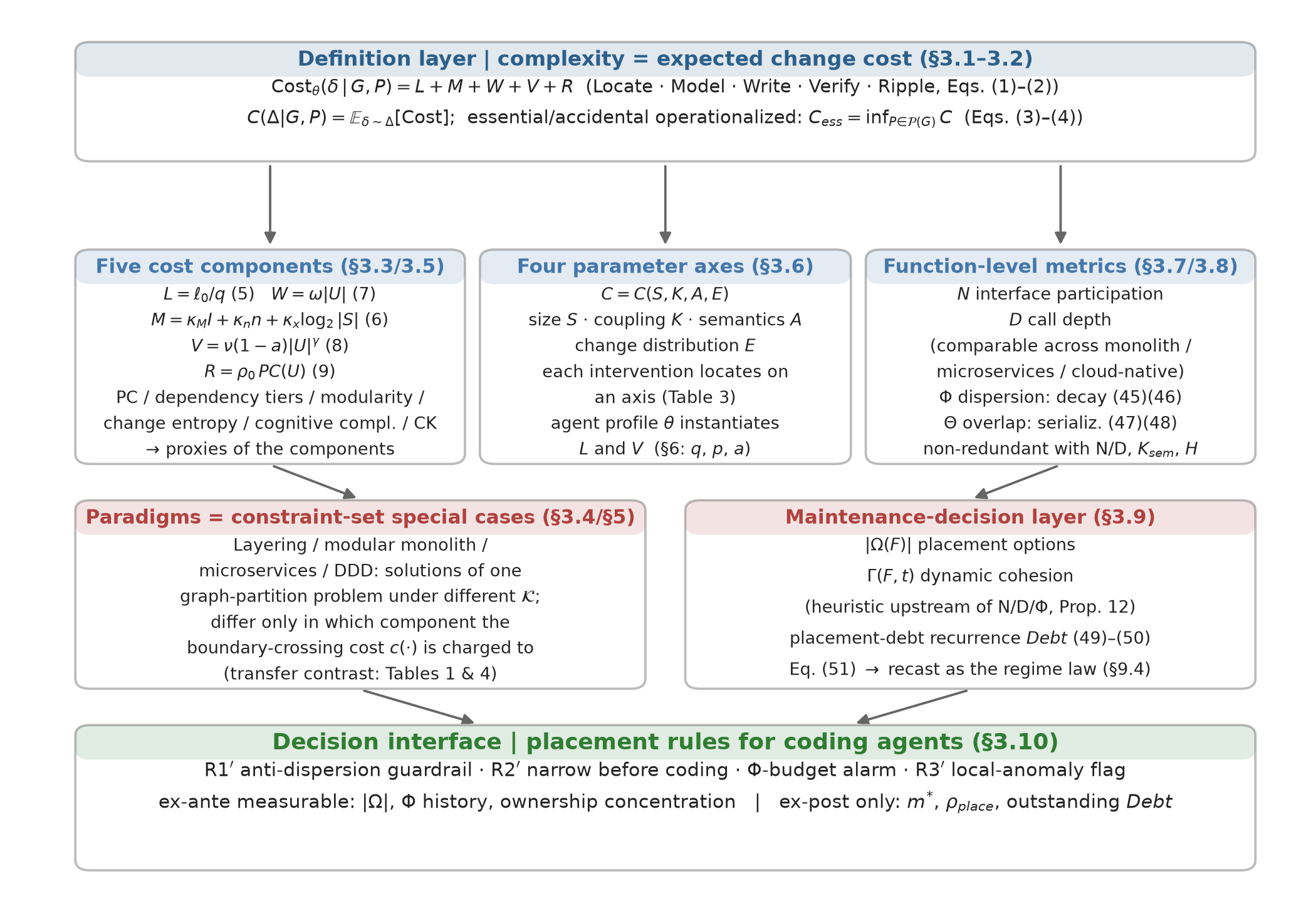}
\caption{Overview of the USCM-CC model: the definition layer (expected change cost and the essential/accidental decomposition), the measurement layer (five components, four parameter axes, function-level universal metrics), the structure-and-decision layer (constraint-set special cases of the paradigms, the placement-debt recurrence), and the decision interface.}
\label{fig:overview}
\end{figure}

This chapter is mapped in Figure~\ref{fig:overview}: Sections~\ref{subsec:ontology-axioms}--\ref{subsec:definitions} give the ontological stance and the core definitions (complexity = the expectation of change cost; the operationalized essential/accidental split; changes graded by the design surface they touch); Sections~\ref{subsec:five-components}--\ref{subsec:phi-theta} decompose the cost into five components, parameterize it along four measurable axes, and extract the paradigm-universal function-level metrics $N$, $D$, $\Phi$, $\Theta$; Section~\ref{subsec:paradigm-special-cases} proves the four architectural paradigms to be special cases of one graph-partitioning problem under different constraint sets; Sections~\ref{subsec:maintenance-decision}--\ref{subsec:decision-view} complete the maintenance-decision view (the placement-debt recurrence and dynamic cohesion) and consolidate it into placement rules executable by agents and a requirement-level surface budget.

\subsection{Ontological Stance and Five Axioms}\label{subsec:ontology-axioms}

The model rests on the stance that \textbf{complexity is not a property of the system but of the triple ``system--change--executor.''} The same codebase, fixing a boundary-condition bug versus adding a business rule, differ in difficulty; the same change, executed by a senior engineer familiar with the module versus a newcomer across teams, differs in cost; the same repository has different cost profiles for humans and for agents.

Five axioms follow.

\stmt{Axiom 1 (Change Relativity).} Complexity is defined only relative to a given family of changes $\Delta$. Talking about complexity detached from ``what change is to be made'' is meaningless.

This axiom excludes absolute quantities such as ``total system complexity.'' It explains why complexity metrics correlate only weakly-to-moderately with maintenance cost: metrics capture structure, while cost depends on the change distribution.

\stmt{Axiom 2 (Partition Relativity).} Complexity is defined relative to an architectural partitioning $P : V \to \{1,\ldots,k\}$, a mapping from code units to modules (or services, or bounded contexts).

\stmt{Axiom 3 (Executor Relativity).} Complexity is defined relative to the executor's capability profile $\theta$, comprising effective context, per-step reliability, retrieval capability, executable verification coverage, and similar components.

\stmt{Axiom 4 (Costs Add; Complexity Does Not).} Complexity itself is not additive---once subsystems exceed a single understander's capacity, communication overhead rises nonlinearly, so ``total complexity $\ne \sum$ module complexities''; but \textbf{costs are additive}, being measured in time or money. This explains Carson Gross's practical observation that ``complexity doesn't add; there are cliffs''~\cite{b53} and supplies the resolution: do not add complexity, add cost.

\stmt{Axiom 5 (Monotonicity).} The size, coupling, and semantic-ambiguity parameters increase each cost component monotonically; the change rate does not alter per-change cost but amplifies total cost through frequency.

Axiom~4 is the model's technical pivot. It replaces ``complexity''---non-additive, multi-dimensional, subjective---with an additive scalar, the expected change cost. The price is losing the intuitiveness of the word ``complexity''; the gain is comparability and derivability.

\subsection{Definitions}\label{subsec:definitions}

\stmt{Definition 1 (System Representation).} The system is a weighted directed graph $G = (V, E, w)$, where $V$ is the set of code units (methods, classes, modules, or services; granularity switches by analysis needs), $E \subseteq V \times V$ the dependency edges, and $w : E \to \mathbb{R}^{+}$ the dependency strength (assignable from call frequency, co-change probability, or interface coupling).

\stmt{Definition 2 (Change).} A change $\delta$ is a quadruple $(U, \kappa, \sigma, \zeta)$: $U \subseteq V$ the set of directly modified units, $\kappa$ the change type (bug fix, feature increment, refactoring, architectural adjustment, data-model migration), $\sigma$ the specification (how explicit the acceptance conditions are), and $\zeta$ the \emph{change level}---the grade of $\delta$ by the design surface it touches; a single label, the highest wins:
\begin{equation}\label{eq:53}
\zeta(\delta) = \begin{cases} 3 & \text{if $\delta$ touches the data pipeline} \\ 2 & \text{else if $\delta$ touches the structure of persistent data} \\ 1 & \text{otherwise} \end{cases} \tag{53}
\end{equation}
Here ``the data pipeline'' means the tables and processing jobs of the warehouse layers, scheduling, and metric and label services; ``the structure of persistent data'' means adding, altering, retyping, or constraining columns and tables.

$\kappa$ grades by purpose, $\zeta$ by artifact; the levels are nested rather than parallel---a pipeline change almost always alters tables, and a schema change almost always alters code. The grading matters to the model because each level corresponds to a class of objects that \emph{must be handled together to stay consistent} (written $\mathrm{Cons}(\delta)$), and \textbf{who decides consistency} differs. For $\zeta = 1$, $\mathrm{Cons}$ is the dependency closure and the compiler and tests decide; the cost is Eqs.~\eqref{eq:5}--\eqref{eq:9}. For $\zeta = 2$, $\mathrm{Cons}$ is the readers and writers together with the stored data; no compiler does the work, and consistency must be checked among old and new code, old and new data, and coexisting versions---the price is Eq.~\eqref{eq:21} of Section~\ref{subsec:schema-evolution}. For $\zeta = 3$, $\mathrm{Cons}$ is every derived table and job downstream in the lineage, the historical partitions, and the consumers; consistency can be decided only after the jobs have run on schedule and reconciliation has passed (Section~\ref{subsec:data-lineage}). The cost of the three levels therefore falls on different components (end of Section~\ref{subsec:metrics-mapping}), not merely at different heights.

\stmt{Definition 3 (Change Cost).} The cost of change $\delta$ under executor $\theta$ on partitioning $P$ is the sum of five components:
\begin{equation}\label{eq:1}
\mathrm{Cost}_\theta(\delta \mid G, P) = L + M + W + V + R \tag{1}
\end{equation}

\begin{itemize}
\item \textbf{$L$ (Locate)}: the retrieval cost of determining where $U$ is;
\item \textbf{$M$ (Model)}: the cost of building a mental model sufficient to modify correctly;
\item \textbf{$W$ (Write)}: the cost of implementing the edits;
\item \textbf{$V$ (Verify)}: the cost of confirming the change is correct;
\item \textbf{$R$ (Ripple)}: the cost of repairing downstream effects caused by $U$.
\end{itemize}

The five components correspond to five actions of the software lifecycle, and to the five repeatedly observed classes of failure: cannot find it, cannot understand it, cannot change it, cannot verify it, breaks something else.

\stmt{Definition 4 (Complexity).} Complexity is the expectation of change cost:
\begin{equation}\label{eq:2}
C_\theta(\Delta \mid G, P) = \mathbb{E}_{\delta \sim \Delta}\left[\, \mathrm{Cost}_\theta(\delta \mid G, P) \,\right] \tag{2}
\end{equation}
where $\Delta$ is the change distribution, estimable in practice from version history (empirical distributions of change types, touched-unit counts, dispersion).

\stmt{Definition 5 (Essential and Accidental Complexity).} Given $G$ and $\Delta$,
\begin{align}
C_{\mathrm{ess},\theta}(\Delta \mid G) &= \inf_{P \in \mathcal{P}(G)} C_\theta(\Delta \mid G, P) \tag{3}\label{eq:3}\\
C_{\mathrm{acc},\theta}(\Delta \mid G, P) &= C_\theta(\Delta \mid G, P) - C_{\mathrm{ess},\theta}(\Delta \mid G) \tag{4}\label{eq:4}
\end{align}
with $\mathcal{P}(G)$ the set of all feasible partitions of $G$ (constrained by organizational structure, deployment capability, language mechanisms, and other practical limits).

Definition~5 needs two qualifications. \textbf{First (endogeneity of $\Delta$)}: the formula takes $\Delta$ as exogenous, but in real systems architecture shapes the change distribution---what changes are easily proposed and easily landed is itself determined by the current partitioning $P$ (Parnas's decomposition criterion is exactly along the change axis). After switching partitions, $\Delta$ drifts with $P'$, so $C(\Delta \mid G, P')$ should be read as the \emph{counterfactual cost under an unchanged requirement stream}, and $C_{\mathrm{ess}}$ is a \textbf{local quantity on that exogenous slice}; in long-run equilibrium $\Delta(P)$ co-moves with $P$, and lower-bound invariance (Proposition~1) is meaningful only on fixed-$\Delta$ slices. All comparisons in this paper (the four paradigms, Theorem~1) are on this slice; comparisons across slices must explicitly model the response of $\Delta$. \textbf{Second (the $\theta$ subscript)}: the infimum in \eqref{eq:3} is taken for a given executor. ``Essential complexity'' is therefore executor-relative---the Brooksian ``difficulty inherent in the problem'' corresponds to the limit $\theta_0 \to$ an ideal executor; and ``for agents, part of what is essential complexity for humans (e.g., decompositions forced by working memory) becomes accidental'' is a corollary of Axiom~3, not a paradox. We omit the $\theta$ subscript where unambiguous.

Definition~5 is our answer to the classic debate. Brooks said essential complexity cannot be removed; Moseley said most of it can---under Definition~5 this is not a clash of positions but an \textbf{empirical question}: how large is the ratio $C_{\mathrm{acc}}/C$. On a finite graph the ratio is in principle estimable (partition optimization is NP-hard, but spectral or greedy methods give upper bounds), so ``how much of residual complexity is essential'' becomes measurable for the first time.

Definition~5 also yields a precise definition of ``over-engineering'': if for some system there exist $P_1, P_2$ with $C(P_1) \approx C(P_2)$, choosing the costlier-to-implement $P_2$ is over-engineering; if $C(P_1) \ll C(P_2)$ yet $P_2$ is chosen, it is an architectural mismatch.

\subsection{The Five-Component Structure}\label{subsec:five-components}

Each component's concrete form depends on the executor's capability profile. We give parameterized forms here and instantiate them for agents in Section~\ref{sec:solvability}.

\para{Locate cost.} Let $q$ be the hit rate of the retrieval mechanism:
\begin{equation}\label{eq:5}
L = \ell_0 / q(|V|, \rho) \tag{5}
\end{equation}
with $\rho$ the richness of available cues (error stacks, file paths, symbol names). For a human familiar with the codebase, $q$ is near 1 and $\ell_0$ small; for agents, $q$ falls as $|V|$ grows---corresponding to the phenomenon ``repositories over 500 files, success below 5\%.''

\para{Model (understanding) cost.} Let $I(\delta)$ be the volume of context that must be loaded to understand $U$ (the volume of the $r$-hop dependency neighborhood of $U$), $n(\delta)$ the number of state bits the change touches, and $|S_{\mathrm{reach}}(\delta)|$ the number of legal states the change must preserve:
\begin{equation}\label{eq:6}
M = \kappa_M I(\delta) + \kappa_n n(\delta) + \kappa_x \log_2 |S_{\mathrm{reach}}(\delta)| \tag{6}
\end{equation}
The three terms correspond to three mechanisms: textual size drives attention (Peitek et al.'s first finding), state bits load working memory (Moseley's second argument), and legal-state count determines the reasoning space (Brooks's state argument). The third term is logarithmic rather than linear because what is understood is a \emph{description} of the state space, not all its elements; but where exhaustive coverage or proof of properties is required, actual cost grows as $|S_{\mathrm{reach}}|$ or worse. The distinction looks technical, yet it decides whether the benefit of aggregate boundaries lands in understanding or in verification---Section~\ref{subsec:aggregate-theorem} gives the precise statement.

\para{Write cost.} Approximately linear:
\begin{equation}\label{eq:7}
W = \omega \, |U(\delta)| \tag{7}
\end{equation}
This is the only component of comparable magnitude for humans and agents, and it explains why ``typing speed'' has never been the bottleneck.

\para{Verify cost.} Let $a$ be the fraction of acceptance conditions that are automatically decidable (covered by automated tests and formal specifications):
\begin{equation}\label{eq:8}
V = \nu (1 - a) |U(\delta)|^{\gamma}, \qquad \gamma \ge 1 \tag{8}
\end{equation}
$\gamma \ge 1$ reflects the diseconomy of verification scale: beyond roughly 400 lines per review, defect-detection rates approach zero~\cite{b54}. This formalizes the ``verification tax,'' the most underestimated cost item in current agent deployments.

\para{Ripple cost.} Expressed via propagation cost:
\begin{equation}\label{eq:9}
R = \rho_0 \cdot \frac{\lvert N^{*}(U(\delta))\rvert}{\lvert V\rvert} = \rho_0 \cdot \mathrm{PC}(U(\delta)) \tag{9}
\end{equation}
where $N^{*}(\cdot)$ is the transitive closure of the dependency graph and PC is MacCormack et al.'s propagation cost~\cite{b20}. PC is here no longer a free-standing indicator but the structural factor of ripple cost.

\subsection{Four Architectural Paradigms as Special Cases of Constraint Sets}\label{subsec:paradigm-special-cases}

Architectural design is stated as a constrained graph-partitioning problem:
\begin{equation}\label{eq:10}
\min_{P} \ \sum_{(u,v) \in E,\; \pi(u) \ne \pi(v)} w(u,v) \cdot c\bigl(\pi(u), \pi(v)\bigr)
\quad \text{subject to } P \in \mathcal{K} \tag{10}
\end{equation}
where $c(\cdot)$ is the boundary-crossing cost and $\mathcal{K}$ the constraint set. The four paradigms differ only in the concrete forms of $c$ and $\mathcal{K}$ (Table~\ref{tab:paradigm-unified}).

\begin{table}[t]
\centering
\small
\caption{The four architectural paradigms positioned in the unified framework.}
\label{tab:paradigm-unified}
\begin{tabular}{p{1.95cm}p{1.75cm}p{3.3cm}p{3.15cm}p{3.0cm}}
\toprule
Paradigm & Granularity & Main terms of $c(\cdot)$ & Constraint set $\mathcal{K}$ & Main component reduced \\
\midrule
Layering & technical role layers & compile-time dependency + layer crossing & monotone dependency direction (downward only) & $R$ (bounds propagation radius) \\
Modular monolith & business modules & compile-time dependency + change dispersion & no direction constraint; co-deployment cap & $R$, $L$ (intra-module cohesion) \\
Microservices & services & network round trips + serialization + lost consistency + operating units & boundaries triple-aligned with teams, deployment, data & deployment coupling; but raises $R$, $V$ \\
DDD & bounded contexts & semantic conflict (model pollution) & semantic self-consistency inside boundaries; anti-corruption layer across & $M$ (reduces ambiguity), $n$ (aggregates small, few states) \\
\bottomrule
\end{tabular}
\end{table}

The four paradigms are therefore not competitors but \textbf{solutions of one objective function under different constraints}. ``Which architecture is better'' is ill-posed inside the framework---$\mathcal{K}$ must first be fixed (team size, deployment capability, domain stability) before objective values can be compared.

The formulation also explains a famous practical paradox: small teams find microservices more tiring, large teams find the monolith more tiring, and both are right. Microservices change the cost from ``pay a little every time you read the code'' to ``pay once when building the platform, pay in a lump when debugging''; the payment curves differ while the totals need not.

\stmt{Proposition 1 (Invariance of the Essential Lower Bound).} For any architectural transformation $T$, $C(T \cdot G,\, T \cdot P) \ge C_{\mathrm{ess}}(\Delta \mid G)$, with equality only when $T$ attains the optimal partition.

\begin{proof}
By Definition~5, $C_{\mathrm{ess}}$ is the infimum of cost over all feasible partitions. The partition $T \cdot P$ produced by any concrete transformation belongs to the feasible set, so its cost is not below the infimum.
\end{proof}

The engineering import of Proposition~1: there is no architecture that eliminates complexity, only architectures that put complexity in different places. What it proves is \textbf{lower-bound invariance}, not ``complexity conservation'': the complexity-reduction operators of Table~\ref{tab:operators} remove the accidental share $C_{\mathrm{acc}}$, and no operator can push $C$ below $C_{\mathrm{ess}}$---the precise meaning of ``reducing complexity'' is lowering cost to a bounded-below position, not breaking through the bound. The correct statement of an architectural decision is therefore not ``reduce complexity'' but ``put complexity where the willingness and ability to pay are highest.''

\stmt{Corollary 1 (Boundary Hardness Inversely Related to Reversibility).} Order boundary hardness as layering $<$ module $<$ network $<$ semantic; then decision reversibility decreases in the same order, and the information completeness a decision requires increases in the same order.

Layer boundaries are soft: violations are merely ``ugly'' and can be found and fixed by static checks. Module boundaries are semi-hard: checkable, bypassable. Network boundaries are hard: a cross-service call necessarily fails, necessarily adds latency, necessarily forgoes transactions. Semantic boundaries are hardest: once a model is polluted, the refactoring cost grows linearly with the number of consumers and cannot be automated.

Corollary~1 grounds ``start with a modular monolith; extract a service only when clearly needed''---\textbf{choosing the most reversible decision under insufficient information}. It also agrees with Evans's claim that the bounded context is ``a scope of model validity,'' not a module~\cite{b36}.

One parameter is not explicit in Eq.~\eqref{eq:10}: the organizational-structure constraint inside $\mathcal{K}$. Conway's assertion is that design structure is generated under the constraint of the organization's communication structure; Colfer and Baldwin's assessment of 142 empirical studies generalizes it into the testable mirroring hypothesis with three qualifications---it predicts correspondence without dictating causal direction, in technologically dynamic industries partial mirroring can beat full mirroring, and \textbf{studies of open-source collaboration do not support the hypothesis}~\cite{b24}. The third point is an empirical refutation of the strong claim ``complexity must mirror the organization,'' so we treat organizational coupling as a configurable coefficient rather than an axiom. Baldwin and Clark's real-options view adds another layer: cutting into modules creates for each block the option of independent replacement, the module count is the size of the option portfolio, and its net value equals technical potential minus redesign and visibility costs~\cite{b25}. This explains why ``to split or not'' looks like a technical judgment but is in substance an investment judgment.

\subsection{Mapping to Existing Metrics}\label{subsec:metrics-mapping}

The model does not negate existing metrics; it locates them in the cost structure (Table~\ref{tab:metrics-mapping}). Information-theoretic unification of size, complexity, and coupling has precedent: Allen and Khoshgoftaar measured coupling and cohesion with residual entropy, with better discriminative power than counting~\cite{b23}; our contribution is not another entropy indicator but an assignment of roles to each indicator within the cost structure. A metric is valid if and only if it is a monotone proxy of some cost component and does not conflict with the others within its range of applicability.

\begin{table}[t]
\centering
\small
\caption{Existing metrics positioned within USCM-CC.}
\label{tab:metrics-mapping}
\begin{tabular}{p{2.6cm}p{2.7cm}p{2.9cm}p{3.9cm}}
\toprule
Metric & Component mainly proxied & Applicability & Known failure modes \\
\midrule
Cyclomatic (McCabe)~\cite{b1} & $W$ (branch edit cost), part of $V$ & single function, imperative & collinear with LOC; ignores nesting; thresholds without empirical basis \\
Cognitive complexity (Campbell)~\cite{b4} & nesting term of $M$ & single function & ad hoc weights; unpredictable at high values \\
Halstead volume~\cite{b2} & textual-size term of $M$ & coarse cross-language comparison & dimensional inconsistency; language-dependent \\
CK suite~\cite{b3} & $R$ (CBO), $M$ (WMC) & object-oriented & class-size confounding; LCOM indistinguishability \\
PC propagation cost~\cite{b20} & $R$ & module/file granularity & size-sensitive; binarization drops weights \\
DL decoupling level~\cite{b21} & inverse of $R$ & clear layering present & dependency-clustering quality \\
Modularity $Q$~\cite{b55} & feasibility constraint of $\mathcal{K}$ & community detection & resolution limit; undirected assumption \\
Change entropy~\cite{b22} & dispersion of $\Delta$ & process metric & extremely sensitive to time window \\
I/A/D~\cite{b19} & direction constraint of $\mathcal{K}$ & package structure & two-dimensional; blind to bulk \\
\bottomrule
\end{tabular}
\end{table}

The mapping explains a long-standing puzzle: why correlations among metrics swing between high and low. They proxy different components, and the weight of each component in total cost varies with change type. Bug fixes pay mostly $M$ and $L$; feature increments pay $M$, $W$, $V$; refactoring pays mostly $R$; architectural adjustments pay $R$ and $V$. Predicting cost across all change types with one fixed weight vector must fail.

``Varying with type'' can be read directionally on the $\zeta$ of Definition~2, because the level decides precisely who decides consistency. Table~\ref{tab:level-components} gives the dominant components for the three levels, with the corresponding readings from a multi-system requirement pool (5,848 development leaf cards since 2024, leveled by the role markers of the cards; single-institution evidence, see Section~\ref{subsec:method-evidence}).

\begin{table}[t]
\centering
\footnotesize
\caption{Dominant cost components by change level, with empirical readings.}
\label{tab:level-components}
\begin{tabular}{p{2.1cm}p{4.1cm}p{3.9cm}p{4.5cm}}
\toprule
Level & Who decides consistency & Dominant components & Leaf-card readings (control: plain code) \\
\midrule
$\zeta{=}1$ plain code & compiler and tests & $L$, $M$, $W$; $V$ covered by automation & cycle 14 days; test duration 1 day; review to release 13 days \\
$\zeta{=}2$ schema & no compiler; old/new code $\times$ old/new data $\times$ coexisting versions & $V$ (intermediate-state verification, Eq.~\eqref{eq:21}), $R$ (readers and writers) & cycle 17 days; test duration 2 days; review to release 17 days \\
$\zeta{=}3$ data pipeline & reconciliation of figures and metric definitions; must wait for jobs to run & $R$ (lineage downstream, historical partitions), cross-team waiting; $V$ deferred & cycle 10 days; test duration 0 days; review to release 9 days; submitted for test later than planned 37.1\% (27.9\%) \\
\bottomrule
\end{tabular}
\end{table}

The two rows of readings are two sides of one thing. The cost of $\zeta = 2$ falls on verification and release: comparing within backend (228 schema cards against 3,424 plain-code cards), the cycle is 3 days longer, test duration is three times as long (3 days against 1), and review to release takes 4 days more, while development time is almost unchanged (8 days against 7). The cost of $\zeta = 3$ falls on no single component: pipeline leaf cards are shorter than plain-code cards, and the median duration from submission for test to test completion is 0 days (75.1\% completed the same day, against 34.0\% for plain code; the fill rates of the two dates are comparable, 76.5\%/67.6\% against 73.8\%/71.3\%)---time is not spent waiting here---yet it has the highest share submitted for test later than planned. That is, ``different levels cost differently'' holds, but they are expensive in different ways: $\zeta = 2$ in verification and release, $\zeta = 3$ in waiting and ripple, and the waiting happens between cards, not within one. The absolute day counts in Table~\ref{tab:level-components} are single-institution readings and should not be extrapolated; deciding roles by card-title markers and by the development department as a fallback separately, the directions among levels agree.

Cai et al.'s three-way alignment study of 1,252 Google projects and 7,200 questionnaires further shows that subjective and objective complexity can diverge systematically: the more complex the architecture, the higher the share of code fixing defects and the lower the share adding features---complexity directly erodes evolvability; yet the more developers invest in features, the less they feel troubled by technical debt~\cite{b28}. Developer perception is thus statistically invalid as a complexity proxy, and ``the team feels fine'' is not evidence of architectural health.

\subsection{The Four Parameter Axes}\label{subsec:four-axes}

For measurability, the variables of \eqref{eq:1}--\eqref{eq:9} are consolidated into four measurable axes.

On top of these, Section~\ref{subsec:nd-metrics} gives two function-level invariants---the interface participation count $N$ and the call depth $D$---as instantiations of the size axis $S$ and the coupling axis $K$ on one concrete change: $N$ measures ``how many stable boundaries must be crossed,'' $D$ measures ``how deep the call chain runs.'' The four axes answer ``how complex is the system''; $N$ and $D$ answer ``how complex is this feature.''

\textbf{Size axis} $S = (\lvert V\rvert, I(\delta), n(\delta), \text{vocabulary})$: how much must be looked at.

\textbf{Coupling axis} $K = (\mathrm{PC}, 1 - \mathrm{DL}, b)$, with $b$ the number of cross-boundary edges: how much a change drags along.

\textbf{Semantic axis} $A = 1 - a$, with $a$ the fraction of automatically decidable acceptance conditions, so $1-a$ is the ambiguity: how much cannot be stated precisely.

\textbf{Evolution axis} $E = (\lambda, H)$, with $\lambda$ the change rate and $H$ the change-dispersion entropy: how often changes come and how widely they spread. Section~\ref{subsec:phi-theta} further distinguishes the complementary face of $H$---the change modification-set overlap $\Theta$---and the feature-level dispersion $\Phi$ (Definition~13); the two refine, rather than duplicate, $H$ of this axis and $A$ of the semantic axis.

Hence $C = C(S, K, A, E)$, and by Axiom~5, $C$ is monotone non-decreasing in all four axes. The value of the four-axis model: it replaces the vague judgment ``high or low complexity'' with four independently measurable coordinates, so one can tell which axis an intervention moves (Table~\ref{tab:interventions}).

\begin{table}[t]
\centering
\small
\caption{Effects of common interventions on the four axes.}
\label{tab:interventions}
\begin{tabular}{p{2.1cm}p{2.5cm}p{2.7cm}p{2.2cm}p{0.8cm}p{3.0cm}}
\toprule
Intervention & $S$ & $K$ & $A$ & $E$ & Price \\
\midrule
Extract microservices & $\uparrow$ (services, trace span) & deployment coupling $\downarrow$, network coupling $\uparrow$ & $\uparrow$ (contract ambiguity) & --- & platform fixed cost, operations \\
Adopt DDD & $\downarrow$ (small aggregates, few states) & $\downarrow$ (context boundaries) & $\downarrow\downarrow$ (ubiquitous language) & --- & modeling effort, learning curve \\
Add automated tests & --- & --- & $\downarrow\downarrow$ & --- & test maintenance \\
Modular refactoring & --- & $\downarrow\downarrow$ & --- & --- & one-off effort, short-term risk \\
Add abstraction layer & $\uparrow$ (indirection) & local $\downarrow$, global $\uparrow$ & $\uparrow$ (indirection) & --- & cognitive hops \\
\bottomrule
\end{tabular}
\end{table}

The last row of Table~\ref{tab:interventions} highlights a counterintuitive fact: an abstraction layer lowers local complexity while raising global complexity---precisely Carson Gross's warning that ``mitigations can aggravate the problem''~\cite{b53}, and the reason ``introduce a level of indirection for every problem'' became an anti-pattern.

\subsection{Interface Participation Count and Call Depth: Paradigm-Universal Metrics}\label{subsec:nd-metrics}

The four axes of the preceding subsections ($S$, $K$, $A$, $E$) describe system-level coordinates. But a long-ignored fact: for monoliths, microservices, and cloud-native alike, \textbf{the number of interfaces a feature must cross and its call depth} are more first-principles metrics than the architectural paradigm. The paradigm decides only ``how much each unit of these metrics costs,'' not ``whether they exist.'' This section makes the pair explicit so that the change cost of ``the same feature'' can be compared across paradigms, directly answering the requirement that complexity metrics cover interface counts and call depth~\cite{b72,b73}.

\stmt{Definition 11 (Interface Participation Count).} Given a change $\delta$, let
\[
N(\delta) = \lvert \{\, i : \text{interface } i \text{ is read, written, or coordinated by } \delta \,\} \rvert
\]
where an ``interface'' is any stable boundary $\delta$ must cross or obey: a module's public API, a package boundary, an RPC endpoint, a message contract, or a managed-service API. $N$ is ``the number of interfaces the feature needs.'' It does not vanish with the paradigm; it is only recounted at the enclosing granularity---in a monolith the public-method set of one package against another, in microservices a set of service endpoints, in cloud-native also gateways, service meshes, message brokers, and managed services.

\stmt{Definition 12 (Call/Crossing Depth).} Let
\[
D(\delta) = \max_{\text{paths}} (\text{number of stable boundaries sequentially crossed})
\]
that is, the number of boundaries crossed sequentially between the entry point and the deepest call. In a monolith it is the in-process call-stack depth (controller $\to$ service $\to$ repository $\to$ domain); in microservices the length of the distributed call chain (A $\to$ B $\to$ C $\to$ D); in cloud-native/event-driven systems it also includes asynchronous hops (event $\to$ consumer $\to$ downstream), whose depth may be unbounded under eventual consistency. $D$ is the ``call depth''; for the monolith case one must report depth at the module/package level, not merely count method-stack frames.

\para{Coupling into the five components.} Writing $N$ and $D$ explicitly into \eqref{eq:5}--\eqref{eq:9} gives the augmented form:
\begin{align}
L &= \ell_0/q + \ell_N h(N) \notag\\
M &= \kappa_M I + \kappa_n n + \kappa_x \log\lvert S_{\mathrm{reach}}\rvert + \kappa_N N u_{\mathrm{int}} + \kappa_D D u_{\mathrm{hop}} + \kappa_{ND} N D\, u_{\mathrm{cross}} \notag\\
W &= \omega \lvert U\rvert + \omega_N N \notag\\
V &= \nu (1-a) \lvert U\rvert^{\gamma} + \nu_D D\, c_{\mathrm{ver}}(D) \notag\\
R &= \rho_0\, \mathrm{PC}(U) + \rho_N N \tag{42}\label{eq:42}
\end{align}
where $u_{\mathrm{cross}}$ is the cross term: understanding a chain crossing $N$ interfaces at depth $D$ requires coordinating $N \times D$ (interface $\times$ level) contexts; $c_{\mathrm{ver}}(D)$ is the per-hop verification cost, markedly higher in distributed and asynchronous settings than in-process---each hop introduces network round trips, serialization, contract validation, and tail-latency risk~\cite{b73}. Equation~\eqref{eq:42} does not alter the structure of \eqref{eq:5}--\eqref{eq:9}; it makes explicit the two paradigm-hidden variables ``how many boundaries the feature crosses, how deep the chain runs.''

\stmt{Proposition 7 (Combinatorial Cost of Understanding).} When $N \cdot D$ is large, the increment of $M$ is dominated by the cross term:
\begin{equation}\label{eq:43}
\Delta M \approx \kappa_{ND} \, N(\delta) \, D(\delta) \tag{43}
\end{equation}
For humans the ground is that working memory must hold the two-dimensional coordinates ``which interface, which level''; for agents that effective context must hold $N \times D$ hops of content. The term vanishes when either $N$ or $D$ is zero and grows multiplicatively when both are large---the root of why ``wide and deep'' features are especially hard for humans and agents alike, and the part single-dimension metrics (counting only LOC or only coupling edges) cannot capture. In the CK suite, RFC (the set of methods a message can trigger) and CBO (inter-class coupling) are precisely early class-granularity proxies of $N$ and $D$~\cite{b3}; this model lifts them to paradigm-universal, function-level, first-principles metrics.

\stmt{Proposition 8 (Depth Cliff).} Suppose each hop takes about $c_{\mathrm{hop}}$ contiguous tokens to build that level's mental model; then an agent understanding a feature of depth $D$ occupies $D \cdot c_{\mathrm{hop}}$ of effective context. If
\begin{equation}\label{eq:44}
D(\delta) \cdot c_{\mathrm{hop}} > W_{\mathrm{eff}} \tag{44}
\end{equation}
then no matter how high the per-step reliability $p$, the agent cannot form a correct model---it loses upstream constraints midway down the chain or confabulates downstream behavior. This is a second failure mode \textbf{independent of} the reliability compounding of \eqref{eq:26}, called the \textbf{depth cliff}. It explains why even high-$p$ agents fail systematically on deep microservice call chains: not that every step errs, but that the whole chain simply does not fit. For the monolith, $D$ is mostly in-process stack depth (3--7), $D \cdot c_{\mathrm{hop}} \ll W_{\mathrm{eff}}$, so the cliff almost never triggers; microservices and cloud-native push $D$ beyond 10 hops with higher per-hop cost, and the cliff becomes the norm.

\para{The paradigm changes only unit costs.} Table~\ref{tab:complexity-transfer} (Section~\ref{subsec:transfer-comparison}) gives the complexity transfers of the four paradigms; from the $N$--$D$ viewpoint, microservices and cloud-native do not reduce $N$ and $D$ but raise their unit costs $c_{\mathrm{ver}}$ and $c_{\mathrm{hop}}$. The intuition ``microservices make the system simpler'' is wrong because it misreads ``more services'' as ``less complexity''; $N$, $D$ and their unit costs are two quantities that must be measured separately---this is the quantitative version of the ``complexity transfer'' of Section~\ref{subsec:transfer-comparison} and the reason the fitness function of Section~\ref{subsec:fitness} should monitor ``cross-boundary edge count'' and ``call depth'' separately.

\subsection{Implementation Dispersion and Change Overlap: Two Additional Factors}\label{subsec:phi-theta}

The $N$ and $D$ of Section~\ref{subsec:nd-metrics} capture ``how many boundaries a feature crosses and how deep the chain runs,'' but do not answer two equally practice-born questions. One is \textbf{implementation dispersion}: if the same logic can be (and actually is) implemented in several places, every local change quietly drags quality down a notch; the other is \textbf{change modification-set overlap}: if different changes collide on the same modules, they create conflicts, regressions, and serialization for one another. Both factors cast shadows in the four axes (the former near $K_{\mathrm{sem}}$ and the semantic axis $A$, the latter near the entropy $H$ of the evolution axis $E$) but neither is modeled explicitly---this section supplies them and shows they are not redundant with $N$ and $D$.

\stmt{Definition 13 (Implementation Dispersion).} Given the logical feature $F$ served by change $\delta$, let
\[
\Phi(\delta) = \lvert \{\, s : \text{the logic of } F \text{ is implemented at site } s \text{, or could be equivalently implemented at } s \,\} \rvert
\]
the number of places the same feature lands in the system. $\Phi = 1$ means a single source of truth; $\Phi > 1$ means the feature is copied, bypassed, or scattered---one validation rule re-implemented in several services, controllers, and scripts is $\Phi > 1$. $\Phi$ and the $K_{\mathrm{sem}}$ of \eqref{eq:39} are complementary layers: $K_{\mathrm{sem}}$ answers ``what fraction of the system's logic is duplicated'' (system-level, a ratio); $\Phi$ answers ``in how many places is \emph{this} feature scattered'' (feature-level, a count).

\stmt{Proposition 9 (Dispersion-Driven Per-Change Quality Decay).} When $\Phi(\delta) > 1$, a change that touches only one site without coordinating corrections on the other $\Phi - 1$ sites injects, at each unsynchronized site, a hidden deviation from specified behavior. Let $r$ be the per-change synchronization coverage across sites, and let a site, once deviated, stay deviated (stickiness assumption). After the $t$-th change, the expected number of silently inconsistent sites of $F$ is
\begin{equation}\label{eq:45}
Z(t) = \bigl(\Phi(F) - 1\bigr) \cdot (1 - r^{t}), \qquad 0 \le r \le 1 \tag{45}
\end{equation}
The derivative at $t=0$ is $(\Phi-1)(-\ln r)$; for $r$ near 1, $-\ln r \approx 1 - r$, so the linear form $(\Phi-1)(1-r)\,t$ usable in engineering text is the first-order approximation of \eqref{eq:45} at small $t$. $Z(t)$ needs no artificial cap: at $t^{*} = 1/(1-r)$ about 63\% ($1 - 1/e$) have deviated, saturating asymptotically at $\Phi - 1$ (all other sites deviated). If repair is allowed---later changes resynchronize deviated sites with probability $r'$---each site becomes a two-state Markov chain ``synchronized $\to$ deviated (probability $1-r$) $\to$ repaired (probability $r'$),'' and the expected deviation count converges to the steady state $(\Phi-1)(1-r)/(1-r+r')$ rather than $\Phi-1$. This is the model of ``maintenance problems caused by quality decline at every change'': dispersion turns each change from a pure increment into ``increment + debt injection,'' and the stock of debt is set by synchronization discipline ($r$ and $r'$)---discipline is a controllable governance parameter, not fate.

In the cost model, $\Phi$ raises complexity through two paths:
\begin{align}
R &= \rho_0\, \mathrm{PC}(U) + \rho_N N + \rho_{\Phi} \bigl(\Phi(\delta) - 1\bigr) \sigma_{\mathrm{recon}} \tag{46a}\label{eq:46a}\\
\Delta C(\delta) &= a \lvert U\rvert + b\, \Delta K \lvert V\rvert + d \bigl(\Phi(\delta) - 1\bigr) \lvert U\rvert - c\, R_{\mathrm{removed}} \tag{46b}\label{eq:46b}
\end{align}
Equation~\eqref{eq:46a} says dispersion directly amplifies ripple cost $R$---``fix one place, synchronize $\Phi$ places''; the term $d (\Phi - 1) \lvert U\rvert$ added by \eqref{eq:46b} over \eqref{eq:38} is the \textbf{per-change quality-decay debt}: it accumulates as a positive term in $\mathrm{d}C/\mathrm{d}t$ with every change, so even without new size or new dependencies, as long as features are scattered, the complexity stock keeps rising with each change. When $\Phi = 1$ (a single DDD aggregate, a single anti-corruption layer, a single rule source), both terms vanish. This agrees with DRY but gives it a quantitative economic meaning: violating DRY costs not only ``more places to change later'' (that is $K_{\mathrm{sem}}$) but ``each change now quietly degrades quality'' (the new term of \eqref{eq:46b}).

\stmt{Definition 14 (Change Modification-Set Overlap).} Let $\mathrm{Mod}(\delta)$ be the set of modules modified by change $\delta$ and let the other changes within its concurrent/adjacent time window $W$ be $\delta'$; define
\begin{equation}\label{eq:47}
\Theta(\delta) = \frac{1}{\lvert W\rvert} \sum_{\delta' \in W,\, \delta' \ne \delta} \frac{\lvert \mathrm{Mod}(\delta) \cap \mathrm{Mod}(\delta')\rvert}{\lvert \mathrm{Mod}(\delta) \cup \mathrm{Mod}(\delta')\rvert} \tag{47}
\end{equation}
the average Jaccard overlap of $\delta$ with the other in-flight changes on modified modules. $\Theta$ measures ``which modules this change collides on with others,'' the \textbf{complementary face} of the entropy $H$ in the evolution axis $E$ (change dispersion, the larger the better for parallelism): $H$ measures how widely changes spread; $\Theta$ measures how hard they collide.

\stmt{Proposition 10 (Overlap: Conflicts and Serialization).} $\Theta(\delta)$ raises cost and harms throughput through three paths:
\begin{align}
W &\mathrel{+}= \omega_{\Theta}\, \Theta(\delta)\, \lvert \mathrm{Mod}(\delta)\rvert && \text{(conflict resolution, duplicate edits)} \tag{48a}\label{eq:48a}\\
V &\mathrel{+}= \nu_{\Theta}\, \Theta(\delta)\, \lvert \mathrm{Mod}(\delta)\rvert && \text{(overlapped modules need extra regression)} \tag{48b}\label{eq:48b}\\
T_{\mathrm{lead}} &\mathrel{+}= \tau_{\Theta}\, \Theta(\delta)\, k_{\mathrm{hot}} && \text{(hot-module serialization; } k_{\mathrm{hot}} \text{ in-flight changes on the module)} \tag{48c}\label{eq:48c}
\end{align}
The third path is the most overlooked: when several changes overlap on the same hot module they cannot merge and deploy in parallel, and lead time grows with $k_{\mathrm{hot}}$---mechanistically isomorphic to ``the slowest dominates tail latency'' in high-fan-in calls~\cite{b73}, and the ``merge bottleneck'' of continuous delivery, whose cause is not the complexity of any single change but the \textbf{overlap structure} among changes. Under the \eqref{eq:38} framework, $\Theta$ does not enter the size/coupling terms of a single $\Delta C$ directly but manifests through raising the unit costs of $W$ and $V$ and $T_{\mathrm{lead}}$; in $\mathrm{d}C/\mathrm{d}t$ it appears as ``delivery throughput collapsing under concurrent overlap,'' explaining why parallelized teams slow down on monolithic hot modules.

\para{Relations to $N$, $D$, $K_{\mathrm{sem}}$, $H$.} The four are mutually non-redundant: $\Phi$ and $K_{\mathrm{sem}}$ both belong to the ``should not duplicate but does'' family, but $\Phi$ is feature-level and $K_{\mathrm{sem}}$ system-level; $\Theta$ and $H$ both belong to the evolution family, but $H$ is spread and $\Theta$ is collision. One can construct samples with high $\Phi$ but low $K_{\mathrm{sem}}$ (a few critical features heavily scattered), high $H$ but low $\Theta$ (changes widely spread without colliding), and low $H$ but high $\Theta$ (changes concentrated on the same modules). Thus $N$ and $D$ answer ``how many boundaries the feature crosses, how deep the chain,'' $\Phi$ answers ``in how many places the feature itself is scattered,'' and $\Theta$ answers ``where this change collides with others''---together a three-layer portrait of change cost at the function, feature, and concurrency levels.

\subsection{The Maintenance-Decision View: Option Space, Placement-Debt Recurrence, and Dynamic Cohesion}\label{subsec:maintenance-decision}

Sections~\ref{subsec:nd-metrics} and \ref{subsec:phi-theta} characterized change cost by ``boundaries crossed by the feature'' ($N$, $D$) and ``dispersion of the feature's landing sites'' ($\Phi$, $\Theta$), but both presuppose that ``where the feature sits'' is given. The first-hand fact of maintenance practice is that a new feature or fix \textbf{could} go into several modules, and the choices differ vastly in subsequent change cost; worse, repeated ``convenient'' placements accumulate into software debt so that \textbf{the next correction is forced to include the cost of that old debt}. This section completes the decision view and identifies the common upstream of existing metrics (including our $N$, $D$, $\Phi$) as one dynamic variable---the feature cohesion $\Gamma$.

\stmt{Definition 15 (Option Space of Placements).} Given the logical feature $F$ served by change $\delta$, let $\Omega(F)$ be ``the set of modules where $F$ can reasonably be placed under architectural and organizational constraints''; $\lvert \Omega(F)\rvert$ is the number of placement options. The larger $\lvert \Omega\rvert$, the blurrier the feature--module boundary, the lower the cohesion tendency, and the higher the placement-decision risk.

Definition~15 turns ``which module should this go into'' from engineering intuition into a countable risk quantity: when $\lvert \Omega\rvert = 1$ (the feature strongly bound to a single module), placement is nearly deterministic; when $\lvert \Omega\rvert$ is large (the feature could be stuffed into any service or package), placement depends almost entirely on the developer's judgment of the day, and drifts systematically away from the cohesion-optimal position.

$\Omega(F)$ need not end at the module boundary of the application. The same logic can be computed in a business service or pushed down into the data warehouse; this is a pair of options of the placement space on the application/warehouse boundary: placed in the warehouse, historical data is cheap to compute but the change crosses teams and requires backfilling historical partitions; placed in the service, the reverse. The requirement pool of the authors' institution contains an example: the data source of a settlement-statement retrieval feature was switched from ``direct query on the big-data side'' to a ``business-service interface,'' the same feature moving the system in which it is computed. Here the placement decision changes not $\mathrm{dist}(m, m^{*})$ but the change level $\zeta$ itself---placed on the warehouse side, every later modification is a $\zeta = 3$ change (Section~\ref{subsec:data-lineage}). R$1'$ therefore covers only half of $\Omega$: it constrains the placement of code among modules; on the application/warehouse boundary the corresponding guardrail should take the level as its signal. We point out this correspondence without developing it.

\stmt{Proposition 11 (Recurrence of Placement Debt).} Let $m^{*}(F)$ be the ``cohesion-optimal module'' minimizing $F$'s future change cost. If $\delta$ is placed at $m \ne m^{*}(F)$, a placement debt $\rho_{\mathrm{place}}(F, m)$ is incurred, proportional to placement deviation and touched-unit count: $\rho_{\mathrm{place}} = \eta \cdot \mathrm{dist}(m, m^{*}) \cdot \lvert U\rvert$. This debt is not paid once but \textbf{recounted in every subsequent correction that touches $F$}---each such correction either works across the wrong boundary (paying extra $L$, $M$, $R$) or first performs a relocation refactoring to move it to $m^{*}$. With $\mathrm{Debt}(F, t)$ the present value of unpaid placement debt at time $t$,
\begin{align}
\mathrm{Debt}(F, t{+}1) &= \mathrm{Debt}(F, t) + \rho_{\mathrm{place}} \cdot \mathbf{1}\{\delta_t \text{ touches } F\} \cdot \mathbf{1}\{\text{not relocated}\} \notag\\
&\quad - \rho_{\mathrm{reloc}} \cdot \mathbf{1}\{\text{relocation completed this period}\} \tag{49}\label{eq:49}\\
C_{\mathrm{corr}}(F, t) &= C_{\mathrm{base}}(F, t) + \alpha_{\mathrm{debt}} \cdot \mathrm{Debt}(F, t) \cdot \mathbf{1}\{\delta_t \text{ touches } F\} \tag{50}\label{eq:50}
\end{align}
Equation~\eqref{eq:49} is the stock equation of placement debt; \eqref{eq:50} its surcharge on each correction's cost---the precise form of ``after software debt has accumulated, the next correction must include that cost'': the debt is not settled at the initial placement but recounted in every related correction until someone pays $\rho_{\mathrm{reloc}}$ to clear it (relocation to $m^{*}$). Under the $\mathrm{d}C/\mathrm{d}t$ framework, the $\alpha_{\mathrm{debt}} \mathrm{Debt}$ term of \eqref{eq:50} enters the $\Delta C$ of every related $\delta$, keeping the stock elevated by ``past misplacement''; it stacks on Proposition~6's ``absent maintenance, $\mathrm{d}C/\mathrm{d}t > 0$''---the former is the evil of the stock, the latter of the flow. Cunningham's technical-debt metaphor~\cite{b74} here acquires an exact compounding structure: the interest is not settled on coupon dates but charged with principal at the next related change.

\stmt{Definition 16 (Feature Cohesion, a Dynamic Variable).} Let $\Gamma(F, t) \in [0, 1]$ be, at time $t$, the concentration of feature $F$'s implementation across ``mutually cohesive modules'' (1 = fully concentrated, single ownership; lower = more scattered, blurrier ownership). $\Gamma$ is \textbf{dynamic}: a module's responsibility creep stuffs new duties into old modules with every change; ownership turnover changes ownership intuitions; the accretion of new features redefines ``which modules should work together''---all of these drift $\Gamma$ over time, with direction and speed determined by whether the team consistently enforces the discipline ``every change re-synchronizes ownership''~\cite{b8}.

\stmt{Proposition 12 (Contracts Lower Depth, but Cohesion Is the Fundamental Driver).} Interface contracts (anti-corruption layers, explicit APIs, data contracts) lower the \textbf{unit costs} $c_{\mathrm{ver}}$ and $c_{\mathrm{hop}}$ of $N$ and $D$ by folding implicit cross-layer calls into explicit single hops (echoing Proposition~8 and Section~\ref{subsec:data-nd}); yet contracts cannot create cohesion---in a feature-scattered system, contracts merely relabel the mess.

The qualitative direction is unambiguous: $N$, $D$, and $\Phi$ are monotone non-increasing in $\Gamma$. The higher the cohesion, the fewer boundaries a feature touches, the fewer levels it crosses, the fewer sites it scatters over---arguable from the definitions alone ($\Gamma = 1$ degenerates all three to 1; $\Gamma = 0$ reaches their scattered upper bounds), requiring no data. But in fixing this direction into a concrete functional form, this paper adopts a \textbf{parameterized interpolation assumption} rather than a derivation: between the two endpoints we interpolate linearly in $(1 - \Gamma)$, where $N_{\mathrm{spread}}$, $D_{\mathrm{spread}}$, and $\Phi_{\max}$ are system-dependent upper bounds at $\Gamma \to 0$, \textbf{free parameters awaiting per-system calibration}, not model outputs:
\begin{equation}\label{eq:51}
N(F) = 1 + (1 - \Gamma(F)) N_{\mathrm{spread}}, \quad
D(F) = 1 + (1 - \Gamma(F)) D_{\mathrm{spread}}, \quad
\Phi(F) = 1 + (1 - \Gamma(F)) \Phi_{\max} \tag{51}
\end{equation}
Contracts therefore lower the \textbf{unit cost} (intercept) of the cost curve, but the curve's \textbf{lower bound} is set by $\Gamma$: as $\Gamma$ falls over time, $N$, $D$, $\Phi$ rise even with unchanged contracts. Since $\Gamma$ is dynamic, the ``right contract depth'' itself shifts over time; a contract appropriate at $\Gamma_t$ may become a burden after the drift to $\Gamma_{t+k}$ (an anti-corruption layer introduced early for decoupling can become a tax on crossing superfluous boundaries after the feature has re-coalesced). Maintenance should monitor not the instantaneous $D$ but its \textbf{drift rate} relative to $\Gamma$---together with the debt recurrence of Proposition~11 this shows that the object of complexity governance is not a static snapshot but an evolving trajectory. Brooks's ``conceptual integrity''~\cite{b8} is the system-level dual of $\Gamma$: when a system loses its single conceptual model, the systemic decline of $\Gamma$ is paid for as the synchronized rise of $N$, $D$, and $\Phi$. Note that the linear shape of \eqref{eq:51} (rather than some concave, convex, or sigmoid alternative) is itself a modeling choice not yet empirically tested, and should be read as \textbf{a hypothesis awaiting calibration}, not an established law; in our empirical work this interpolation is further replaced by an empirically calibratable \textbf{placement regime law}---dispersion as a probability event predicted by change count and author concentration (see Section~\ref{subsec:limitations}, item 5).

\stmt{Proposition 13 (Acceptance Cost Driven by the Number of Touched Modules).} The verification/acceptance cost $V$ grows not only with touched units $\lvert U\rvert$ but with the \textbf{number of touched modules} $\lvert \mathrm{Mod}(\delta)\rvert$, usually superlinearly:
\begin{equation}\label{eq:52}
V = \nu (1 - a)\, \lvert \mathrm{Mod}(\delta)\rvert^{\gamma_{\mathrm{mod}}}, \qquad \gamma_{\mathrm{mod}} \ge 1 \tag{52}
\end{equation}
$\gamma_{\mathrm{mod}} \ge 1$ stems from the combinatorial explosion of cross-module integration testing: each additional touched module multiplies the inter-module interaction combinations to cover at least linearly, usually superlinearly~\cite{b3}. Equation~\eqref{eq:52} generalizes \eqref{eq:8} to module granularity---when $\lvert \mathrm{Mod}\rvert = 1$ it degenerates to the unit-level term of \eqref{eq:8}; henceforth, wherever acceptance cost is at issue, \eqref{eq:52} at module granularity replaces \eqref{eq:8} at unit granularity; the overlap-regression term \eqref{eq:48b} reinforces \eqref{eq:52} on the concurrency dimension: the more colliding modules, the more interfaces need extra regression. This lifts ``more modules touched, more acceptance cost'' from empirical observation to a structural factor of the $V$ component, and directly grounds the fitness-function design of Section~\ref{subsec:fitness}.

\para{Relations to prior factors.} Definitions~15--16 and Propositions~11--13 do not duplicate existing quantities: $\lvert \Omega\rvert$ is ``decision risk'' (uncertainty before placement), $\Gamma$ is ``the upstream driver of decision quality'' (the state after), and together with $\Phi$ (landing dispersion) and $\Theta$ (concurrent collision) they form the ``decision--state--concurrency'' layers; the module term \eqref{eq:52} of $V$ and the ripple term \eqref{eq:9} and dispersion term \eqref{eq:46a} of $R$ characterize the three amplifications ``acceptance--propagation--duplication.'' They bring ``placement decisions during maintenance'' and ``debt recurrence'' into the unified cost currency, and give the four paradigms of Section~\ref{sec:paradigms} a new comparative dimension---each paradigm is essentially a different constraint $\mathcal{K}$ used to shrink $\lvert \Omega\rvert$ and raise $\Gamma$: layering uses direction constraints to cut ``which layer'' options; DDD uses bounded contexts to cut ``which context'' options; microservices use team/deployment alignment to cut ``which service'' options.

\subsection{The Decision View: From Simple to Elaborate Placement Rules}\label{subsec:decision-view}

The propositions so far are \textbf{descriptive}---they say where cost comes from. This section assembles the proven results into one \textbf{normative decision rule}; the derivation starts from the simplest case and relaxes exactly one assumption per step. Wherever the reader stops, the rule in hand still holds.

\para{Step 0 | one landing site, touched once (simplest case).} Feature $F$ has exactly one sensible module and is touched exactly once. Then $\lvert \Omega\rvert = 1$, $N = D = \Phi = 1$: no debt, no decision---the cost is just the $\Delta C$ of that single change.

\para{Step 1 | one landing site, touched repeatedly (what ``placed right'' means).} In reality features are touched repeatedly. If every modification lands in the same module, per-change cost never rises: no debt is created. This is the operational meaning of a ``correct placement''---\textbf{not a one-time gain, but making every future modification no dearer}.

\para{Step 2 | wrong module, touched repeatedly (placement debt).} If modifications land at $m \ne m^{*}(F)$, then by \eqref{eq:49}--\eqref{eq:50} each related correction overpays $\alpha_{\mathrm{debt}} \mathrm{Debt}$, compounding per correction until cleared. A computable trade-off emerges: pay \textbf{once} $\rho_{\mathrm{reloc}}$ to relocate to the cohesive position, buying out the surcharge on \textbf{every} future correction.

\para{Step 3 | the feature already scattered ($\Phi > 1$).} Any change touching one site without synchronizing the other $\Phi - 1$ injects quality debt $d (\Phi-1) \lvert U\rvert$ per \eqref{eq:46b} and accumulates silent inconsistency per \eqref{eq:45}. Dispersion is not a static smell but a \textbf{debt stock that compounds continuously}.

\para{Decision rules and measurability strata.} When an agent chooses placement $m$ for change $\delta$, it should minimize expected total cost---the immediate $\Delta C(\delta \mid m)$ plus the debt increment (the placement-debt term of \eqref{eq:49} and the decay term of \eqref{eq:46b}). But measurability is asymmetric: \textbf{ex-ante measurable} are the option count $\lvert \Omega(F)\rvert$, the feature's historical landing count $\Phi$, module-ownership concentration (a proxy of $\Gamma$), and per-module historical change costs; \textbf{ex-post only} are the cohesion-optimal position $m^{*}$, the placement deviation $\rho_{\mathrm{place}}$, and the outstanding stock $\mathrm{Debt}$. The decision is therefore a robust rule under uncertainty; the model directly yields the following rules:

\begin{itemize}
\item \textbf{R$1'$ (anti-dispersion guardrail)}: when a change would introduce a new module for a feature \emph{and} the feature's probability of entering a dispersion regime has crossed this system's base rate, demand a placement rationale or a different placement---the guardrail fires only ``above this system's usual line,'' with thresholds fit from local data (regime law: $\mathrm{logit}\, P(\text{dispersion}) = \beta_0 + \beta_1 \log \mathrm{nMR} + \beta_2 \mathrm{GA}$; coefficients in Section~\ref{subsec:limitations}, item 5);
\item \textbf{R$2'$ (narrow first, encode later)}: when $\lvert \Omega(F)\rvert$ is large and $P(\text{dispersion})$ is high, narrow the placement options with boundary constraints before coding---what is narrowed is the true input of the regime probability (ownership clarity, author concentration), not any single cohesion score;
\item \textbf{$\Phi$-budget alarm}: when a feature's landing count crosses the P90 of its system's size band (banded by nMR), flag split or relocation candidates---$\Phi$ has no cross-system universal bound; the budget is a local quantity;
\item \textbf{Surface budget (requirement level)}: when the number of design surfaces a requirement touches exceeds the bound for its level, flag it for narrowing or splitting---the budget is banded by level, and a requirement with a data-pipeline change must devote one surface to the data side (Definition~17);
\item \textbf{R$3'$ (local-anomaly flag)}: when a feature's per-change size persistently exceeds its own baseline without a scope explanation, flag it for human review---a statistical alarm, not a claim of ``proof of debt'' (the feature-level quality-decay test was a null result; see Section~\ref{subsec:limitations}, item 5).
\end{itemize}

R$1'$--R$3'$ and the $\Phi$ budget all act on single changes. A requirement is a set of changes delivered for one purpose and needs a budget of its own; the level of Definition~2 gives it a very light form.

\stmt{Definition 17 (Requirement and Design-Surface Count).} The level of a requirement $R = \{\delta_1, \ldots, \delta_k\}$ is the highest level among its changes, and its design surface is the union of the surfaces touched by the changes:
\begin{equation}\label{eq:54}
\zeta(R) = \max_i \zeta(\delta_i), \qquad \mathrm{surf}(R) = \bigcup_i \mathrm{surf}(\delta_i) \tag{54}
\end{equation}
where $\mathrm{surf}(\delta)$ is the design surface touched by $\delta$ (team $\times$ artifact). The surface count is costly, hence a surface budget banded by level:
\begin{equation}\label{eq:55}
\lvert \mathrm{surf}(R)\rvert \le b(\zeta(R)), \qquad b(3) = b(1) - 1 \tag{55}
\end{equation}

Equation~\eqref{eq:55} is the requirement-level counterpart of the $\Phi$ budget: $\Phi$ constrains where a feature lands, \eqref{eq:55} constrains how widely a requirement spreads. It rests on two observations---requirement cycle time grows superlinearly in the number of design surfaces, and a $\zeta = 3$ requirement must devote one of its surfaces to the data side. The readings from the requirement pool (parent-requirement cycle time) are: 1 development leaf card 11 days, 2 cards 16 days, 3 cards 23 days, 4 or more 41 days (overdue rates 59.8\%, 67.4\%, 78.9\%, 77.1\%); holding the \textbf{business-side card count} fixed, requirements with a data-pipeline change take longer (1 card: 13 against 11 days; 2 cards: 34 against 16; 3 or more: 40 against 30; samples with a pipeline change 63, 49, 89), whereas holding the \textbf{total card count} fixed the two are close (1 card: 10 against 11 days; 2 cards: 13 against 16; 3 cards: 19 against 23; 4 or more: 41 against 41). Together the two readings are exactly the conclusion already met in Table~\ref{tab:level-components}---the level changes the surface count, not the duration of a single surface: once the data-side card is counted, little residual effect remains. The values of $b$ are single-institution readings; the extrapolable content of \eqref{eq:55} is the single direction $b(3) < b(1)$.

The operationalization of dispersion must fit the architecture's normative structure, on the principle \textbf{cross-layer does not count, cross-capability does}: layer crossing (frontend page $\to$ api $\to$ component; DDD layered single-repo adapter $\to$ application $\to$ domain) is norm, not dispersion---the former counts dispersion as touching $\ge 2$ pages, the latter as touching $\ge 3$ business package segments---the three operationalizations (module $\to$ page $\to$ business package) share one principle; out-of-sample evidence for the third case is in Section~\ref{subsec:limitations}, item 5 (viii). A data-warehouse script repository is the fourth case: scripts are named after their target table (\texttt{layer\_domain\_subject}), the placement unit is the business subject in that name, and crossings between the ODS $\to$ DWD $\to$ DWS $\to$ ADS layers do not count---here because the layers are normative (the data platform's review rules prescribe which layer each layer may read), not because they degenerate (Section~\ref{subsec:limitations}, item 5 (ix)).

This upgrades the fitness function of Section~\ref{subsec:fitness} from a ``gate checklist'' to a ``decision basis'': gates stop the worst cases, while R$1'$--R$3'$ and the $\Phi$ budget guide everyday placement with locally calibratable thresholds, extending into the review triage of Section~\ref{subsec:triage}---the same signals constrain agents at placement time and allocate human attention at review time.

\section{Derivations for Data Modeling}\label{sec:data}

Data models are the most underestimated source of software complexity. Code can be rewritten and architectures migrated, but once data is written it carries its history. Using the framework of Section~\ref{sec:model}, this section derives propositions showing that several classic rules of data modeling---constraints, normalization, aggregate boundaries, expand-contract---are not style preferences but necessary consequences of cost optimization. Section~\ref{subsec:data-lineage} then extends the same framework to data-warehouse pipelines, where the $\zeta = 3$ changes of Definition~2 live.

\subsection{Defining the Complexity of Data Models}\label{subsec:data-complexity}

\stmt{Definition 6 (Data Model).} A data model $\mathcal{D} = (E, R, \Sigma)$, where $E$ is the entity set, each entity $e$ carrying an attribute set $\mathrm{Attr}(e)$, domains $\mathrm{dom}(e, a)$, and a maximum cardinality $m_e$; $R$ the relation set; and $\Sigma$ the integrity constraints (keys, foreign keys, functional dependencies, check constraints, cardinality constraints).

\stmt{Definition 7 (Space of Legal Instances).} An instance $I$ assigns each entity a multiset of tuples. The space of legal instances is
\begin{equation}\label{eq:11}
\mathrm{Inst}(\mathcal{D}) = \{\, I : I \models \Sigma \,\} \tag{11}
\end{equation}

\stmt{Definition 8 (Data Complexity).} Without constraints, the size of the instance space is
\begin{equation}\label{eq:12}
\lvert \mathrm{Inst}_0(\mathcal{D})\rvert = \prod_{e \in E} d_e^{\, a_e \cdot m_e} \tag{12}
\end{equation}
($d_e$ the average domain size, $a_e$ the attribute count). Data complexity is its information content:
\begin{equation}\label{eq:13}
C_{\mathrm{data}}(\mathcal{D}) = \log_2 \lvert \mathrm{Inst}(\mathcal{D})\rvert \tag{13}
\end{equation}

Definition~8 means: data complexity equals ``the information needed to understand everything this schema allows.'' A field admitting arbitrary strings is more complex than an enum; a nullable field is twice as complex; an entity with $n$ independent nullable attributes grows as $2^n$. This is not a metaphor---it is a direct consequence of \eqref{eq:12}.

\subsection{Proposition: Constraints as Negentropy}\label{subsec:negentropy}

\stmt{Proposition 2.} Imposing an integrity constraint $\sigma$ reduces data complexity by $\mathcal{I}(\sigma \mid \Sigma_0)$, with $\mathcal{I}(\sigma \mid \Sigma_0) \ge 0$, equality iff $\sigma$ is implied by $\Sigma_0$. On a finite instance space $\mathcal{I}$ takes the worst-case log-cardinality ratio $\mathcal{I}(\sigma \mid \Sigma_0) = \log_2(\lvert\Sigma_0\rvert / \lvert\Sigma_1\rvert)$---the conditional mutual information under a uniform distribution; general distributions require instance-frequency weighting (note the distinction from the context volume $I(\delta)$ of \eqref{eq:6} and \eqref{eq:25}).

\begin{proof}
By \eqref{eq:13}, $C_{\mathrm{data}}(\mathcal{D} \cup \{\sigma\}) - C_{\mathrm{data}}(\mathcal{D}) = \log_2 \left[ \lvert \mathrm{Inst}(\mathcal{D} \cup \{\sigma\})\rvert / \lvert \mathrm{Inst}(\mathcal{D})\rvert \right]$. Since $\mathrm{Inst}(\mathcal{D} \cup \{\sigma\}) \subseteq \mathrm{Inst}(\mathcal{D})$, the ratio is the probability $p(\sigma \mid \mathcal{D})$, so the difference equals $\log_2 p(\sigma \mid \mathcal{D}) = -\mathcal{I}(\sigma \mid \Sigma_0)$. Conditional mutual information is non-negative, giving $\mathcal{I} \ge 0$, with equality iff $\sigma$ holds on every legal instance of $\mathcal{D}$, i.e., is implied.
\end{proof}

Proposition~2 restates ``constraint'' from administrative burden to \textbf{information source}: every constraint the database enforces cuts down the space of possibilities downstream code must handle.

\stmt{Proposition 3 (Net-Benefit Condition of a Constraint).} Constraint $\sigma$ is worth imposing iff
\begin{equation}\label{eq:14}
\mathcal{I}(\sigma \mid \Sigma_0) > C_{\mathrm{understand}}(\sigma) + C_{\mathrm{enforce}}(\sigma) \tag{14}
\end{equation}
where $C_{\mathrm{understand}}$ is the cost of understanding the constraint and $C_{\mathrm{enforce}}$ its runtime cost of enforcement.

Proposition~3 explains three classes of practice.

\para{First, primary and foreign keys are almost always worth it.} Their information content is large (eliminating $O(n^2)$-scale illegal combinations), the understanding cost minimal (semantically self-evident), and the enforcement cost amortized by indexes.

\para{Second, complex check constraints are often not worth it.} A business rule spanning five fields has large information content, but its understanding and maintenance costs are equally large, and business rules change---once written into DDL, changing them goes through expand-contract. The reason is clear: in practice business rules land more often in the application layer than the database layer, even though the latter is in principle safer.

\para{Third, implicit conventions are the worst form.} A convention like ``0 in this field means unset'' has zero information content (excludes no instance) yet charges every reader an understanding cost. Proposition~3 gives the verdict: net benefit negative. This quantifies ``make implicit conventions explicit'' beyond a style claim.

\subsection{Proposition: A Minimum-Description-Length Account of Normalization}\label{subsec:mdl}

The classic argument for normalization is ``eliminate update anomalies,'' but that states only the harm, not the price. MDL yields a quantitative criterion.

Let a relational schema carry the functional dependency $X \to Y$, with $\lvert Y\rvert$ the attribute count of $Y$, $n$ the tuple count, and $\lvert \mathrm{key}\rvert$ the encoding length of the referencing key.

Unnormalized, $Y$ is stored redundantly in every tuple: the data-part description length is $n \lvert Y\rvert$; the schema part is short.

Normalized, $Y$ is stored once and referenced by key: the data part is $\lvert Y\rvert + n \log_2 \lvert \mathrm{key}\rvert$, but the schema part grows by one table and one foreign-key constraint.

\stmt{Proposition 4 (Net Benefit of Normalization).} Ignoring the constant schema-description terms, the net benefit of normalization is
\begin{equation}\label{eq:15}
\Delta = (n - 1) \lvert Y\rvert - n \log_2 \lvert \mathrm{key}\rvert \tag{15}
\end{equation}
positive when $n > \lvert Y\rvert / (\lvert Y\rvert - \log_2 \lvert \mathrm{key}\rvert)$.

For typical values ($\lvert Y\rvert \approx 8$, $\log_2 \lvert \mathrm{key}\rvert \approx 5$) the threshold is about $n > 2.7$: \textbf{once a table has more than two tuples, normalization is a net benefit}. This is why normalization is almost always right in OLTP; and why data warehouses (huge $n$ but entirely different query patterns, plus wide-table scan advantages) need denormalization---not because normal form is wrong, but because \eqref{eq:15} omits the query-side join cost, which dominates analytical workloads. The accounting boundary of \eqref{eq:15} must also be noted: it counts only storage duplication, not the \textbf{update anomalies} normalization removes---in our currency that is the synchronization cost of \eqref{eq:46a} (unnormalized, every update must synchronize $n$ redundant copies, i.e., $\Phi$ goes from 1 to $n$). Hence \eqref{eq:15} is a lower bound on the benefit side; the true threshold is no higher than the value it gives, so the criterion is conservative.

The engineering value of Proposition~4: it turns ``to denormalize or not'' from a war of faith into a computable comparison---the benefit of \eqref{eq:15} against the extra cost of join queries.

\subsection{Theorem: Aggregate Boundaries Turn Multiplicative Cross-Aggregate Verification into Additive}\label{subsec:aggregate-theorem}

This is the paper's core result in the data-modeling direction, and a quantitative complexity-theoretic justification of the DDD rule ``one transaction modifies one aggregate'' (Vernon's first rule~\cite{b37}).

Let the system have two aggregates $A$, $B$ with state-space sizes $\lvert S_A\rvert$, $\lvert S_B\rvert$. Consider a business operation whose correctness requires the invariants of both $A$ and $B$.

\para{Case 1 (cross-aggregate transactions allowed).} The transaction must guarantee the joint invariant of $A$ and $B$, so exhaustive-equivalent verification must cover the space of state pairs; in addition, a cross-aggregate transaction carries the equivalent-verification burden of its coordination machinery (distributed commit, locking, dangling recovery):
\begin{equation}\label{eq:16}
V_{\mathrm{coupled}} = \lvert S_A\rvert \times \lvert S_B\rvert \cdot V_{\mathrm{unit}} + V_{\mathrm{coord}} \tag{16}
\end{equation}
with $V_{\mathrm{coord}}$ the equivalent-verification cost of the coordination machinery (0 for in-process cross-module transactions).

\para{Case 2 (single-aggregate transactions).} The operation lands in two local transactions, each verifying only one aggregate's state space; cross-aggregate consistency is borne by domain events and eventual consistency, whose price $C_{\mathrm{saga}}$ is priced in Section~\ref{subsec:saga} and entered into the ledger here:
\begin{equation}\label{eq:17}
V_{\mathrm{decoupled}} = (\lvert S_A\rvert + \lvert S_B\rvert) \cdot V_{\mathrm{unit}} + C_{\mathrm{saga}} \tag{17}
\end{equation}

Looking only at each transaction's own verification (the direct consequence of Vernon's first rule), the cost is $\max(\lvert S_A\rvert, \lvert S_B\rvert) \cdot V_{\mathrm{unit}}$---the single-transaction view of \eqref{eq:17}; the ledger below is the whole-business view.

\stmt{Theorem 1.} Under a model where exhaustive-equivalent verification is priced linearly in state-space size, introducing an aggregate boundary changes the cost of verifying cross-aggregate invariants from multiplication $\lvert S_A\rvert \cdot \lvert S_B\rvert$ to addition $\lvert S_A\rvert + \lvert S_B\rvert$; the net speedup term, excluding $C_{\mathrm{saga}}$ and $V_{\mathrm{coord}}$, is
\begin{equation}\label{eq:18}
\lvert S_A\rvert \cdot \lvert S_B\rvert - \lvert S_A\rvert - \lvert S_B\rvert = (\lvert S_A\rvert - 1)(\lvert S_B\rvert - 1) \tag{18}
\end{equation}
In the symmetric case ($\lvert S_A\rvert = \lvert S_B\rvert = s$) the whole-business speedup is $s^2/2s = s/2$ (500$\times$ at $s = 1000$; 5$\times$ at $s = 10$); the single-transaction view gives $\min(\lvert S_A\rvert, \lvert S_B\rvert)$, optimistic by a factor of 2 over whole-business accounting in the symmetric case.

\begin{proof}
Subtract \eqref{eq:17} from \eqref{eq:16} and use the identity $\lvert S_A\rvert\lvert S_B\rvert - \lvert S_A\rvert - \lvert S_B\rvert + 1 = (\lvert S_A\rvert - 1)(\lvert S_B\rvert - 1)$.
\end{proof}

Two qualifications. First, the multiplicative pricing of \eqref{eq:16} assumes ``joint invariants must cover the state-pair space exhaustively or formally''---compositional reasoning, property-based testing, and invariant decomposition can come in below exhaustive cost, so \eqref{eq:18} is the \textbf{upper-bound benefit} under exhaustive pricing; under property testing the speedup is discounted by the fraction of decomposable invariants. Second, the ledger is symmetric here: the coupled side carries $V_{\mathrm{coord}}$, the decoupled side $C_{\mathrm{saga}}$; neither side omits the other's overhead (boundary criterion in \eqref{eq:20}).

Theorem~1 says three things.

\para{First, the benefit grows with aggregate size.} If $\lvert S_A\rvert = \lvert S_B\rvert = 10$, the whole-business speedup is 5 (single-transaction view: 10); at 1000 it is 500 (single-transaction view: 1000). This is the mathematical reason ``DDD pays off markedly on large systems but imperceptibly on small ones,'' and it explains the two-sided finding of \"Ozkan et al.'s action research that ``DDD does improve the system but brings learning costs''~\cite{b39}.

\para{Second, the benefit sits in verification, not understanding.} Note: if understanding cost is priced at $\log_2 \lvert S\rvert$, both coupled and decomposed are additive ($\log_2(\lvert S_A\rvert \cdot \lvert S_B\rvert) = \log_2 \lvert S_A\rvert + \log_2 \lvert S_B\rvert$) with no difference. The difference appears only where one must \textbf{exhaust} or \textbf{prove}---testing, formal verification, incident forensics. The literature often blurs this distinction, but it determines where aggregate boundaries pay: large for ``must guarantee correctness,'' small for ``must read the code.''

\para{Third, aggregates should be small.} By the additive terms of \eqref{eq:17}, an operation's verification cost is dominated by the larger aggregate. Vernon's second rule (design small aggregates) is thus not aesthetics but keeping the dominant term small: a distribution where 70\% of cases have only the root entity plus value-type attributes and the other 30\% contain 2--3 entities~\cite{b37} keeps the additive term controllable.

\subsection{The Price of Saga: Coupling Projected onto the Time Dimension}\label{subsec:saga}

Restricting to single-aggregate transactions is not free. The cross-aggregate consistency requirement does not disappear; it moves from space (joint state) to time (sequences of intermediate states).

Let a business operation decompose into $k$ local transactions, each with a forward and a compensating action. The added complexity of Saga is
\begin{equation}\label{eq:19}
C_{\mathrm{saga}} = \log_2 \prod_{i=1}^{k} \lvert S_{\mathrm{mid},i}\rvert + \kappa \cdot P(\mathrm{comp\_fail}) \cdot k \tag{19}
\end{equation}
The first term is the information content of the intermediate state space---at any moment the system may sit in a partially completed state of the $k$ transactions; the second is the cost of handling compensation failure, with $P(\mathrm{comp\_fail})$ the probability that a compensating action fails.

Garcia-Molina and Salem introduced Saga as an \textbf{intra-database} long-transaction optimization where compensation is semantically equivalent (rolling back an uncommitted write)~\cite{b31}. Across services, compensation is often not semantically equivalent: the inverse of a debit is a refund, involving fees, time windows, and irreversible external side effects. This residue is an ineliminable cost that must be modeled separately, not wished away as ``eventual consistency.''

Theorem~1 and \eqref{eq:19} combine into a full trade-off. Comparing \eqref{eq:16} and \eqref{eq:17} (with $V_{\mathrm{unit}}$ the cost of verifying one unit of state space), the boundary pays when
\begin{equation}\label{eq:20}
(\lvert S_A\rvert - 1)(\lvert S_B\rvert - 1) \cdot V_{\mathrm{unit}} > C_{\mathrm{saga}} - V_{\mathrm{coord}} \tag{20}
\end{equation}
that is, only when the aggregates' state spaces are large enough that the net speedup term \eqref{eq:18} exceeds the Saga overhead (net of the coordination burden the coupled side would have paid anyway). Note the direction in which $V_{\mathrm{coord}}$ enters the right-hand side: the higher the coordination cost of coupled transactions, the more the boundary pays---symmetric accounting only strengthens, not weakens, Theorem~1. This gives ``when to split'' a computable criterion instead of ``it depends''; a worked numerical example is in Section~\ref{subsec:worked-example}.

\subsection{The Complexity of Schema Evolution}\label{subsec:schema-evolution}

The evolution cost of a data model differs in kind from code evolution: old versions of code can be deleted; old versions of data must be accommodated.

Under Ambler and Sadalage's expand-contract pattern~\cite{b56}, an incompatible schema change passes through three states: expand (add the new shape; old code keeps working), migrate (dual-write, backfill, dual-read verification), contract (delete the old shape; the rollback path disappears). Every intermediate state must be simultaneously backward compatible (new code reads old data) and forward compatible (old code reads or ignores new data).

Evolution complexity is a dimension product:
\begin{equation}\label{eq:21}
C_{\mathrm{evo}} = \log_2 \bigl( V_{\mathrm{deploy}} \times V_{\mathrm{schema}} \times R_{\mathrm{rollback}}\bigr) + \sum_i C_{\mathrm{verify}}(\mathrm{state}_i) \tag{21}
\end{equation}
where $V_{\mathrm{deploy}}$ is the number of coexisting application versions during rollout, $V_{\mathrm{schema}}$ the coexisting schema versions, and $R_{\mathrm{rollback}}$ the rollback paths that must be kept. The second term is the verification cost of each intermediate state.

Equation~\eqref{eq:21} explains four practical difficulties.

\para{First, why ``AI can write migration scripts'' does not mean ``AI can safely evolve data models.''} Script generation is the $W$ component; the bulk of \eqref{eq:21} sits in $V$ and $R$. The latter require knowing ``which code still reads the old shape,'' ``is the backfill idempotent,'' ``will lock contention block the whole FIFO queue''---information not in the script but in the system's runtime state.

\para{Second, why the contract stage is the most dangerous.} After contraction $R_{\mathrm{rollback}}$ drops to zero: reversibility is gone. By Corollary~1, the harder the boundary the more information completeness the decision needs, yet contraction executes an irreversible operation exactly when information is least complete (old versions offline, unobservable). Contraction must therefore wait until ``deployed code reads only the new shape, the backfill has no inconsistent rows, and observability has been in place and stable for days.''

\para{Third, why same-name field re-semantization is the most dangerous change.} It leaves the $V_{\mathrm{schema}}$ count unchanged (the field name did not change), triggers no structural check, yet makes old and new code interpret the same bytes differently. Detection can rely only on contract tests and semantic assertions, never on schema diff.

\para{Fourth, expand-contract changes shape inside a data warehouse.} The incompatible change of a business database is ``expand--migrate--contract''; inside a warehouse the same consideration appears as ``build a new table--backfill--rename'': historical partitions must be recomputed under the new definition, so altering a column in place is not practical; one builds a new table, backfills the historical partitions, then switches by renaming, and the rollback script renames back. In the warehouse script repository of the authors' institution (1,665 deployment scripts, 378 requirements), the table-swap requirements that can be linked to requirement cards number 32 (7 parent requirements) with a parent cycle of 39 days; column-type changes 32 (8 parents) with 28 days; table or column drops 20 (7 parents) with 42 days---all these parents overdue; the 251 (48 parents) containing only additions (creating tables, adding columns) take 12 days, 64.9\% overdue. The parent samples are 7--8 each; only the direction can be read. Rollback scripts are rare: of all table-swap requirements (37) only 27\% carry one (37\% in 2026), column-type changes (38) 11\%, drops (26) 23\%---by \eqref{eq:21}, this is $R_{\mathrm{rollback}}$ silently set to zero, and precisely the class of operation that is most dangerous at the contract stage (see the second point above).

\subsection{Proposition: Data Constraints as an Upfront Reducer of Code Complexity}\label{subsec:constraint-reducer}

\stmt{Proposition 5.} Let entity $e$ have $n$ mutually independent nullable attributes, and suppose business code must handle all legal combinations. Then the branch-complexity lower bound of the code is
\begin{equation}\label{eq:22}
\mathrm{CC}_{\mathrm{code}} \ge 2^n - 1 \tag{22}
\end{equation}
If $m$ of them carry NOT NULL constraints and there exist $k$ cross-attribute check constraints, then
\begin{equation}\label{eq:23}
\mathrm{CC}_{\mathrm{code}} \ge 2^{\, n - m} - k \tag{23}
\end{equation}

The load-bearing premise is ``business code must distinguish all $2^n$ legal combinations'' (exhaustively defensive programming); systems built with default-value collapsing, aggregate validation, or lazy evaluation do not satisfy it, in which case \eqref{eq:22} and \eqref{eq:23} should be read as ``a risk upper bound for the un-collapsed case,'' not a universal lower bound.

\begin{proof}
Each independent nullable attribute doubles the legal state count. To distinguish all $2^n$ legal states, a binary decision tree needs at least $2^n - 1$ internal decision nodes (leaves minus one); NOT NULL constraints halve the state count; each check constraint excludes a subset of non-null states, removing at most $k$ leaves. Here $2^n - 1$ is a lower bound on \textbf{branch/decision nodes}, aligned with but not equal to McCabe's cyclomatic number (which counts linearly independent paths), so the proposition gives a lower-bound approximation of branch complexity.
\end{proof}

Proposition~5 yields a counterintuitive corollary: \textbf{eliminating one illegal state at the database layer eliminates a family of branches at the code layer}. This runs against engineering intuition---most teams put constraints in the application layer for ``flexibility,'' at the price of every consumer re-implementing the same defensive logic, scattered across services, incurring the propagation cost of \eqref{eq:9}.

Proposition~5 also explains why strongly typed languages and functional modeling win in long-term maintenance: types are compile-time constraints whose $\mathcal{I}(\sigma)$ is re-asserted for free at every compile.

\subsection{The Data-Modeling Counterparts of Interface Count and Call Depth}\label{subsec:data-nd}

``Interface'' at the data layer is contract: foreign keys of a relational schema, fields of a message schema, or references between aggregates are ``data interfaces.'' The number of entities/aggregates a feature participates in is exactly its data-side interface count $N_{\mathrm{data}}$; the levels a transaction must join across or coordinate across are the data-side call depth $D_{\mathrm{data}}$. The $N \cdot D$ cross term of Proposition~7 corresponds here to ``the workload of consistency reasoning across $N$ aggregates at depth $D$'': guaranteeing an invariant over $N$ aggregates costs verification that grows in $N \cdot D$. The aggregate boundary of Theorem~1 is decisive precisely because it pushes $D_{\mathrm{data}}$ down to 1 inside the consistency boundary (one aggregate = one consistency boundary), eliminating most $N \cdot D$ cross terms. Conversely, a ``wide and deep'' transaction across many aggregates forgoes the speedup of Theorem~1 \emph{and} bears the cross term of $M$ in \eqref{eq:42}---a quantitative criterion for ``should this aggregate be split'' at the data-modeling level, fully consistent with the code level.

\subsection{Data Pipelines: Change Propagation Along the Lineage}\label{subsec:data-lineage}

Level $\zeta = 3$ of Definition~2 singles out a class of changes: they alter not one table but the tables and processing along a chain. A warehouse refines data layer by layer from the ingestion layer (ODS) through a detail layer (DWD) and a summary layer (DWS) to application-facing result tables (ADS), with dimension tables (DIM) joined repeatedly at every layer; each layer is produced by scheduled jobs, and jobs depend on one another through tables. Here ripple (the $R$ component) takes a shape different from that of the code dependency graph, and verification is no longer something the changer can complete alone.

\para{Three quantities on the lineage.} Take processing jobs as nodes and ``job reads table'' as edges; this gives the lineage graph. For a job, the \textbf{upstream depth} $U$ is the number of jobs on the longest path one must trace back to understand it, the \textbf{downstream depth} $D_{\mathrm{fan}}$ the longest path along which a change to it propagates, and the \textbf{same-layer chain length} the longest stretch of that path falling inside one layer (counted in tables, the table itself included). We parsed all offline processing scripts of the data-platform script repository of the authors' institution, first with regular expressions and then by rebuilding the graph from SQL syntax trees: after deduplication to one producing job per table, the graph holds 755 MaxCompute jobs, one node per job. Checked job by job against the regular-expression graph (829 nodes, 31 of them not MaxCompute jobs and 47 with a wrongly identified output table), 95\% of upstream depths are identical (719 / 755) and the P75, P90, and maximum agree. The readings below are all from the syntax-tree graph (Table~\ref{tab:lineage-readings}).

\begin{table}[t]
\centering
\footnotesize
\caption{Structural readings of the warehouse lineage (755 jobs, single institution).}
\label{tab:lineage-readings}
\begin{tabular}{p{5.0cm}p{3.7cm}p{6.4cm}}
\toprule
Reading & Value & Meaning \\
\midrule
Upstream depth $U$: median / P75 / P90 / max & 4 / 6 / 8 / 16 & nominally only four layers, ODS $\to$ DWD $\to$ DWS $\to$ ADS \\
Longest chain & 15 hops, 12 of them same-layer & 5 hops dimension table to dimension table, 7 hops summary layer to summary layer; only 3 cross-layer \\
Same-layer reads as a share of all read relations & 14.6\% (353 / 2,420) & few same-layer edges, yet most hops of the longest chain \\
Share of tables with same-layer chain $\le 4$ (DIM / DWS) & 95\% / 96\% & chain length counted in tables, itself included; the bound 4 is the 95th percentile of the two layers \\
Application-layer jobs: own lines / lines of the upstream closure (median) & 62 / 2,838 & 46 times as much code to read as the job itself \\
Time-window copies of one logic & 76 logics with 3 or more copies, 251 tasks & written once each for day, week, and month \\
\bottomrule
\end{tabular}
\end{table}

\stmt{Proposition 14 (Ripple and Externalized Verification of Pipeline Changes).} Let $\delta$ be a change of level $\zeta = 3$, $T$ the table it alters directly, $\mathrm{Down}(\delta)$ the set of processing jobs that depend on $T$ directly or indirectly in the lineage, $\mathrm{Back}(\delta)$ the historical partitions that must be recomputed under the new definition, and $\mathrm{Cons}(\delta)$ the downstream consumers (reports, risk rules, metric services). Then
\begin{align}
R(\delta) &= \rho_0\, \lvert \mathrm{Down}(\delta)\rvert + \rho_{\mathrm{bf}}\, \lvert \mathrm{Back}(\delta)\rvert + \sum_{c \in \mathrm{Cons}(\delta)} V_{\mathrm{recon}}(c) \tag{56}\label{eq:56}\\
t_V(\delta) &\ge t_{\mathrm{sched}}(\delta) + t_{\mathrm{run}}(\delta) \tag{57}\label{eq:57}
\end{align}
and the executable verification coverage within a session, $a_{\mathrm{ver}}(\delta)$, does not exceed the stretch of the pipeline that a replay environment (test partitions, sample data) reproduces; hence the verification budget of \eqref{eq:29} cannot be settled before the change is delivered---the correctness of $\delta$ can be decided only after the upstream jobs have run on schedule, the backfill has completed, and reconciliation has passed. Script generation itself belongs to the $W$ component and is only a small item of the total cost of such a change.

\begin{proof}
The three terms of \eqref{eq:56} correspond to the three classes of objects a $\zeta = 3$ change must handle together (Definition~2): downstream derived jobs must be rerun, $\lvert \mathrm{Down}\rvert$ of them; historical partitions must be recomputed, $\lvert \mathrm{Back}\rvert$ in size; and each consumer must be reconciled once. Verification can complete no earlier than the time at which the upstream jobs are scheduled to run plus the running time of the backfill, which is \eqref{eq:57}. Before the scheduled run, any check executed within a session covers at most the stretch of processing that the replay environment reproduces, so $a_{\mathrm{ver}}$ is bounded above by it; substituting into \eqref{eq:8}, the verification beyond $a_{\mathrm{ver}}$ must wait until the time of \eqref{eq:57}, and therefore the $V_{\mathrm{budget}}$ of \eqref{eq:29} cannot be settled before delivery.
\end{proof}

The readings from the requirement pool agree with \eqref{eq:57}. Pipeline leaf cards have the highest share submitted for test later than planned among the three levels (37.1\%, against 27.9\% for plain code); the median duration from submission for test to test completion is 0 days, with 75.1\% completed the same day (plain code 34.0\%)---time is not spent waiting in the verification step but waiting for upstream. Paired within the same parent requirement (183 pairs), pipeline cards take 11 days and business-side cards 18 days, and the pipeline card is the longer one in only 23\% of pairs: a single card is not dearer; the parent requirement it belongs to is (Table~\ref{tab:level-components}, Definition~17).

\para{Where the complexity lies.} The deepest chain in the graph shows the source. It has 16 jobs and 15 hops, 12 of them same-layer dependencies. Five hops are dimension table reading dimension table: each ``extended'' dimension table reads the extended table above it only to carry along a few columns of the upstream entity---tracing column by column, only 8 of the 84 columns of the shop extension table come from the merchant extension table, and only 18 of the 117 columns of the device extension table genuinely belong to the shop. Seven hops are summary layer reading summary layer: one operating metric is rolled up level by level by device, shop, merchant, and partner, each level a separate job of about 300 lines that reads the previous level's table and alters the grouping keys; moreover this stretch of logic exists in day, week, and month copies. Layering accounts for only 3 of the hops. This is the mechanism of Propositions~9 and~12 of Section~\ref{subsec:phi-theta} as it appears on the data side: multiple copies of one logic ($\Phi > 1$) stacked on the depth created by same-layer chaining, so that every change of a metric definition must be synchronized in several places, each of which must be read down along the chain. Version numbers are the direct evidence---of the 48 tasks with upstream depth $\ge 10$, the 25 with version $\ge 10$ (median version 16) include 24 belonging to this metric family and its reports; the monthly jobs of this family are at versions 15--17 and the terminal report at 19, against a median of 4 for all tasks.

\para{Two readings that do not hold.} First, the overall correlation between depth and version number is very weak (Spearman $+0.11$): the relation is of the threshold type, visible only above an upstream depth of 10, not linear. Second, requirement-level overdue rates show no gradient with depth: when the deepest job a requirement touches has upstream depth 1--3 the overdue rate is 66.7\%, at depth 4--6 77.3\%, at 7--9 82.4\%, and at 10 or more 71.1\% (18, 23, 19, and 40 leaf cards). The largest upstream closure is only about 8,000 lines, within the loadable range of a large-context agent---the depth cliff of \eqref{eq:44} is not the main contradiction here; the difficulty of maintenance comes from same-layer chaining compounded by multiple copies, not from ``too much to read.''

\para{The same thing seen from the merges.} The lineage graph is parsed statically from the scripts. Take another instrument---the merge requests of the version history over the same scripts---and the reading points to the same place. Group the 1,226 mainline merges of the script repository (2023--2026) by requirement and assign each script to the business subject named in its target table (the \texttt{domain.subject} of \texttt{layer\_domain\_subject}, read from names only, never from script content; the 18\% of scripts whose names carry no table take no part); a requirement touching three or more subjects counts as dispersed. This yields 275 requirements, and among the 140 with at least two merges 39\% are dispersed. More than half of the dispersion comes from copies: 26.5\% of the scripts that landed on the mainline and could be assigned to a subject are synchronization scripts copying existing tables to search, row-store, and analytical engines (recognized by engine directory and naming markers); 29 of the 55 dispersed requirements cross three subjects only because of these scripts, and without them the share falls to 19\%. That is, the main way a requirement spreads on the data side is not by writing its logic into several subjects but by copying the same tables to several engines---two sides of one phenomenon with the ``multiple copies'' shown by the longest chain. Five further merges land in 13--42 subjects at once (75--2,452 scripts): directory migrations and whole-layer synchronizations. One reading must be recorded: 67.5\% of the landed merges cross one layer only and 32.5\% two or more---layer-by-layer processing is the direction the norms allow, not the shape of most merges; this section does not count ``how many layers are crossed'' (see below) because the layers are normative, not because they lack contrast.

\para{A reasonable scope for $\zeta = 3$.} The three quantities give three directly countable budgets. The first is the degree of change, counted in deployment scripts: the median number of scripts per requirement is 2 (P90 8); among the 253 leaf cards that can be linked to requirement cards, the 32 with 8 or more scripts have an overdue rate of 90.6\% and are submitted for test later than planned 75.0\% of the time, against 63\%--75\% for 1--7 scripts---the Spearman correlation between script count and cycle time is only $+0.17$: a step, not a slope (prediction F7). The second is downstream fan-out, counted in the downstream jobs of the altered table. The third is same-layer chain length: for 95\%--96\% of the tables in the DIM and DWS layers the chain does not exceed 4 tables (the table itself included), which is where the bound comes from. The first two are ex-ante proxies for the scale of the right-hand side of \eqref{eq:56}---the more scripts are altered and the wider the downstream of the altered tables, the more downstream jobs must be rerun and partitions recomputed; the third is the data-side counterpart of \eqref{eq:44}---there, call depth times cost per hop exceeds context capacity; here, upstream depth times reading per job.

The chain can be shortened. The roll-up chain can be merged into one job with GROUPING SETS (one scan computing every level), and the extended dimension tables can be computed directly from their base tables instead of feeding one another level by level. We recomputed both refactoring variants on the lineage graph: the upstream depths of the three extended dimension tables on this chain would fall from 4, 5, 6 to 4, 4, 4, and the number of tasks with upstream depth $\ge 10$ in the whole repository from 48 to 32. This is a computation on the graph; the refactoring has not been deployed, and its effect is listed as prediction F8.

\para{Relation to the existing components.} Equation~\eqref{eq:56} merges \eqref{eq:46a} and \eqref{eq:48c} on the data side: $\lvert \mathrm{Down}\rvert$ is the number of sites in ``fix one place, synchronize $\Phi$ places'' unfolded along the lineage, and \eqref{eq:57} is the serialization wait of \eqref{eq:48c}---with the object of the wait changed from a hot module to the scheduler. Here $N_{\mathrm{data}}$ and $D_{\mathrm{data}}$ of Section~\ref{subsec:data-nd} mean ``the number of tables one processing step takes part in'' and ``the number of processing layers along the lineage.'' Refining layer by layer along the lineage is normative behavior (the data platform's review rules prescribe which layer each layer may read); what should be measured is therefore not ``how many layers are crossed'' but same-layer chain length and downstream fan-out.

\section{Cost-Profile Comparison of the Four Architectural Paradigms}\label{sec:paradigms}

Section~\ref{subsec:paradigm-special-cases} gave the unified positioning of the four paradigms. This section unfolds their cost profiles: where each puts complexity, who bears it, and at what point in the lifecycle it is paid.

\subsection{Layering: Propagation Suppression with Uniform Payment}\label{subsec:layering}

Dijkstra's motivation was verifiability: unidirectional inter-layer dependencies degrade global correctness proofs to per-layer induction~\cite{b29}. In the cost model this lowers $R$---the propagation radius of a change is truncated at layer boundaries.

But layering also introduces two costs. One is \textbf{pass-through cost}: a request crossing $k$ layers must build a local model at each, and $M$ grows with $k$. When each layer merely instantiates objects and forwards, we get the architecture sinkhole; Richards's rule of thumb: under 20\% sinkhole requests is acceptable, at 80\% layering does not apply~\cite{b32}. The other is \textbf{constraint softening}: layer boundaries are soft---violations do not fail, they merely look bad. Cockburn's critique is direct: layering ``promises that business logic will not leak into new layers, but when the promise is broken there is no mechanism that can detect it''~\cite{b33}.

Clean Architecture's relative advantage lies here: it writes the constraint as a single statically checkable assertion (dependencies point inward only), turning $\mathcal{K}$ from ``convention'' into ``executable check''~\cite{b35}. Onion Architecture gave the operational criterion earlier---the application core compiles and runs without the infrastructure~\cite{b34}. In the cost model this lowers the $A$ component (ambiguity) by an order of magnitude.

\subsection{Modular Monolith: Paying Where Reversibility Is Highest}\label{subsec:modular-monolith}

The modular monolith's cost profile is ``low fixed cost + moderate propagation cost.'' It introduces no network, so $R$ gains no distributed term; it introduces module boundaries, so $R$'s compile-time term falls. Simon Brown's argument: modularity is a precondition, not a by-product of microservices---``if you can't build a well-structured monolith, what makes you think microservices are the answer.''

Shopify's Packwerk experience offers a rare negative-result disclosure: on a roughly ten-million-line Rails monolith, the ideal dependency graph designed around ``business domains'' failed in practice, because ``code has a strong pull toward the feature direction''---the units that can run independently are feature slices, not domain concepts. The eventual compromise: components as mental units, packages as dependency-graph units~\cite{b57}.

In the model, this means the feasible partition set $\mathcal{P}(G)$ is constrained by \textbf{independent runnability}, which is decided by the physical boundaries of build and test, not purely by semantics. This is an important addition to the $\mathcal{K}$ of \eqref{eq:10} in Section~\ref{subsec:paradigm-special-cases}---constraints come not only from organization and deployment but also from the toolchain.

\subsection{Microservices: Pay Up Front, Tail Risk Later}\label{subsec:microservices}

The microservice cost profile is ``high fixed cost + low propagation cost + high verification cost.'' Fowler's three prerequisites---provisioning servers within hours, basic monitoring with fast rollback, an application deployment pipeline finishing within two hours~\cite{b58}---correspond in the cost model to \textbf{capitalizing} the $\nu$ term of \eqref{eq:8} and the $\rho_0$ term of \eqref{eq:9} up front.

The crux is amortization of the fixed cost. With platform fixed cost $F$ and $k$ services, the per-change platform cost is $F/k$. Only when change volume is large enough does $F/k$ fall below the monolith's propagation cost. Small teams are almost always net-negative, not from poor execution but because \textbf{the fixed cost cannot be amortized}.

The evidence supports this. Soldani et al.'s review classifies the pains as operations/monitoring overhead, testing and debugging complexity, cross-service data consistency, network latency, and organizational maturity demands~\cite{b40}; their replication four years later found storage-related pains significantly down as tooling matured, but \textbf{development-dimension pains, complexity above all, rose sharply}~\cite{b41}. Tools dissolved friction, not cognitive cost. Simhandl et al.'s eye-tracking experiment gives physiological evidence: on the microservice version of the same trading system, locating a feature required significantly more visual effort and time, with more bottom-up comprehension strategies~\cite{b42}.

In model language, microservices swap $R$ from compile-time propagation to network propagation, and $M$ from ``read the code'' to ``read the code + read the contracts + read the topology.'' The latter's cost is severely underestimated because it lives in no single repository.

\subsection{DDD: Paying at the Semantic Layer}\label{subsec:ddd}

DDD's profile is ``highest up-front cost + lowest semantic ambiguity.'' Evans's central claim: the root of software complexity is the complexity of the domain itself; code structure should be isomorphic to the domain model, with a ubiquitous language eliminating translation loss~\cite{b36}.

In model terms, DDD acts mainly on two parameters: $A$ (semantic axis) and $n$ (state bits). Bounded contexts eliminate semantic conflict by explicitly delimiting ``the scope within which a model is valid''---the same word may and should denote different models in different contexts; aggregates lower the per-transaction state-bit count through small boundaries (Theorem~1).

DDD's price is equally clear. \"Ozkan et al.'s action research reports an mTAM score of 84 (``acceptable,'' grade B), but the authors state plainly: \textbf{DDD itself introduces a degree of complexity and cognitive load that constitutes a barrier to entry}~\cite{b39}. Their systematic review adds that a substantial share of studies lack empirical evaluation, with the main challenges being difficulty of onboarding and the professional threshold~\cite{b38}.

In Axiom~4 terms: DDD does not eliminate complexity; it moves complexity from ``code organization'' to ``modeling discipline and team learning,'' and shifts the payment point from continuous to up front. The direction of transfer is the same as microservices, but the layer differs---microservices transfer to the network, DDD to semantics.

\subsection{A Comparison of Complexity Transfers}\label{subsec:transfer-comparison}

\begin{table}[t]
\centering
\footnotesize
\caption{Complexity transfers of the four paradigms.}
\label{tab:complexity-transfer}
\begin{tabular}{p{2.0cm}p{2.35cm}p{2.5cm}p{2.6cm}p{2.6cm}}
\toprule
Dimension & Layering & Modular monolith & Microservices & DDD \\
\midrule
Where it lives & inside code & module boundaries & network boundaries & model boundaries \\
Component mainly reduced & $R$ & $R$, $L$ & deployment coupling & $M$, $n$ \\
Component mainly raised & $M$ (layer crossing) & --- & $R$, $V$, $S$ & up-front $M$ \\
Bearer & developers & developers + module owners & platform/SRE + on-call & domain experts + architects \\
Payment point & continuous, uniform & continuous, concentrated on cross-module changes & up front + continuous + tail debugging & up front + tail compounding \\
Failure mode & sinkhole, constraint decay & boundary rot & distributed monolith & model pollution \\
Constraint hardness & soft & semi-hard & hard & hardest \\
$N$ (typical) & low (same layer or single module) & medium (1--3 modules/packages) & high (5--15+ service endpoints) & medium (across bounded contexts) \\
$D$ (typical) & low (in-process stack 3--7) & low (in-process stack) & high (distributed chain 4--10) & medium (cross-context, usually below microservices) \\
$\Phi$ (typical) & medium (cross-cutting concerns easily duplicated per layer) & low--medium (module cohesion suppresses, cross-cutting still scatters) & high (rules/contracts copied across services) & low (converges within one context) \\
$\Theta$ (typical) & low (changes spread across layers) & medium (hot modules concentrate) & low--medium (services shard naturally; shared libraries/gateways hot) & low (context boundaries isolate modification sets) \\
\bottomrule
\end{tabular}
\end{table}

Through the $N$--$D$ metrics, the typical $N$ and $D$ of microservices and cloud-native far exceed the monolith's (Proposition~8): a ``simple'' microservice feature often coordinates 5--15 services across a 4--10-hop distributed chain, while the equivalent monolith feature crosses 1--3 packages and 3--7 in-process layers. The paradigm does not eliminate $N$ and $D$; it changes their unit costs $c_{\mathrm{ver}}$ (verify) and $c_{\mathrm{hop}}$ (understand)---the quantitative form of the ``complexity transfer'' of Section~\ref{subsec:nd-metrics}, and the reason equating ``more services'' with ``simpler'' is a misjudgment. Adding $\Phi$ and $\Theta$ completes the portrait: microservices have high $\Phi$ because rules/contracts are copied across services (features scattered; every local change quietly injects quality debt, Proposition~9) yet low $\Theta$ because service boundaries shard naturally; the modular monolith is the converse---lower $\Phi$, but hot modules concentrate changes, raising $\Theta$ (the merge bottleneck of Proposition~10). ``Microservices are more complex'' and ``monoliths collide more'' are thus different projections of the same quantities ($N/D/\Phi/\Theta$) onto different paradigms, not two independent claims.

Three regularities emerge from Table~\ref{tab:complexity-transfer}.

\para{Regularity 1: complexity shifts along payment time, not total volume.} Layering and the modular monolith pay uniformly---low pain but continuous; microservices and DDD pay up front plus tail risk. This explains small and large teams' opposing evaluations of the same architecture---they are feeling different segments of the payment curve.

\para{Regularity 2: the harder the boundary, the more one-shot the decision.} By Corollary~1, hard boundaries have low reversibility and must be decided when information is most complete. This also justifies ``start with a modular monolith; extract services only when clearly needed.''

\para{Regularity 3: the paradigms form a partial order in constraint strength.}
\begin{align*}
&\text{layering (direction)} \subset \text{modular monolith (granularity + checkable dependencies)}\\
&\subset \text{DDD (semantic self-consistency)}\\
&\subset \text{microservices (network + organization + data alignment)}
\end{align*}
Each step rightward tightens the feasible partition set $\mathcal{P}$ while adding terms to $c(\cdot)$. A stronger constraint pays only when the problem truly needs it---solving with microservices a problem layering already solves means paying the full cost of a constraint the problem does not need---``over-engineering'' in our framework names exactly this kind of payment.

\subsection{Worked Example: One Feature, Two Placements, One Currency of Account}\label{subsec:worked-example}

To give the ``unified currency'' a testable form, an end-to-end worked example; all prices are illustrative, the structure anchored to Theorem~1 and Eqs.~\eqref{eq:19}, \eqref{eq:20}, \eqref{eq:46a}; the pipeline ships with the artifact, and unit prices can be replaced by real repository telemetry and recomputed. Let feature $F$ = ``place an order, deduct stock, notify'': the business invariant jointly constrains the order and stock aggregates, $\lvert S_A\rvert = \lvert S_B\rvert = 2^{10}$ (notification is an event projection with no independent invariant); $F$'s logic lands in three code sites ($\Phi$ counts projection sites); $F$ is modified 20 times a year, each change touching 6 code units; the exhaustive-equivalent verification unit price is $V_{\mathrm{unit}} = 4 \times 10^{-6}$ person-days/state (symbolic-execution throughput order).

\para{Placement 1: modular monolith + cross-aggregate transaction.} Per change: $L$ (locate) 0.2 $+$ $M$ (model, 2-hop neighborhood) 1.0 $+$ $W$ (write) 0.5 $+$ $V$ (verify: joint space $2^{20} \times V_{\mathrm{unit}} \approx 4.2$) $+$ $R$ (ripple, in-process) 0.3 $=$ 6.2; plus cross-aggregate transaction coordination (equivalent verification of commit/lock/dangling recovery) $V_{\mathrm{coord}} \approx 0.3$. Total 6.5 person-days per change, \textbf{130 person-days per year}.

\para{Placement 2: three services + Saga with eventual consistency.} Per change: $L$ 0.6 $+$ $M$ 1.6 (adding event schema and idempotency conventions) $+$ $W$ 0.9 $+$ $V$ (per-aggregate verification, $2 \times 2^{10} \times V_{\mathrm{unit}} \approx 0.008$) $+$ amortized $C_{\mathrm{saga}}$ 0.5 ($k = 3$; a one-off 15 person-days for compensation paths and regression amortized over 3 years) $+$ $R$ (\eqref{eq:46a}: $\Phi = 3$, synchronizing 2 shadow sites $\times$ 0.4) 0.8 $=$ 4.4; plus boundary establishment amortized at 5 person-days/year. \textbf{93 person-days per year}.

The total verification burden falls from 4.5 to 0.51 (about $9\times$)---Theorem~1's state-space harmonic speedup ($512\times$) converges to single-digit multiples under sampled verification and Saga overhead: the shape of ``the theorem gives the exhaustive upper bound; engineering pays the discounted benefit.'' Substituting into the boundary criterion \eqref{eq:20}: $(2^{10} - 1)^2 \cdot V_{\mathrm{unit}} \approx 4.2 > C_{\mathrm{saga}} - V_{\mathrm{coord}} \approx 0.2$, holds. But placement 2 moves cost from $V$ to $R$, and $R$ \textbf{accrues linearly}: when synchronization discipline degrades, each desynchronized site adds $\sigma_{\mathrm{recon}} = 2.0$ per change (incidents, manual reconciliation, hotfixes), 40 person-days a year; by the stickiness model of \eqref{eq:45}, with per-site synchronization coverage $r = 0.9$, within one year (20 changes) the probability of desynchronization reaches $1 - 0.9^{20} \approx 88\%$. \textbf{If even one of the three sites stays desynchronized long-term, placement 2's annual cost rises to 133 person-days, overtaking the monolith.} Table~\ref{tab:complexity-transfer}'s ``microservices high $R$, failure mode the distributed monolith'' here takes numerical form, and the example demonstrates the operators' bookkeeping: O1 Split depresses the exponent of $V$; O5 Freeze raises $r$ and depresses the debt stock of \eqref{eq:45}---directly comparable on one five-component ledger.

\section{A Solvability Theory for AI Coding Agents}\label{sec:solvability}

Sections~\ref{sec:model}--\ref{sec:paradigms} built the cost model of complexity, but the paying subject has been ``the human.'' This section parameterizes the executor and answers RQ3: given complexity, how to decide whether a class of changes falls inside the current agents' solvable region.

\subsection{The Capability Profile}\label{subsec:capability-profile}

\stmt{Definition 9 (Capability Profile).} The executor $\theta$ is characterized by a five-tuple:
\begin{equation}\label{eq:24}
\theta = (W_{\mathrm{eff}},\ p,\ q,\ a_{\mathrm{ver}},\ k) \tag{24}
\end{equation}

\begin{itemize}
\item \textbf{$W_{\mathrm{eff}}$}: effective context capacity---note, not the nominal window. Chroma's systematic test of 18 frontier models shows monotonic performance decline with input length for every model without exception, with effective capacity at about 25--50\% of the nominal window~\cite{b50}. NoLiMa is harsher: of 13 models with nominal windows above 128K, 11 fall below half of their own short-context baseline at 32K. The evidence class must be noted: both sources measure \textbf{long-context retrieval tasks}; extrapolating their $\alpha$ range to ``loading an $r$-hop dependency neighborhood of code'' is an analogy without separate validity testing---we use $\alpha \in [0.25, 0.5]$ as an empirical range, not a fixed value, and the judgment of \eqref{eq:25} should be calibrated with local probes.
\item \textbf{$p$}: per-step reliability---the probability that a single-step action (read, locate, edit, run tests) is correct given correct context.
\item \textbf{$q$}: retrieval hit rate---the probability of locating the correct code unit from a natural-language description.
\item \textbf{$a_{\mathrm{ver}}$}: executable verification coverage---the fraction of acceptance conditions that are automatically decidable.
\item \textbf{$k$}: parallelism---the number of independent subtasks that can proceed simultaneously.
\end{itemize}

The human profile is isomorphic, with different values: smaller $W_{\mathrm{eff}}$ (working memory about 4--7 chunks), higher $p$ in familiar domains, $q$ dependent on experience, the same $a_{\mathrm{ver}}$ (the same test is the same test for human and agent), and $k$ limited by organizational coordination.

This isomorphism is the model's key point: \textbf{the difference between human and agent is not ``can or cannot understand'' but different values of the five parameters, and different slopes of the parameters as scale grows}. Human $W_{\mathrm{eff}}$ hardly grows with experience (working memory is fixed), but $q$ and $p$ rise sharply with domain familiarity; agents' $p$ and $q$ rise across model generations, but $W_{\mathrm{eff}}$ is architecturally bounded.

\subsection{Three Hard Constraints}\label{subsec:three-constraints}

\para{Constraint 1 (context).} Change $\delta$ can be completed independently by the executor only if the required context does not exceed effective capacity:
\begin{equation}\label{eq:25}
I(\delta) \le W_{\mathrm{eff}}, \qquad W_{\mathrm{eff}} = \alpha W_{\mathrm{nom}}, \quad \alpha \in [0.25,\, 0.5] \tag{25}
\end{equation}
where $I(\delta)$ is the volume of the $r$-hop dependency neighborhood of $U(\delta)$. We treat it as a hard constraint, not a soft penalty---once exceeded, the missing context is not inferred, only confabulated. One caveat: agents with iterative retrieval can load the neighborhood in batches over multiple rounds, in which case the effective load is a \textbf{function of the trajectory}, not the static neighborhood volume, and the hard constraint should be read as an upper bound on the ``single-round loadable neighborhood''---the judgment of \eqref{eq:25} is therefore conservative, the safe direction for this section's thresholds. Call depth has the further depth-cliff constraint \eqref{eq:44} of Proposition~8: even if $I(\delta)$ fits, when $D \cdot c_{\mathrm{hop}} > W_{\mathrm{eff}}$ the middle of the call chain still cannot be modeled---equivalent to confabulation.

\para{Constraint 2 (reliability).} With $n(\delta)$ serial steps, the end-to-end success rate is
\begin{equation}\label{eq:26}
R(\delta) = p^{\, n(\delta)} \tag{26}
\end{equation}
Requiring $R(\delta) \ge R_{\min}$ gives
\begin{equation}\label{eq:27}
n(\delta) \le \ln R_{\min} / \ln p \tag{27}
\end{equation}
Equation~\eqref{eq:26} is Lusser's law under independence. Independence is optimistic: earlier errors pollute the context and make later steps more error-prone. With a self-conditioning coefficient $\lambda$,
\begin{equation}\label{eq:28}
R(\delta) = \prod_{i=1}^{n} p_i, \qquad p_i = p \cdot (1 - \lambda)^{i-1} \tag{28}
\end{equation}
The geometric decay of \eqref{eq:28} is extremely fast: at $p = 0.95$, $n = 20$, $\lambda = 0.05$ already drops the success rate from 35.8\% to about $2 \times 10^{-5}$; $\lambda = 0.5$ to the order of $10^{-58}$; at $\lambda = 1$ the second step necessarily fails. Read against the observation that ``long chains still succeed sometimes,'' this squeezes the feasible $\lambda$ into a very small range: our quantitative calibrations take $\lambda = 0$ throughout (independence approximation), and \eqref{eq:28} serves as a \textbf{qualitative warning} about the direction in which error grows with chain length (the $\lambda > 0$ usage in the failure-mode table of Section~\ref{subsec:failure-modes}).

\para{Constraint 3 (verification).} Acceptability hinges on whether verification cost fits inside human review capacity:
\begin{equation}\label{eq:29}
V(\delta) = \nu (1 - a_{\mathrm{ver}}) \lvert U(\delta)\rvert^{\gamma} \le V_{\mathrm{budget}} \tag{29}
\end{equation}
$\gamma \ge 1$ reflects the diseconomy of verification scale. SmartBear and Cisco's analysis of 2,500 code reviews shows defect-detection rates approaching zero beyond roughly 400 lines per review~\cite{b54}. Equation~\eqref{eq:29} is thus not a linear budget but one with a hard ceiling.

\subsection{Deciding Solvability}\label{subsec:solvability-decision}

\stmt{Theorem 2 (Solvability: A Set of Necessary Conditions).} If change $\delta$ can be completed autonomously by executor $\theta$ (no human in the loop), then \eqref{eq:25}, \eqref{eq:27}, \eqref{eq:29}, and \eqref{eq:44} hold simultaneously. Conversely, with all four conditions in place, $\delta$ can still fail through three channels: incomplete specification (the part of the $A$ axis not covered by $a_{\mathrm{ver}}$ has no adjudicator), planning error (the definition of $p$ conditions on ``given correct context'' and does not include planning correctness---a chain that ``correctly'' executes a wrong plan at every step still fails), and nondeterministic verification (under flaky tests, passing does not imply correctness). The theorem attains sufficiency only under three idealizing assumptions---decidable specification, stepwise correctness entailing planning correctness, and a deterministic verification environment---under which a ``retrieve--understand--edit--verify'' path exists such that stepwise feasibility implies whole-task feasibility. The falsification channel for the three assumptions is prediction F5 at the end of Section~\ref{subsec:limitations}.

\begin{proof}
Necessity: if \eqref{eq:25} fails, the required context is unavailable and the model can only confabulate, with correctness no better than chance; if \eqref{eq:44} fails, the middle of the call chain cannot be modeled, equivalent to confabulation; if \eqref{eq:27} fails, the success rate is below the acceptable threshold; if \eqref{eq:29} fails, even a correct output cannot be confirmed as correct within budget, so delivery is not actually completable. Sufficiency (under the idealizing assumptions): with the four conditions holding, there exists a ``retrieve--understand--edit--verify'' path whose every step has inputs within capacity, a fully modelable call chain, adequate overall success rate, and verification within budget; by decidable specification and deterministic verification, ``stepwise correct'' is machine-checkable, and by the planning-correctness entailment, stepwise correctness implies whole-task correctness; hence autonomous completion.
\end{proof}

The practical form of Theorem~2 translates the four conditions into observable criteria:
\[
\text{autonomous} \ \Rightarrow\ \lvert U\rvert \le u_{\max}(p, R_{\min}) \ \wedge\ I(\delta) \le W_{\mathrm{eff}} \ \wedge\ D \cdot c_{\mathrm{hop}} \le W_{\mathrm{eff}} \ \wedge\ a_{\mathrm{ver}} \ge a_{\min} \ \wedge\ V \le V_{\mathrm{budget}}
\]
(necessary set; the converse implication holds under Theorem~2's three idealizing assumptions). The three thresholds can be back-solved from \eqref{eq:25}--\eqref{eq:29} or calibrated from measurements (Section~\ref{subsec:compatibility}). The engineering intuition ``can this change be handed to it?'' is here written as inequalities.

\subsection{Back-Inferring Per-Step Reliability from Benchmarks}\label{subsec:calibration}

A direct use of \eqref{eq:26} is \textbf{back-inferring $p$ from public benchmarks}, converting ``resolution rate''---an indicator confounded by the task-difficulty distribution---into a difficulty-independent capability scale.

Suppose a benchmark's task set has a step distribution with mean $\bar{n}$ and observed resolution rate $\hat{R}$; then
\begin{equation}\label{eq:30}
\hat{p} = \hat{R}^{1/\bar{n}} \tag{30}
\end{equation}
Steps $n$ are not directly observable, but two estimation sources exist. One is \textbf{action-count anchors}: an agent's work decomposes into locate, read, edit, and verify actions; a self-contained small patch takes about 4 steps; each additional file or boundary crossed adds about 2 steps of locating/tracing; hence 3 files $\approx$ 12 steps, 7 files $\approx$ 20 steps, and the SWE-bench Pro mean (4.1 files, 107 lines) $\approx$ 15 steps. These anchors come from the structural decomposition of benchmark tasks and are the step counts used below. The other is a finer parametric form:
\begin{equation}\label{eq:31p}
n(\delta) \approx 3 + 2.5 \lvert U(\delta)\rvert + 0.3 \log_2 L(\delta) + \lambda_N N(\delta) + \lambda_D D(\delta) \tag{31$'$}
\end{equation}
with $L$ the changed line count and $\lambda_N, \lambda_D$ empirical coefficients. Equation~\eqref{eq:31p} should have its coefficients fitted from agent action trajectories against the anchors above; it must be said that its \textbf{current coefficients are optimistic for simple tasks} (a single-file 5-line substitution yields about 9 steps rather than 4), so calibration uses only the action-count anchors and \eqref{eq:31p} stands as an extrapolation form---a limitation recorded under internal validity in Section~\ref{subsec:limitations}. With $N$ and $D$ included, some microservice tasks with ``few files'' that still fail are explained: their participating-service count $N$ and call-chain depth $D$ do not show up as file counts yet still accumulate steps and can trigger the depth cliff of \eqref{eq:44}.

Substituting the measured SWE-bench-Live readings~\cite{b46} (OpenHands + Claude 3.7 Sonnet, May 2025):

\begin{table}[t]
\centering
\small
\caption{Back-inferring per-step reliability from SWE-bench-Live readings.}
\label{tab:step-calibration}
\begin{tabular}{p{3.2cm}p{2.0cm}p{2.2cm}p{4.2cm}}
\toprule
Task shape & Est.\ steps $n$ & Measured $\hat{R}$ & Back-inferred $\hat{p} = \hat{R}^{1/n}$ \\
\midrule
Single file, $<$5 lines & 4 & 0.48 & \textbf{0.83} \\
3 files or $>$100 lines & 12 & $<$0.10 & $\le 0.83$ \\
7 or more files & 20 & 0 & $0.83^{20} = 0.024$ \\
\bottomrule
\end{tabular}
\end{table}

The three readings are directionally consistent at $p \approx 0.83$. The third row must be read against the stratum sample size: the source paper~\cite{b46} does not disclose the instance count $n_7$ of the ``seven-or-more-files'' stratum; 1,319 is the full-set size. If $n_7$ is of the typical size of a long-tail stratum (tens), the expected successes are $0.024 \cdot n_7 \approx 1$, and observing 0 has probability $(1 - 0.024)^{n_7} \approx 0.36$--$0.5$, compatible with the model; if $n_7$ reaches hundreds, observing 0 would refute $p = 0.83$ ($P(0) < 10^{-3}$). \textbf{The third row is thus a non-refuting reading, not confirming evidence}; stratum-data availability is its validity boundary.

Applying the same method across benchmarks yields a longitudinal capability scale:

\begin{table}[t]
\centering
\small
\caption{Longitudinal per-step reliability across benchmarks.}
\label{tab:p-longitudinal}
\begin{tabular}{p{1.5cm}p{4.6cm}p{1.9cm}p{1.6cm}p{1.8cm}}
\toprule
Date & System \& benchmark & Mean steps & Rate & $\hat{p}$ \\
\midrule
2025-05 & OpenHands + Claude 3.7, Live & 4 & 0.48 & 0.83 \\
2025-05 & same, Verified & $\approx$3 & 0.43 & 0.75 \\
2025-09 & GPT-5 + SWE-Agent, Pro & 15 & 0.23 & 0.91 \\
2026 & GPT-5.4 + SEAL standardized, Pro public & 15 & 0.59 & \textbf{0.965} \\
\bottomrule
\end{tabular}
\end{table}

The last row deserves attention: from 0.91 to 0.965, the absolute gain in per-step reliability is only 5.5 points, but end-to-end resolution gains 36 points. \textbf{Reliability is an exponential lever}---our explanation of ``why benchmark scores jump suddenly,'' and of ``why small improvements bring large differences.''

The same table also yields a methodological recommendation: \textbf{track $p$, not resolution rate}. Resolution rate is confounded by task difficulty, which is systematically deflated after benchmarks saturate (Verified's construction already removed 68.3\% of candidates, and 39\% of the remainder are trivial changes under 15 minutes~\cite{b48}). $p$ is comparatively stable and comparable across benchmarks.

\subsection{Compatibility of Benchmark Readings with the Model}\label{subsec:compatibility}

The following checks the compatibility of benchmark readings with the model, honestly distinguishing evidence strength: the first reading is the only point estimate (48\% uniquely determines $\hat{p} = 0.83$ at the 4-step anchor); the second supplies only an upper bound ($<$0.10 $\Rightarrow$ $p \le 0.83$); the third, given undisclosed stratum sizes, is a non-refuting reading (the bound analysis at the end of Section~\ref{subsec:calibration}). The step anchors are constructed from the structural decomposition of tasks (Section~\ref{subsec:calibration}), the same source as the readings used to back-infer $p$, so this section is a \textbf{compatibility check, not an independent replication}---the mutual convertibility of $p$ and $n$ (weak identification) means no single reading is strong evidence; the constraint comes from the directional consistency of multiple benchmarks at multiple time points.

\begin{figure}[t]
\centering
\includegraphics[width=0.8\columnwidth]{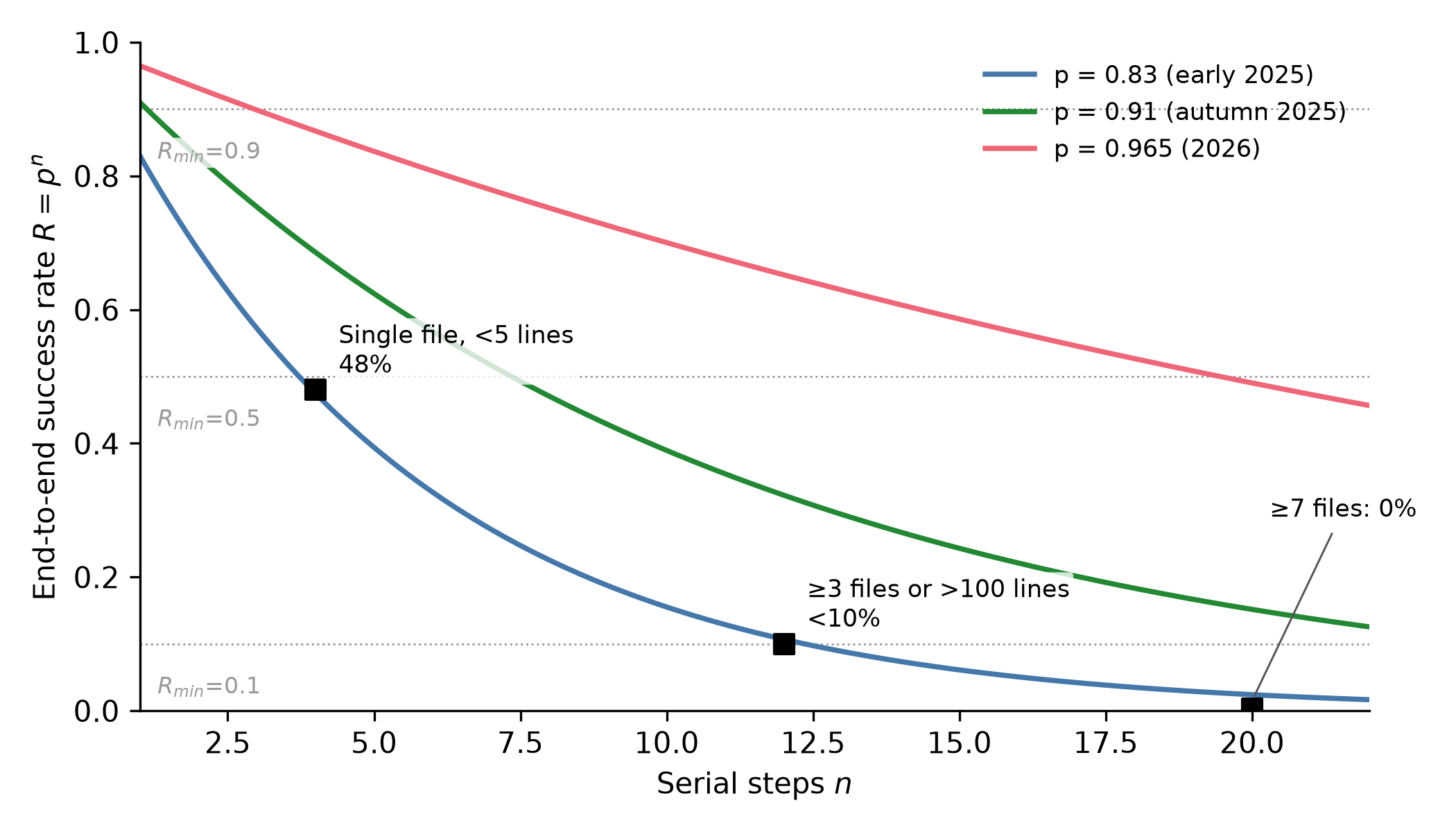}
\caption{The solvability cliff: end-to-end success rate $R = p^n$ decays exponentially in serial steps; the measured SWE-bench-Live staircase and delivery-standard lines are overlaid.}
\label{fig:cliff}
\end{figure}

\para{Compatibility point 1: step positions.} By \eqref{eq:26}, at $p = 0.83$ the expected success rate is 47\% for 4-step tasks, 10.7\% for 12 steps, 2.4\% for 20 steps---exactly the magnitudes of the three measured readings: single file under 5 lines 48\%, three files or over 100 lines below 10\%, seven or more files zero successes. The shape of the curve needs no extra assumption---it is the shape of $p^n$. Figure~\ref{fig:cliff} plots the three capability curves ($p = 0.83/0.91/0.965$), the measured steps, and common delivery-standard lines in one coordinate system: at the ninety-percent bar the usable step count never exceeds 3; at half-success it expands from about 4 to about 20 steps.

The same curve also sets the choice of delivery standard (at the $p = 0.83$ calibrated in Section~\ref{subsec:calibration}). Demanding ninety-percent unattended success ($R_{\min} = 0.9$) gives $n \le 0.6$---only strictly single-step tasks qualify; accepting human-in-the-loop fallback at half-success ($R_{\min} = 0.5$) gives $n \le 3.7$; needing one success in ten ($R_{\min} = 0.1$) gives $n \le 12$. At the frontier $p = 0.965$ the corresponding bounds are 3 / 20 / 65 steps. The same system's usable range differs by an order of magnitude across delivery standards---which explains why teams disagree so widely about ``whether AI is usable'': their $R_{\min}$ differ. Demo settings run $R_{\min} \approx 0.3$; production approaches 0.99.

\para{Compatibility point 2: the repository-size cliff.} By \eqref{eq:25}, $I(\delta)$ grows with $\lvert V\rvert$ while $W_{\mathrm{eff}}$ is fixed. If the average volume of the $r$-hop neighborhood grows sublinearly in $\lvert V\rvert$ (dependency locality of real codebases puts $I \propto \lvert V\rvert^{0.5}$ or so), then with $W_{\mathrm{eff}}$ fixed the processable $\lvert V\rvert$ is bounded. The measured drop between the 100-file and 500-file thresholds ($>$20\% to $<$5\%) corresponds to the transition of \eqref{eq:25} from satisfied to violated. The literature also records that ``size is a valid but imperfect difficulty proxy''---a few small and mid-size projects are equally hard due to broken builds or complex domain logic; the difficulty size fails to capture belongs to the $A$ (semantic) axis.

\para{Compatibility point 3: the value of requirement clarification.} Scale AI's experiment shows that deleting human-written requirement clarifications dropped GPT-5 from 25.9\% to 8.4\% on the same tasks~\cite{b49}. In the model, clarification acts on three parameters at once: lowering the $A$ axis and raising $a_{\mathrm{ver}}$ (relaxing \eqref{eq:29}), reducing tentative steps $n$ (exponentially amplifying success via \eqref{eq:26}), and raising per-step reliability $p$ (eliminating the guess-the-intent class of failure). If the measured 3.1$\times$ gap were explained by $n$ alone, at the contemporaneous $p = 0.91$ it would require about 12 fewer steps; at 2026's $p = 0.965$, about 32---both far beyond the benchmark mean of about 15 steps per task, so $n$-reduction cannot explain 3.1$\times$; the dominant mechanism is the rise of $p$.

This motivates a correction to \eqref{eq:24}: \textbf{$p$ is not a constant but a function of ambiguity $A$}. On highly ambiguous tasks $p$ drops markedly---the largest current simplification of the five-tuple model; future work should write $p = p(A, \text{context quality}, \text{task type})$ or give stratified empirical values by $\Lambda_1$--$\Lambda_4$.

\subsection{Where Failure Modes Live in the Model}\label{subsec:failure-modes}

The model gives a unified account of five empirically recorded failure classes (Table~\ref{tab:failure-modes}).

\begin{table}[t]
\centering
\small
\caption{Failure modes mapped to model components.}
\label{tab:failure-modes}
\begin{tabular}{p{2.6cm}p{4.4cm}p{4.6cm}}
\toprule
Failure mode & Phenomenon (empirical) & Location in the model \\
\midrule
Context overflow \& decay & 18 models degrade on long context without exception; positional bias U-shaped & \eqref{eq:25} violated; $W_{\mathrm{eff}} \ll W_{\mathrm{nom}}$ \\
Cross-file reasoning failure & $\ge$7 files 0\%; file-level localization improves, line-level does not & \eqref{eq:31p} makes $n$ grow with $N$, $D$; \eqref{eq:26} exponential decay; depth cliff \eqref{eq:44} triggers independently \\
Missing verification & LLM-judge true-negative $<$25\%; about half of wrong code judged correct & $a_{\mathrm{ver}}$ overestimated in \eqref{eq:29}; diseconomy $\gamma \ge 1$ \\
Error accumulation \& amplification & multi-agent error-amplification factor up to 17.2; retries not converging & $\lambda > 0$ in \eqref{eq:28}; decentralized architectures raise $\lambda$ \\
Specification drift & without clarification success falls to 1/3; agents pivot to ``small, safe'' changes & $A$ axis up $\Rightarrow$ $p$ down \\
Structural-avoidance & only 9.1\% of agent PRs change cyclomatic complexity (humans 23.3\%) & agents minimize $n$ under \eqref{eq:26} pressure \\
\bottomrule
\end{tabular}
\end{table}

The last row matters most. Agents' tendency toward ``small, safe, structure-preserving'' changes is not a failure to grasp the value of refactoring but arithmetic: refactoring has large $n$, low $p^n$, high verification cost---under the double pressure of \eqref{eq:26} and \eqref{eq:29} this is \textbf{rational cost-minimizing behavior}. The account converts ``AI causes technical debt'' from a moral judgment into an incentive-structure problem: changing the incentives (lowering $n$ for refactoring tasks, raising their $a_{\mathrm{ver}}$) beats exhortations to ``write cleaner code.''

\section{Complexity Strata and Resolution Strategies}\label{sec:strata}

\subsection{Four Strata}\label{subsec:four-strata}

The four axes of Section~\ref{sec:model} are combined into a single index for stratification:
\begin{equation}\label{eq:32}
\hat{C} = 0.3\, \hat{S} + 0.4\, \hat{K} + 0.3\, \hat{A} \tag{32}
\end{equation}
The weights 0.3/0.4/0.3 in \eqref{eq:32} are illustrative and require calibration on team data; the index excludes the evolution axis $E$ and serves only as a stratification aid---the true criteria remain the task-level observables of Table~\ref{tab:four-layers} based on \eqref{eq:25}--\eqref{eq:29}.

Here $\hat{S} = \log_2 \lvert V\rvert / \log_2 10^{5}$ (normalized at a hundred thousand files), $\hat{K} = \mathrm{PC} \in [0,1]$, and $\hat{A} = 1 - a$.

Engineering practice, however, needs more direct criteria. From Theorem~2 and the calibration of Section~\ref{subsec:compatibility}, task-level observables stratify directly (Table~\ref{tab:four-layers}). The ``solvability'' column is mapped from solutions of \eqref{eq:27} at the anchor step counts (4/12/20) and the $R_{\min}$ ladder (0.5/0.1/lower), with $p$ ranging 0.83--0.965; the file-count and line-count columns are an \textbf{empirical stratification} aligned to the measured SWE-bench-Live cliffs, not an analytic solution of \eqref{eq:25}--\eqref{eq:29}---the anchors of the mapping share their source with the $p$ back-inference anchors of Section~\ref{subsec:calibration} (Section~\ref{subsec:limitations}, item 1), so Table~\ref{tab:four-layers} should be read as a criterion table of the calibrated mapping, not a theorem.

\begin{table}[t]
\centering
\small
\caption{Four complexity strata and solvability criteria.}
\label{tab:four-layers}
\begin{tabular}{p{1.75cm}p{1.15cm}p{1.35cm}p{1.5cm}p{1.75cm}p{1.6cm}p{1.1cm}p{1.85cm}}
\toprule
Stratum & Files & Lines & Repo size & Acceptance automated & Crosses boundary & Index $\hat{C}$ & Solvability \\
\midrule
\textbf{$\Lambda_1$ local} & 1 & $<$20 & $<$500 & yes (unit) & no & $<$0.25 & autonomous \\
\textbf{$\Lambda_2$ module} & 2--3 & 20--100 & $<$2,000 & yes (regression) & within one context & 0.25--0.45 & autonomous + review \\
\textbf{$\Lambda_3$ system} & 4--7 & 100--400 & any & partial & across contexts & 0.45--0.70 & human--agent pair \\
\textbf{$\Lambda_4$ evolution} & $>$7 & $>$400 & any & no & across services/models & $>$0.70 & human-led \\
\bottomrule
\end{tabular}
\end{table}

The strata are not a taxonomy but \textbf{criteria}: they answer ``which stratum does this change belong to, hence what configuration applies.'' Within one system, different changes land in different strata---fixing a null pointer is $\Lambda_1$; adding a field that crosses three layers is $\Lambda_3$; changing the data model is $\Lambda_4$. This is consistent with Axiom~1 (change relativity).

The criteria of Table~\ref{tab:four-layers} look only at bulk and boundary crossing, and miss a dimension independent of bulk: the design surface a change touches (the level $\zeta$ of Definition~2). A change of one or two files that adds a nullable column and one that drops a column other code already reads are not in the same risk class. Taking level and compatibility direction as a separate floor, the stratum is the larger of the two:
\begin{equation}\label{eq:58}
\Lambda(\delta) = \max \bigl( \Lambda_{\mathrm{size}}(\delta),\; \Lambda_{\zeta}(\zeta(\delta), \mathrm{compat}(\delta)) \bigr) \tag{58}
\end{equation}
where $\mathrm{compat}(\delta)$ is additive (backward compatible: only columns or tables are added; existing readers are unaffected) or breaking (dropping columns, retyping, adding constraints; for $\zeta = 3$ also changing metric definitions, primary-key granularity, or delivery semantics). The floor $\Lambda_{\zeta}$ is given in Table~\ref{tab:level-compat}.

\begin{table}[t]
\centering
\footnotesize
\caption{Stratum floor $\Lambda_{\zeta}$ by level $\times$ compatibility direction.}
\label{tab:level-compat}
\begin{tabular}{p{2.6cm}p{6.2cm}p{6.3cm}}
\toprule
Level & Additive (backward compatible) & Breaking (incompatible) \\
\midrule
$\zeta{=}1$ plain code & no floor added (floor $\Lambda_1$) & at least $\Lambda_2$: existing behavior must be regressed \\
$\zeta{=}2$ schema & at least $\Lambda_2$: migration and rollback scripts required & at least $\Lambda_3$: split by expand-contract into reversible steps, with a compatibility record \\
$\zeta{=}3$ data pipeline & at least $\Lambda_2$; $\Lambda_3$ when the deployment-script count is $\ge 8$ & $\Lambda_4$: human-led, with a rollback script and a reconciliation plan \\
\bottomrule
\end{tabular}
\end{table}

Each floor is supported by readings. The ``additive'' column for $\zeta = 2$ and $\zeta = 3$ stops at $\Lambda_2$ because additive changes are the great majority: among the 8,367 keyed merges of three business systems of the authors' institution, 69\%--95\% of the merges touching persistent-data schema are additive and only 4\%--20\% breaking. The step in the $\zeta = 3$ row comes from Section~\ref{subsec:data-lineage}---the overdue rate of requirements with 8 or more scripts jumps from 63\%--75\% to 91\%. The existing triage is blind to this dimension: in one of these systems, the schema-only merges of at most 3 source files (31) all landed in T0/T1, and 34 of the 488 merges classed as T0 (machine checks plus sampling) touch persistent-data schema or a shared contract. By \eqref{eq:58}, all of them should be at least $\Lambda_2$. The ``larger of the two'' in \eqref{eq:58} follows the conservative direction of Proposition~1: bulk and design surface each give a lower bound, and neither is underestimated.

\subsection{Configuration, Verification, and Bottleneck per Stratum}\label{subsec:stratum-config}

\para{$\Lambda_1$: local complexity.}
Configuration: a single agent, direct editing, no explicit planning.
Verification: unit tests + type checking, $a_{\mathrm{ver}} > 0.9$.
Bottleneck: nearly none. The binding constraint is $W$ (editing speed), not $M$ or $V$.
Note: \textbf{do not use multi-agent or long reasoning chains here}. By \eqref{eq:26}, every added step multiplies by $p$; on $\Lambda_1$ tasks $p$ is already near its ceiling, and the $\Delta p$ from planning cannot compensate the added steps. This is the model's explanation of ``explicit reasoning often yields zero or negative gain on simple tasks.''

\para{$\Lambda_2$: module complexity.}
Configuration: a structured funnel---locate first (file $\to$ symbol $\to$ line), then fix (generate diff), then verify (run tests, re-rank candidates by results). This is Agentless's three-stage deterministic funnel, which at 27.33\% on SWE-bench Lite at \$0.34 per problem beat all then-current open-source agent frameworks~\cite{b59}.
Verification: regression + differential testing, $a_{\mathrm{ver}}$ 0.6--0.9; human PR review capped at 400 lines.
Bottleneck: $V$ (verify) and $L$ (locate). The key lever is \textbf{narrowing the search space}---supplying file paths, symbol names, reproduction steps lifts $q$ from about 0.3 to about 0.8. RepoGraph's measurements show the repository graph as a pluggable module yields an average relative gain of 32.8\% across four frameworks at only 11\% more tokens~\cite{b60}; but one hop past optimal, a second hop hurts---too much context drowns the model, contrary to the monotonicity assumption of \eqref{eq:25}, hinting that $W_{\mathrm{eff}}$ has an ``effective information density'' cap, not merely a capacity cap.

\para{$\Lambda_3$: system complexity.}
Configuration: human--agent pairing. Humans own boundary delimitation, contract definition, and acceptance criteria; agents execute. If multi-agent is used, centralized verification is mandatory---the systematic experiment shows worse error propagation without it, and gains over a single agent ranging from +80.8\% (decomposable tasks) to $-70.0$\% (sequential planning)~\cite{b52}.
Verification: contract + integration tests + architectural-impact human review, $a_{\mathrm{ver}}$ 0.3--0.6.
Bottleneck: $R$ (ripple) and $V$. Costs here are dominated by ``it broke elsewhere after the change,'' so \textbf{pre-refactoring} (lowering $K$ first) beats direct modification.

\para{$\Lambda_4$: evolution complexity.}
Configuration: human-led. The agent's role reduces to analyst---drafting candidate plans, sketching migration scripts, checking impact surfaces, writing test cases---but never deciding.
Verification: expand-contract + contract tests + canary rollout, $a_{\mathrm{ver}} < 0.3$.
Bottleneck: $A$ (ambiguity) and irreversibility. The core risk is not doing it wrong but \textbf{partially right with no way back}.
Lever: decompose $\Lambda_4$ tasks into $\Lambda_2$/$\Lambda_3$ tasks. ``Change the data model'' decomposes into expand ($\Lambda_2$: add columns), dual-write ($\Lambda_3$: change two write paths), backfill ($\Lambda_2$: batch job), switch reads ($\Lambda_2$: change read paths), contract ($\Lambda_4$: drop old columns, human decision). Only the last step stays in $\Lambda_4$, and it is the simplest mechanical operation---the complexity-theoretic meaning of expand-contract.

\subsection{Five Complexity-Reduction Operators}\label{subsec:operators}

When a task falls outside the solvable region there are two roads: raise executor capability (better model, more compute) or lower task complexity. The former is generation-bound; the latter is engineering-controllable. The five operators below map to the model's axes, each with empirical support.

\begin{table}[t]
\centering
\footnotesize
\caption{Complexity-reduction operators.}
\label{tab:operators}
\begin{tabular}{p{2.2cm}p{3.6cm}p{1.5cm}p{3.8cm}p{2.4cm}}
\toprule
Operator & Mechanism & Parameters moved & Empirical support & Price \\
\midrule
\textbf{O1 Split} & split $\delta$ into $\delta_i$ each landing in $\Lambda_1$/$\Lambda_2$ & $n \downarrow$, $\lvert U\rvert \downarrow$ & SWE-bench-Live's 3-file/7-file thresholds~\cite{b46}; Cursor's planner/worker layering scaling throughput from 2--3 agents to usable size & splitting itself needs global understanding; interfaces must be frozen first \\
\textbf{O2 Decouple} & first refactor to lower PC, then make the target change & $K \downarrow$ & Accelerate's core finding: architecture autonomy is the strongest single predictor of continuous delivery~\cite{b47} & one-off effort; short-term risk \\
\textbf{O3 Specify} & write acceptance as executable tests, contracts, types & $A \downarrow$, $a_{\mathrm{ver}} \uparrow$ & requirement clarification lifting success from 8.4\% to 25.9\% (3.1$\times$)~\cite{b49} & time to write tests and contracts \\
\textbf{O4 Narrow} & provide precise locating cues, shrink the search space & $q \uparrow$, $L \downarrow$ & RepoGraph's average relative gain of 32.8\%~\cite{b60}; marked gains in file-level localization & cues depend on human prior knowledge \\
\textbf{O5 Freeze} & freeze surrounding interfaces and data shapes & $\Delta$ uncertainty $\downarrow$ & expand-contract's two-way compatibility requirement~\cite{b56} & flexibility lost during the freeze \\
\bottomrule
\end{tabular}
\end{table}

The operators have clearly stratified applicability (Table~\ref{tab:layer-bottleneck}).

\begin{table}[t]
\centering
\small
\caption{Dominant bottleneck and first-choice operator per stratum.}
\label{tab:layer-bottleneck}
\begin{tabular}{p{1.2cm}p{2.2cm}p{2.6cm}p{6.6cm}}
\toprule
Stratum & Bottleneck & First choice & Rationale \\
\midrule
$\Lambda_1$ & $W$ & none needed & already inside the solvable region \\
$\Lambda_2$ & $L$, $V$ & O4 $\to$ O3 & locating and verifying dominate cost \\
$\Lambda_3$ & $R$, $V$ & O2 $\to$ O1 & ripple cost is set by coupling; only decoupling or splitting helps \\
$\Lambda_4$ & $A$, irreversibility & O3 $\to$ O1 $\to$ O5 & say precisely \emph{what} is wanted, then split, then freeze boundaries \\
\bottomrule
\end{tabular}
\end{table}

\subsection{Choosing an Orchestration Mode: The Net-Benefit Condition of Autonomy}\label{subsec:orchestration}

A popular assumption is ``more autonomous agents are stronger.'' The model's criterion says otherwise.

Let autonomous orchestration lift per-step reliability from $p$ to $p'$ (multi-round probing, self-correction) while steps grow from $n$ to $n'$. The net gain is positive iff
\begin{equation}\label{eq:33}
p'^{\, n'} > p^{\, n} \quad\iff\quad n' \ln p' > n \ln p \tag{33}
\end{equation}
Rearranging,
\begin{equation}\label{eq:34}
\ln p' / \ln p < n / n' \tag{34}
\end{equation}
Since $\ln p < 0$, equivalently
\begin{equation}\label{eq:35}
\lvert \ln p'\rvert / \lvert \ln p\rvert > n' / n \tag{35}
\end{equation}
that is: \textbf{the relative gain in per-step reliability must exceed the relative growth in steps}.

Check with numbers: $p = 0.83$, $n = 4$ (a $\Lambda_1$ task). If autonomy lifts $p$ to 0.90 but steps grow to 12, then $0.90^{12} = 0.28 < 0.83^{4} = 0.47$. \textbf{The ``smarter'' orchestration is worse.} Only at $p' = 0.97$ do 12 steps catch up with 4 ($0.97^{12} = 0.69$).

This is the quantitative form of the ``agent paradox'': on low-complexity tasks autonomy is almost always net-negative; on high-complexity tasks steps are already many, and only then does the lift in $p$ have leverage. It also explains why ``dumb'' methods like Agentless beat all agent frameworks in 2024---fewer steps, deterministic steps: high $p$, low $n$.

Engineering corollary: \textbf{orchestration complexity should grow with task complexity, not stay fixed}. $\Lambda_1$ uses single turns; $\Lambda_2$ a deterministic funnel; $\Lambda_3$ layered orchestration with centralized verification; $\Lambda_4$ no autonomous orchestration. Any ``one architecture fits all tasks'' design pays at one end or the other.

\subsection{From Success-Rate Optimality to Cost Optimality}\label{subsec:cost-optimal}

The preceding subsections took success rate as the objective. Engineering decisions optimize cost; success rate is merely one input.

Extending the cost of \eqref{eq:1} to include failure:
\begin{equation}\label{eq:36}
\mathrm{Cost}_{\mathrm{total}}(\delta) = C_{\mathrm{success}} + (1 - R(\delta)) \cdot C_{\mathrm{failure}} + C_{\mathrm{human}} \tag{36}
\end{equation}
with $C_{\mathrm{failure}}$ the price of failure (rework, incidents, repair) and $C_{\mathrm{human}}$ the cost of human intervention.

Equation~\eqref{eq:36} explains a repeatedly observed but rarely quantified phenomenon: \textbf{the optimal operating point for agents is the high-success region, not the vicinity of the capability boundary}. Near the boundary, $R$ decays fast while $C_{\mathrm{failure}}$ rises fast; \eqref{eq:36} has a clear minimum located well below $R = 1$.

This matches METR's RCT: in experts' own large repositories ($\Lambda_3$/$\Lambda_4$) with early tools (low $p$), the second term of \eqref{eq:36} exceeded the first term's savings, netting 19\% slower~\cite{b45}. In self-contained single tasks ($\Lambda_1$) with newer tools (higher $p$), the net effect was 55.8\% faster~\cite{b43}. The two datasets do not conflict---they sit on opposite sides of the \eqref{eq:36} curve.

Hence an operable configuration principle: \textbf{in $\Lambda_1$/$\Lambda_2$ pursue automation rate; in $\Lambda_3$/$\Lambda_4$ pursue verification quality}. The former is throughput-bound, the latter bound by $C_{\mathrm{failure}}$. Investing at the wrong end (automating $\Lambda_4$, or adding review layers to $\Lambda_1$) raises \eqref{eq:36}.

\section{Continuous Improvement under Continuous Delivery}\label{sec:continuous}

Sections~\ref{sec:intro}--\ref{sec:strata} were static analysis: given a system and a change, find cost and solvability. This section turns dynamic: how complexity evolves over time, which terms of the equation the introduction of AI changes, and what mechanism should compensate. This is RQ4.

\subsection{Complexity Dynamics}\label{subsec:dynamics}

Taking the time derivative of \eqref{eq:2} gives the complexity evolution equation:
\begin{equation}\label{eq:37}
\mathrm{d}C/\mathrm{d}t \;=\; \sum_{\delta \in \Delta(t)} \Delta C(\delta) \;-\; \mu \cdot W_{\mathrm{maint}}(t) \tag{37}
\end{equation}
The first term is the net complexity increment introduced by all changes this period; the second the complexity removed by maintenance work (refactoring, deduplication, tests added, debt repaid), with $\mu$ the efficiency coefficient of maintenance.

The increment of a single change is
\begin{equation}\label{eq:38}
\Delta C(\delta) = a \lvert U(\delta)\rvert + b\, \Delta K(\delta) \lvert V\rvert - c\, R_{\mathrm{removed}}(\delta) \tag{38}
\end{equation}
with $a$, $b$, $c$ positive. The first term is the size increment (new code is new burden), the second the coupling increment (new dependencies or new duplication), the third the coupling removed by refactoring.

\stmt{Proposition 6 (In-Model Form of Lehman's Second Law).} If $W_{\mathrm{maint}} = 0$ and the expected coupling increment of the change distribution $\Delta$ is positive, then $\mathrm{d}C/\mathrm{d}t > 0$.

\begin{proof}
By \eqref{eq:38}, $\mathbb{E}[\Delta C] = a\, \mathbb{E}[\lvert U\rvert] + b\, \mathbb{E}[\Delta K] \lvert V\rvert$. With $\mathbb{E}[\Delta K] > 0$ the expectation is positive, so the first term of \eqref{eq:37} is positive, the second zero, and $\mathrm{d}C/\mathrm{d}t > 0$.
\end{proof}

Proposition~6 agrees with Lehman's original formulation~\cite{b11} but is more precise: not ``complexity necessarily grows'' but ``complexity necessarily grows absent maintenance work, at a rate proportional to change volume and coupling increment.'' Herraiz et al.'s large-scale testing of the eight laws finds them valid as tendency laws but invalid as deterministic ones~\cite{b5}---compatible with Proposition~6, which states exactly the tendency condition ($\mathbb{E}[\Delta K] > 0$), not necessity.

The economics of \eqref{eq:37}: complexity is a \textbf{stock}, changes are \textbf{flows}, maintenance is the \textbf{depreciation offset}. Any management that watches only the flow (delivery speed) and not the offset (refactoring) will see the stock rise monotonically---not a peculiarity of software but the rule of any stock--flow system. The stock also contains an easily missed component: placement debt. By \eqref{eq:49}--\eqref{eq:50} of Proposition~11, every ``convenient placement'' leaves a debt that is recounted into the stock at every later related correction until someone pays the relocation cost $\rho_{\mathrm{reloc}}$. The stock of \eqref{eq:37} is thus not merely the natural accumulation of historical changes but is continuously raised by ``past wrong module-membership decisions''---explaining why some modules ``hardly changed, yet cost ever more to maintain'': what is expensive is the interest on debt, not the current flow.

\subsection{The Imbalance Introduced by AI}\label{subsec:ai-imbalance}

Substituting the 2023--2026 empirical data into \eqref{eq:37} reveals a precise imbalance (most numbers in this section come from vendor telemetry, grade C per Section~\ref{subsec:method-evidence}, used for shape judgment, not calibration).

\para{The first term is amplified.} Change volume rises: Faros's telemetry over 22,000 developers and 4,000 teams shows tasks completed up 34\% and merged PRs per developer up 16.2\%~\cite{b61}; Cui et al.'s field experiment measures 26.08\% more tasks completed~\cite{b44}. Meanwhile the per-change size increment falls: the AIDev dataset shows only 9.1\% of agent PRs change cyclomatic complexity versus 23.3\% for human PRs~\cite{b62}---smaller $a \lvert U\rvert$ per change.

\para{The second term is covertly amplified.} This is the crux. GitClear's longitudinal analysis of 623 million changes shows: copy-pasted code rising from 8.3\% to 12.3\%, duplicated code blocks up 81\%, and \textbf{cross-file function calls down 35\%}~\cite{b63}. Superficially, fewer cross-file calls mean less coupling---but only on the dependency graph. What is replaced is \textbf{reuse}: the same logic is copied into multiple implementations, so it has no edge on the graph yet constitutes strong coupling in the change-co-occurrence sense.

A component is needed. Define \textbf{semantic coupling}
\begin{equation}\label{eq:39}
K_{\mathrm{sem}} = \frac{\text{(count of duplicated logical concepts)}}{\text{(total logical concepts)}} \tag{39}
\end{equation}
then the second term of \eqref{eq:38} should read $b (\Delta K_{\mathrm{graph}} + \kappa \Delta K_{\mathrm{sem}}) \lvert V\rvert$. $K_{\mathrm{sem}}$ creates no dependency edges and so escapes every dependency-graph check; but it turns ``change one place'' into ``change $N$ places,'' directly raising the ripple cost $R$ of \eqref{eq:9}. More generally, the dispersion-decay term $d(\Phi - 1)\lvert U\rvert$ of \eqref{eq:46b} shows that once features scatter ($\Phi > 1$), every change, however small, injects quality debt; GitClear's copy-paste share rising 8.3\%$\to$12.3\% and duplicate blocks $+81\%$ is exactly $\Phi$ rising at system scale, continuously amplifying the positive term of \eqref{eq:46b}---a second independent channel through which $\mathrm{d}C/\mathrm{d}t$ rises in the AI era, the obverse of $K_{\mathrm{sem}}$ raising the first term of \eqref{eq:38}.

This resolves the surface contradiction in GitClear's data: cyclomatic complexity roughly flat (local $W$, $M$ unchanged), cross-file calls down (graph coupling down), duplicate blocks up 81\% (semantic coupling up). The system is \textbf{locally simpler, globally more coupled}. Not declining code quality but a migration of where complexity lives---from explicit dependency edges to implicit duplicate instances, which are harder to find, harder to constrain with tools, and harder to refactor.

\para{The offset term nearly vanishes.} The refactoring share fell from 25\% in 2021 to 9.5\% in 2024 and 3.8\% in 2026~\cite{b63}; the update rate of code older than 12 months fell from 1.7\% to 0.46\%. That is, the third term $c R_{\mathrm{removed}}$ of \eqref{eq:38} approaches zero, and with it the second term $\mu W_{\mathrm{maint}}$ of \eqref{eq:37}.

\para{Conclusion.} In \eqref{eq:37}, AI simultaneously does three things: raises the coefficient of the first term (change volume), raises an unmodeled component inside the second (semantic coupling), and depresses the offset (maintenance). The net effect must be a rise in $\mathrm{d}C/\mathrm{d}t$. This matches DORA's observation---in 2024 every 25\% increase in AI adoption accompanied a 1.5\% drop in throughput and 7.2\% drop in stability; in 2025 throughput turned positive but \textbf{instability still rose}; DORA therefore characterizes AI as an ``amplifier'': teams with solid foundations benefit, teams with weak foundations generate technical debt faster~\cite{b64}.

``Amplifier'' has a precise meaning in the model: AI does not change the structure of \eqref{eq:37}, only the coefficients. The sign of the outcome is set by the team's pre-existing $W_{\mathrm{maint}}$---if it was adequate, higher change volume raises output; if deficient, higher change volume merely accelerates stock accumulation.

\subsection{The Complexity Budget}\label{subsec:budget}

By \eqref{eq:37}, the key to control is not ``reduce complexity'' (which needs a one-off large $W_{\mathrm{maint}}$) but \textbf{matching the offset term to the flow term}. This needs a budget mechanism.

\stmt{Definition 10 (Complexity Budget).} The complexity budget of period $t$ is
\begin{equation}\label{eq:40}
B(t) = \beta \cdot \mathrm{Cap}(t) \tag{40}
\end{equation}
where $\mathrm{Cap}(t)$ is the team's available capacity that period (person-hours or story points) and $\beta$ the budget coefficient---the share of capacity allowed for ``introducing complexity.'' The constraint:
\begin{equation}\label{eq:41}
\sum_{\delta \in \Delta(t)} \Delta C(\delta) \;\le\; B(t) \tag{41}
\end{equation}
When \eqref{eq:41} is violated, a repayment iteration (refactoring sprint) is triggered, sized by the overrun.

Equations~\eqref{eq:40}--\eqref{eq:41} are isomorphic to SRE error budgets: error budgets price reliability~\cite{b65}; complexity budgets price maintainability. The mechanism is the same---\textbf{freedom within budget, forced turn past it}.

The budget's measurement basis must be automatically computable or it cannot be enforced. Four incremental metrics are recommended (Table~\ref{tab:budget-metrics}), one per axis of the model.

\begin{table}[t]
\centering
\footnotesize
\caption{Four measurements for the complexity budget.}
\label{tab:budget-metrics}
\begin{tabular}{p{1.4cm}p{4.9cm}p{3.1cm}p{3.6cm}}
\toprule
Axis & Measurement & Per-period threshold & Basis \\
\midrule
Size $S$ & net cognitive complexity added per PR & $\le +20$ & empirical; calibrate per team \\
Coupling $K$ & new cyclic dependencies & 0 & cycles rapidly raise PC \\
Coupling $K$ & new cross-boundary edges & 0 (baseline monotone non-increasing) & ArchUnit / dependency-cruiser auto-check \\
Semantics $A$ & breaking contract changes & 0 & non-zero exit of \texttt{can-i-deploy} blocks \\
Semantics $A$ & new duplicate/bypass implementations ($\Phi$ increment) & 0 (baseline monotone non-increasing) & CPD / clone detection \\
Evolution $E$ & refactoring share of total change & $\ge 20\%$ & GitClear historical baseline 25\%; at 3.8\% the system goes net-negative \\
Evolution $E$ & concurrent modifications of hot modules & $\le k_{\mathrm{hot,max}}$ & git PR-overlap analysis, collision detection \\
Cohesion $\Gamma$ & option count $\lvert \Omega\rvert$ and cohesion shift $\Delta\Gamma$ & smaller $\lvert \Omega\rvert$ better; $\Delta\Gamma \le$ threshold & module-ownership analysis, ArchUnit ownership constraints (echoing Propositions 11--12) \\
\bottomrule
\end{tabular}
\end{table}

The last row is this paper's most important practical recommendation. The refactoring share is not a ``culture metric'' but the direct proxy of the offset term in \eqref{eq:37}. Once it falls below threshold, $\mathrm{d}C/\mathrm{d}t$ necessarily turns positive, and the consequences take 12--24 months to surface---the ``maintainability gap'' GitClear names.

\subsection{Redesigning the Fitness Function}\label{subsec:fitness}

Ford et al.\ define an architectural fitness function as ``a mechanism that provides an objective integrity assessment of some architectural characteristic''~\cite{b66}, starting with 3 and reaching 5--6 for mature teams. Our model supplies a selection rule: \textbf{each fitness function should correspond to one cost component and cover at least one axis}.

\begin{table}[t]
\centering
\footnotesize
\caption{Fitness functions mapped to model components.}
\label{tab:fitness}
\begin{tabular}{p{2.1cm}p{5.0cm}p{2.8cm}p{3.4cm}}
\toprule
Component & Fitness function & Type & Check \\
\midrule
$R$ & cyclic dependencies non-increasing & atomic/\allowbreak triggered/\allowbreak static/\allowbreak automated & \texttt{slices().\allowbreak should().\allowbreak beFree\-Of\-Cycles()} \\
$R$ & cross-layer violation edges non-increasing & atomic/\allowbreak triggered/\allowbreak static/\allowbreak automated & ArchUnit layers rules \\
$M$ & cognitive complexity of new code $\le 15$/method & atomic/\allowbreak triggered/\allowbreak static/\allowbreak automated & Sonar S3776 \\
$M$ / $R$ & new call depth $D$ under threshold (e.g.\ $D \le 8$) & atomic/\allowbreak triggered/\allowbreak static/\allowbreak automated & call-graph depth or distributed tracing (hard constraint $D \cdot c_{\mathrm{hop}} \le W_{\mathrm{eff}}$) \\
$V$ & coverage of new code $\ge 80\%$ & atomic/\allowbreak triggered/\allowbreak static/\allowbreak automated & JaCoCo / coverage gate \\
$A$ & breaking contract changes $= 0$ & atomic/\allowbreak triggered/\allowbreak static/\allowbreak automated & \texttt{oasdiff breaking}, Pact \texttt{can-i-deploy} \\
$R$ / $A$ & duplicates/bypasses non-increasing ($\Phi$ not rising) & holistic/\allowbreak continuous/\allowbreak dynamic/\allowbreak automated & CPD + clone detection; monitors the decay term of \eqref{eq:46b} \\
$E$ & refactoring share $\ge 20\%$, duplication $\le 3\%$ & holistic/\allowbreak continuous/\allowbreak dynamic/\allowbreak automated & version history + CPD \\
$E$ & concurrent changes on hot modules $\le$ threshold ($\Theta$ controlled) & continuous/\allowbreak dynamic/\allowbreak automated & PR-overlap analysis, git collision monitoring \\
$S$ & per PR $\le 400$ lines (AI-generated $\le 200$) & atomic/\allowbreak triggered/\allowbreak static/\allowbreak automated & PR checks \\
$\Gamma$ & cohesion non-decreasing: $\lvert \Omega\rvert$ bounded, ownership drift $\Delta\Gamma \le$ threshold & holistic/\allowbreak continuous/\allowbreak dynamic/\allowbreak automated & module-ownership analysis, ArchUnit boundary constraints (echoing Propositions 11--12) \\
$V$ & touched-module count $\lvert \mathrm{Mod}\rvert$ per PR controlled (acceptance cost of \eqref{eq:52} not superlinear) & atomic/\allowbreak triggered/\allowbreak static/\allowbreak automated & git diff module count, cross-module PR alert \\
\bottomrule
\end{tabular}
\end{table}

An oft-ignored design point is the \textbf{freezing mechanism}. ArchUnit's \texttt{FreezingArchRule} and dependency-cruiser's \texttt{shrink-only} baseline mode record existing violations into a baseline and fail only on new ones~\cite{b67}. In the model this converts \eqref{eq:41} from an absolute to an incremental constraint, keeping it enforceable on already-decayed systems. Without freezing, every gate is bypassed in week one; a bypassed mandatory check does more damage than none.

\subsection{Batch Discipline: One Proposition behind Six Mechanisms}\label{subsec:batch-discipline}

The continuous-delivery practice list is long: small batches, single-loop risk exposure, spendable unreliability (error budgets), bounded mind (WIP limits), every step revertible (feature flags), stop-cost approaching zero (Andon). These are usually taught as independent ``best practices''; in the model they are six projections of one proposition:

\begin{quote}
\textbf{Split irreversible actions into small reversible steps so that feedback delay is shorter than the exposure window.}
\end{quote}

In our notation: let the risk exposure of an irreversible action be $E$ and the feedback delay $\tau$; the effective risk is $E \cdot \tau$. Shrinking $E$ (small batches) or $\tau$ (fast feedback) each lowers effective risk, and they multiply---why ``small batches + fast feedback'' far exceeds the sum of its parts.

This also explains why CD's load-bearing wall is ``build once, artifact immutable''~\cite{b68}: it converts the unfalsifiable risk ``production runs untested bytes'' into a falsifiable one. In model language it drives the $A$-axis ambiguity to zero---not lowering complexity but eliminating an entire class of undecidable cost.

What AI breaks is precisely batch discipline. Faros's telemetry shows PR size up 51.3\%, median review duration up about 5$\times$, weekly deployments down 11.7\%~\cite{b61}; LinearB observes AI-generated PRs wait 4.6$\times$ longer to be picked up but review 2$\times$ faster once picked up---reviewers skim rather than read~\cite{b69}. By $E \cdot \tau$: size $+51\%$ ($\times 1.51$), feedback delay $+400\%$ ($\times 5$), effective risk up $1.51 \times 5 \approx 7.6\times$.

Hence the first principle of continuous improvement in the AI era: \textbf{ensure batch discipline before introducing agents; otherwise agents only amplify existing batch problems}. Not conservatism but a direct corollary of \eqref{eq:37}---the direction of an amplifier's output is set by the sign of its input.

\subsection{Review Decisions: An Attention-Allocation Protocol}\label{subsec:triage}

Review is where the $V$ component is executed and the minimal feedback loop of Section~\ref{subsec:batch-discipline}'s discipline---but review bandwidth is shrinking under triple pressure: defect detection approaches zero past about 400 lines per review~\cite{b54} (the $\gamma \ge 1$ diseconomy, i.e., \eqref{eq:29} is not a linear budget); AI raises PR size 51.3\% and median review duration about 5$\times$~\cite{b61}; reviewers skim AI-generated PRs rather than read them~\cite{b69}. Practitioner consensus is epitomized by Blake Smith's hierarchy of review value~\cite{b76}: team alignment (mental models kept in sync as the system evolves) first; correctness, design discussion, and bug-finding next; style consistency last and to be automated away. His pre-coding checklist (priority, team consensus, decomposability, testability) and PR-description requirements answer ``what should review look at.'' But that hierarchy is \textbf{unbudgeted}---it assumes infinite attention and does not answer ``when bandwidth is short, who is reviewed first, and how deeply.'' This section adds that layer with the model's ex-ante structural signals: before review opens, $P(\text{dispersion})$, $\Phi$, touched-unit count, and size are already computable, so review can move from ``same depth for every MR'' to \textbf{structural-risk triage}.

The hierarchy of~\cite{b76} maps one-to-one onto model coordinates: the alignment layer = placement and dispersion (a feature scattered over $k$ units means $k$ mental models to synchronize---the alignment cost is $\Phi$'s organizational face); the correctness layer = acceptance cost $V$ (\eqref{eq:52}, superlinear in $\lvert \mathrm{Mod}\rvert$); the design-discussion layer = placement options $\lvert \Omega\rvert$ and R$2'$ narrowing; the style layer = the automated fitness functions of Table~\ref{tab:fitness} (lowest in the hierarchy, first to leave human attention). The mapping's meaning: \textbf{upward movement in the review hierarchy is triggered by structural signals}---the closer the signal to the alignment layer, the costlier the review and the more it should go to seniors and design discussion; signals staying below the correctness layer without shape anomalies are covered by machine checks plus sampling. The triage protocol is Table~\ref{tab:triage}.

\begin{table}[t]
\centering
\footnotesize
\caption{Review triage protocol: structural signals, tiers, actions, and deliverables.}
\label{tab:triage}
\begin{tabular}{p{2.1cm}p{4.5cm}p{3.8cm}p{4.2cm}}
\toprule
Tier & Trigger (ex-ante computable) & Review action & Must accompany the MR \\
\midrule
T0 machine + sampling & single existing unit, no new landing site, size $\le$ local single-merge P50, no R$3'$ anomaly, empty design surface ($\zeta = 1$) & fitness functions check automatically; humans sample periodically; \textbf{covers placement dimension only, does not judge correctness} & --- \\
T1 standard review & has story key, no structural trigger; if $\zeta \ge 2$, the change must be additive & single reviewer, focus on correctness and tests; multi-unit synchronized and keyless merges carry a ``per-unit review, cross-unit consistency'' focus & test evidence \\
T2 deep review + placement discussion & R$1'$ triggered, or prospective landing count $\varphi + \lvert\text{new units}\rvert$ over the band's P90, or a breaking change with $\zeta \ge 2$ & senior review, focus moved up to the alignment layer & \textbf{placement rationale}: $\Omega$ candidates, why this one, synchronization plan for other sites---the PR description promoted to a decision record; a breaking change additionally carries a \textbf{compatibility record} (the intermediate states of expand-contract, rollback script, list of readers and writers), and for $\zeta = 3$ the backfill scope and a reconciliation plan \\
T3 decompose first & size over the gate (local P90 may only tighten the configured cap), or a keyed merge expanding footprint to $\ge 3$ units at once, or $\zeta = 3$ with the deployment-script count past the step ($\ge 8$) & return to be split along placement units before review---finer review is not the cure for an unreviewable shape (Proposition~13) & decomposition plan (split along placement units) \\
\bottomrule
\end{tabular}
\end{table}

The protocol's three semantic rules were forced out by full-history replays on real systems and are each corollaries of earlier results. \textbf{First, the two-instrument epistemology}: the size gate and the $\Phi$ budget cannot share one quantile logic---$\Phi$ has no cross-system universal law (Section~\ref{subsec:limitations}, item 5: power-law fits unstable across repositories), so its budget can only be a local quantile; whereas the collapse of detection with review size~\cite{b54} is a cognitive bound that does not move with team habits, so the size gate is an externally calibrated absolute cap, and the local P90 may only tighten it, never loosen it (take $\min(\mathrm{P90}, \text{cap})$)---otherwise, on a population of uniformly large MRs, a quantile budget detects nothing (baseline drift). \textbf{Second, attribution asymmetry}: the ``split along units'' prescription presupposes author-side packing, so multi-unit T3 needs feature-key attribution (including new units, or a feature's first landing)---the isomorphic generalization of R$1'$'s feature-key requirement; once a feature is scattered, routine synchronization merges are atomic (splitting them creates the silent-inconsistency sites of \eqref{eq:46a}, Proposition~9); keyless multi-unit merges (release-train roll-on residue) cannot be told apart---neither can execute the decomposition prescription, so both go to T1 with the per-unit review focus. \textbf{Third, degeneration is reported explicitly}: when the file-count distribution degenerates (P90 $=$ P50), a pure-quantile size gate flags almost every merge; the threshold then takes P50$+1$ to keep the ladder intact, and the degeneration is reported as an explicit state---the same governance pattern as the calibration layer's dispersion-label self-check (alarm at base rate $\ge 0.90$; Section~\ref{subsec:limitations}, item 5 (viii)): detect and report, never silently.

The protocol also needs a fourth rule, forced out by the level of Definition~2. The criteria of Table~\ref{tab:four-layers} and the four tiers above looked only at size and placement, whereas the design surface is knowable ex ante: DDL archived by requirement number in the script repository and content scans of ORM entities and mappers give $\zeta$ and the compatibility direction before a merge opens for review. The rule has three points: T0 requires an empty design surface; a breaking change goes to at least T2 whatever its bulk and must carry a compatibility record with the MR---data contracts placing responsibility for compatibility on the provider side are the same principle written on the data side~\cite{b84}; and a $\zeta = 3$ change whose degree of change is past the step goes to T3. On this dimension there is also one minimal structural rule: the data platform's current layering rules prescribe, by table-name prefix, which layer each layer may read, constraining the direction of cross-layer calls while placing no limit at all on ``same-layer tables reading same-layer tables''---the 15-hop chain of Section~\ref{subsec:data-lineage} grew exactly this way without triggering any rule; a bound on same-layer chain length (4, the 95th percentile of the DIM and DWS layers) stops its growth.

The protocol also corrects an implicit corollary of~\cite{b76}. ``Scalpel over cleaver'' (many small over few large) aligns with small-batch discipline (Section~\ref{subsec:batch-discipline}), but the regime law adds a constraint: the main driver of dispersion probability is $\log \mathrm{nMR}$ ($\beta = 0.93$; Section~\ref{subsec:limitations}, item 5 (vi))---decomposing along the wrong dimension (cutting one feature into $N$ cross-unit MRs) raises dispersion probability. The correct rule is \textbf{split along placement units, with landing sites closed inside the existing unit set}---R$2'$'s narrowing precedes splitting. Small batches and anti-dispersion thus mesh: reversible small steps that stamp out a new landing site at every step are no longer reversible.

The protocol has been replayed over the full history of three real systems that took no part in its design (each tier assignment used only information available before that merge; file-count quantiles computed over already-adjudicated merges only). First, a 3-repository, 523-merge backend + frontend system (locally calibrated $\tau = 0.548$): T3 took 15.9\% (88\% of it triggered by the size gate); features landing in T2/T3 at least once ended heavily dispersed 73.7\% of the time versus 39.1\% for controls (lift 1.89, in the 1.87/1.88 lineage of the R$1'$ guardrail replays (see Section~\ref{subsec:limitations}, item 5 (vii)/(viii))); in that system, any feature that triggered the $\Phi$-budget alarm has every subsequent merge routed to T2 whether or not it adds a landing site---the placement rationale becomes a hard gate. Second, a 60-repository, 15,063-merge multi-line system (cold start from the pooled prior): T3 took 19.7\%, pooled lift 4.2---but the multi-unit-expansion triggers are coupled to the outcome construction (merges introducing new units lie on the causal path to the final $N_1$) and must be read separately; the independent sub-instrument triggered by the size gate alone has a separate lift of 3.2 (triggered 88.2\% versus control 27.5\%). Third, the data-warehouse script repository (1,226 mainline merges, business-subject units, locally calibrated $\tau = 0.393$): T0 took 12.0\% and T3 11.1\%. Features triggered by placement signals lie inside the dispersion label by construction (90.7\%, $n = 43$), a reading with no independent information; the informative part is its complement---features triggered by the size gate alone ended heavily dispersed 16.0\% of the time ($n = 25$), no different from the 16.7\% ($n = 72$) of those that never entered T2/T3. In this repository the size of a merge does not foreshadow dispersion, and all of triage's enrichment comes from the placement signals. All three readings follow the paired-reporting discipline of~\cite{b75}: triage enriches ``merges that truly deteriorate afterwards,'' and its cost (T2 deep-review hours, T3 return-induced delivery delay) must be accounted in pairs on the deploying system; triage does not change the validity boundary of the signals---they measure placement risk, not defect rate (the three-instrument null result of Section~\ref{subsec:limitations}, item 5). At this point the placement rules of Section~\ref{subsec:decision-view} gain their runtime dual: \textbf{the same signals constrain agents at placement time and allocate human attention at review time.}

\subsection{Operationalizing the Improvement Loop}\label{subsec:improvement-loop}

The mechanisms chain into an executable weekly cycle (Table~\ref{tab:weekly-cycle}). Its structure is standard negative-feedback control: measure--compare--adjust--remeasure; the crux is that \textbf{feedback delay must be shorter than the time constant of complexity growth}.

\begin{table}[t]
\centering
\small
\caption{The weekly cycle of complexity governance.}
\label{tab:weekly-cycle}
\begin{tabular}{p{2.2cm}p{4.6cm}p{3.6cm}p{2.6cm}}
\toprule
Step & Action & Output & When \\
\midrule
1 Measure & compute the four axis increments (Table~\ref{tab:budget-metrics}) & this period's $\Delta S, \Delta K, \Delta A, \Delta E$ & fixed weekly \\
2 Compare & compare with budget $B(t)$ & axes in overrun identified & same \\
3 Attribute & locate the changes and modules producing the increment & hot list (sorted by $\Delta C$) & on overrun \\
4 Select operator & choose O1--O5 per Table~\ref{tab:layer-bottleneck} & intervention plan & same \\
5 Budget it & book the intervention into next period's capacity & repayment iteration & iteration planning \\
6 Verify & remeasure next period; confirm axis values fall back & closed-loop evidence & next period \\
\bottomrule
\end{tabular}
\end{table}

On step 3's ``sort by $\Delta C$'': the model yields not a total score but a \textbf{ranking}. This matches Arcan's practice---the architectural debt index can rank but not convict~\cite{b70}. The reason: the weights of \eqref{eq:32} are team-dependent, so absolute values are meaningless, but within one team the relative ranking is stable.

\section{Discussion}\label{sec:discussion}

\subsection{Answers to the Four Research Questions}\label{subsec:rq-answers}

\textbf{RQ1 (Unification).} Yes. With expected change cost as the currency, the four traditions become projections of one object at different levels: the measurement tradition captures $W$ and part of $V$; the conceptual tradition, the state term and lower bound of $M$; the cognitive tradition, the size term of $M$; the structural tradition, $R$. The four architectural paradigms become special cases of a constrained graph-partitioning problem, differing only in boundary-crossing cost and constraint set. The unification is not a compromise: it delivers each theory's \textbf{domain of applicability}---every metric discriminates within its component and is invalid across components.

\textbf{RQ2 (Derivation).} Yes, with five testable propositions: constraints as negentropy (Proposition~2); the net-benefit condition of constraints (Proposition~3); the MDL criterion for normalization (Proposition~4); aggregate boundaries turning verification from multiplication to addition (Theorem~1); and the upfront reduction of code branch complexity by data constraints (Proposition~5). Theorem~1 deserves emphasis: the benefit of aggregate boundaries sits in \textbf{verification}, not understanding---correcting a common misreading: DDD's value is not ``prettier code'' but ``less to guarantee.''

\textbf{RQ3 (Solving).} Yes. Three hard constraints decide solvability; per-step reliability back-inferred from public benchmarks, $p \approx 0.83$ (early 2025) to $0.965$ (2026), is compatible with the three graded readings of SWE-bench-Live (Section~\ref{subsec:compatibility}); the four strata and five operators give an executable configuration. The most important engineering conclusion is \eqref{eq:35}: \textbf{autonomy pays only when the relative gain in per-step reliability exceeds the relative growth in steps}---which is why ``more autonomous'' is often worse.

\textbf{RQ4 (Evolution).} Yes. The dynamics \eqref{eq:37} give the stock--flow--depreciation structure, and Proposition~6 reproduces the tendency form of Lehman's second law; AI's role is located as ``changing coefficients, not structure,'' explaining ``locally simpler, globally more coupled''; the complexity budget and fitness functions give executable compensation.

\subsection{Dialogue with Existing Debates}\label{subsec:debates}

\para{On the essential/accidental debate.} Under Definition~5, the Brooks--Moseley disagreement becomes an empirical question: how high is the ratio $C_{\mathrm{ess}}/C$. We do not adjudicate it, but note why the debate has been fruitless---neither side gave a decision procedure, and a decision procedure requires (a) an explicit change distribution $\Delta$, (b) a formalized partition space $\mathcal{P}$, (c) additivity of cost. Absent any of the three, ``essential'' remains rhetoric.

A byproduct is a restatement of ``silver bullet.'' Brooks's arithmetic: if accidental work is at most nine-tenths of all work, eliminating all of it yields no order-of-magnitude gain~\cite{b7}. In our framework, the case $C_{\mathrm{acc}}/C < 0.9$. And AI's effect falls mainly on accidental cost ($W$, $L$, part of $V$)---by Brooks's arithmetic, destined to fall short of an order of magnitude. The empirics agree: METR measured $-19\%$, not $-90\%$; Cui et al.\ $+26\%$, not tenfold. \textbf{Brooks's forty-year-old arithmetic still holds}---the conclusion this paper least wants to admit, and must.

\para{On Lehman's laws.} Proposition~6 gives the precise form of the second law and its boundary: the law holds when $\mathbb{E}[\Delta K] > 0$. If an organization continuously decouples and deduplicates so that $\mathbb{E}[\Delta K] \le 0$, then $\mathrm{d}C/\mathrm{d}t$ can be non-positive. This explains Herraiz et al.'s finding that the laws are tendencies, not necessities~\cite{b5}. The cloud-native replication supports the same reading: microservice systems' architectural complexity keeps growing over a 2.5-year longitudinal track, with all indicators co-evolving~\cite{b71}. Splitting boundaries does not abolish growth; it changes its shape.

\para{On the DDD controversy.} The equation ``one bounded context equals one service'' was never endorsed by Evans or Vernon; our framework explains why: a context is a semantic boundary, a service a deployment boundary---different dimensions, and their alignment is only a heuristic~\cite{b36}. Theorem~1 gives a more reliable criterion: decide boundaries by comparing $(\lvert S_A\rvert - 1)(\lvert S_B\rvert - 1) V_{\mathrm{unit}}$ against $C_{\mathrm{saga}} - V_{\mathrm{coord}}$ (Eq.~\eqref{eq:20}), not by domain name.

\subsection{Practical Implications}\label{subsec:implications}

For organizations, the conclusions compress to six.

\para{First, measure the four axes before discussing architecture.} Most teams' ``architecture discussions'' lack a common currency and degenerate into preference contests. The four axes supply independently measurable coordinates, so discussion can converge on ``which axis is over budget, which operator treats it.''

\para{Second, configure by stratum; do not fit all tasks with one architecture.} $\Lambda_1$ single-turn; $\Lambda_2$ deterministic funnel; $\Lambda_3$ human--agent pairing with centralized verification; $\Lambda_4$ human-led. Any vision of a ``unified agent platform'' pays at one end or the other.

\para{Third, put refactoring into the budget, not the culture.} A falling refactoring share is the leading indicator of \eqref{eq:37} turning positive, with consequences surfacing 12--24 months later. Delayed visibility means spontaneous managerial attention will not catch it; only a mechanism will.

\para{Fourth, fix batch discipline before introducing agents.} The amplifier effect means AI magnifies existing batch problems; the product of PR size and feedback delay is a more reliable leading indicator than ``AI adoption rate.''

\para{Fifth, triage review bandwidth by structural signals, not first-come-first-reviewed.} Review bandwidth is doubly diluted in the AI era~\cite{b61,b69}; the triage protocol of Section~\ref{subsec:triage} reserves scarce senior attention for the alignment layer (T2 placement rationale, T3 decompose-first) and hands structurally untriggered merges to standard review and sampling---noting that ``decompose more'' is itself constrained by the regime law: split along placement units, with landing sites closed inside the existing set.

\para{Sixth, first ask which design surface a change lands on.} The change level (Definition~2) is decidable before a merge opens for review, and it changes not the duration of a single surface but how many surfaces a requirement must touch: in the requirement pool of the authors' institution, each additional business-side card of a requirement with a data-pipeline change moves the cycle from 13 to 34 days, while at the same total count such a requirement is almost exactly as long as a plain-code one. Taking level and compatibility direction into triage (Section~\ref{subsec:triage}), giving requirements a surface budget banded by level (\eqref{eq:55}), and bounding the length of same-layer dependency chains are three inexpensive things. For data warehouses, the difficulty lies not in layering but in the depth of same-layer chaining compounded by multiple copies of the same logic---that is what should be measured and governed.

\subsection{Limitations}\label{subsec:limitations}

The model has five structural limitations requiring future work.

\para{First, $p$ is treated as constant.} Compatibility point 3 of Section~\ref{subsec:compatibility} shows $p$ is a function of ambiguity $A$. Writing $p = p(A, \text{context quality}, \text{task type})$ would be more accurate but would forfeit analytic solvability. A compromise is stratified empirical values of $p$ (by $\Lambda_1$--$\Lambda_4$) rather than one global constant.

\para{Second, the linearity assumption of costs.} Equation~\eqref{eq:1} assumes the five components add, which holds locally and fails past a ``cliff''---Carson Gross's observation is that complexity does not add; this paper routes around it via cost additivity, at the price of ignoring inter-component interactions (e.g., high coupling worsens the diseconomy of verification scale, i.e., $\gamma$ in \eqref{eq:8} rising with $K$). This is the model's largest current simplification.

\para{Third, the feasible partition set $\mathcal{P}(G)$ is hard to enumerate.} The infimum in Definition~5 is in principle a combinatorial-optimization problem; in practice only approximations. $C_{\mathrm{ess}}$ can be estimated, not computed exactly. Our remedy is to use modularity and decoupling level as quality proxies for feasible partitions---approximate, not exact.

\para{Fourth, the $\Phi$ and $\Theta$ factors are not yet empirically calibrated.} The dispersion-decay term \eqref{eq:46b} and the overlap-serialization terms \eqref{eq:48a}--\eqref{eq:48c} of Section~\ref{subsec:phi-theta} give mechanism and direction, but the coefficients $d$, $\omega_{\Theta}$, $\nu_{\Theta}$, $\tau_{\Theta}$ and the desynchronization rate $r$ are theoretical settings, not fitted from real clone distributions or PR-collision logs. In particular, the no-repair sticky form of \eqref{eq:45} overestimates the debt stock as team discipline rises---once an organization enforces ``every change synchronizes all sites,'' $Z(t)$ converges to the repair steady state $(\Phi - 1)(1 - r)/(1 - r + r')$ rather than saturating at $\Phi - 1$. The $\Phi$/$\Theta$ sections should therefore be read as proposing \textbf{hypotheses awaiting calibration}, not established laws; their complementarity with $K_{\mathrm{sem}}$ and $H$ also needs large-scale replication.

\begin{figure}[t]
\centering
\includegraphics[width=\columnwidth]{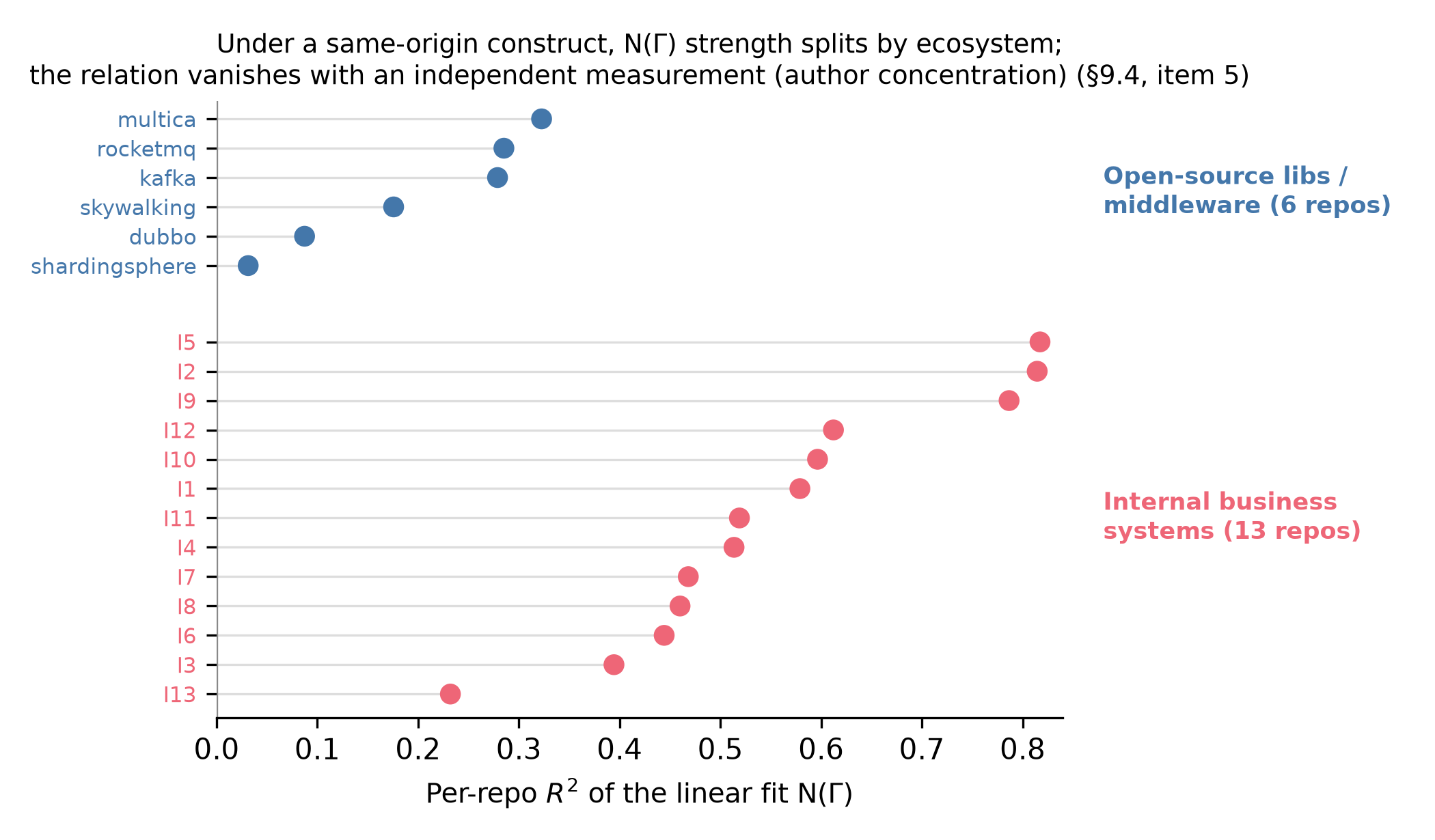}
\caption{Two-ecosystem stratification: per-repository $R^2$ of the linear fit N($\Gamma$), internal business systems versus open-source libraries/middleware.}
\label{fig:eco}
\end{figure}

\begin{figure}[t]
\centering
\includegraphics[width=0.85\columnwidth]{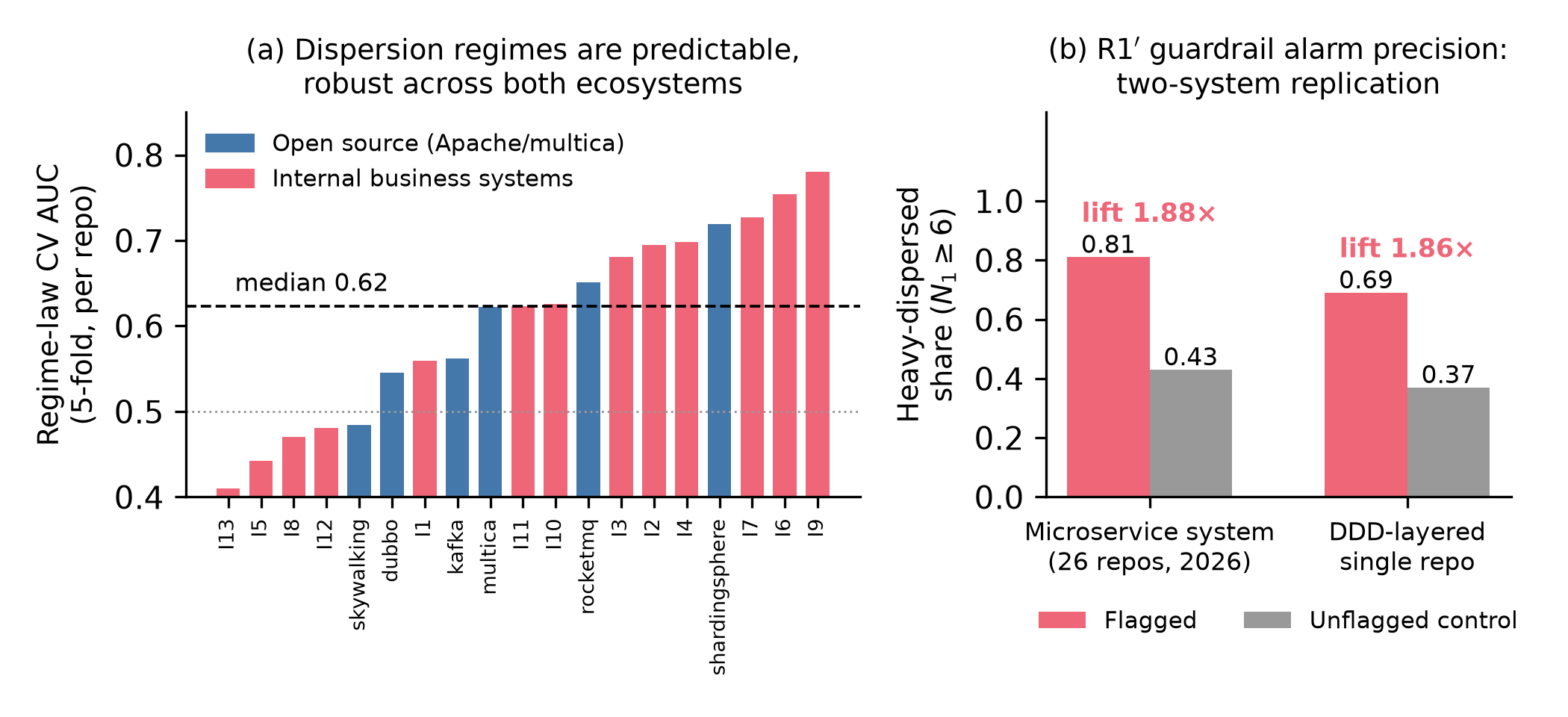}
\caption{Regime-law per-repository CV AUC (left) and the two-system replication of R$1'$ guardrail alarm precision (right).}
\label{fig:regime}
\end{figure}

\para{Fifth, dynamic cohesion $\Gamma$ and the placement-debt recurrence face higher measurement bars.} Definitions~15--16 and Propositions~11--13 of Section~\ref{subsec:maintenance-decision} are internally consistent but face three hurdles. (1) $\Gamma(F, t)$ and $\lvert \Omega(F)\rvert$ drift with module ownership and responsibility creep and are currently approximated only heuristically (module-membership analysis, LCOM time series), lacking an accepted continuous measurement. (2) The recurrence \eqref{eq:49}--\eqref{eq:50} of Proposition~11 assumes the cohesion-optimal module $m^{*}$ is knowable, but $m^{*}$ is usually unknowable ex ante and can only be back-inferred from realized change costs, lending $\rho_{\mathrm{place}}$'s calibration a retrospective element. (3) Equation~\eqref{eq:51} of Proposition~12 ties $N$, $D$, $\Phi$ to $\Gamma$, but $N_{\mathrm{spread}}$, $D_{\mathrm{spread}}$, $\Phi_{\max}$ are system-dependent upper-bound parameters requiring per-system calibration; more fundamentally, the linear interpolation in $(1 - \Gamma)$ is one convenient choice connecting two endpoints---the true $N(\Gamma)$, $D(\Gamma)$, $\Phi(\Gamma)$ may well be concave, convex, or sigmoid; the functional shape is itself open and must be settled by fitting real repository time series. The author has completed two methodological pilots: one on the authoring institution's internal systems (34 Java backend repositories, 9,727 merged changes, 2,355 feature units, spanning three product families; private data used only for pipeline validation, not as calibration evidence), and one on six Apache open-source projects (dubbo, rocketmq, kafka, skywalking, shardingsphere, zookeeper; 55,139 merged changes, 18,786 issue-linked feature units, 2013--2026, publicly reproducible). Preliminary results across the 19 fittable repositories: (i) the direction that $N$ is monotone non-increasing in $\Gamma$ holds without exception; (ii) the strength of the $N(\Gamma)$ relation is context-dependent---linear-fit $R^2$ of 0.44--0.82 for internal business systems (coarse module boundaries, feature-level units) dropping sharply to 0.03--0.32 for open-source libraries/middleware (fine modules, issue-level units, design-time modularity, strong review), indicating that the engineering-type axis ``libraries/middleware versus business systems'' jointly with module granularity and feature granularity moderates how much of $N$ $\Gamma$ explains; (iii) the linear interpolation is consistently rejected on internal systems (relative to a power function, $\Delta$AIC of $-2$ to $-42$; scatter steps; the ``partially cohesive'' middle range is sparsely populated) but is project-dependent on open source (kafka clearly rejects; the rest tie or mildly prefer)---so the shape of \eqref{eq:51} remains open, and the ``hollow middle'' should be read as a context-specific finding of internal systems; (iv) the coupling of $\Phi$ with $\Gamma$ is near zero in both ecosystems (open-source linear $R^2 \le 0.09$, several negative)---the dominant upstream of landing counts is feature size, so $\Phi_{\max}$ must be stratified by feature size to be calibratable, or $\Phi$'s upstream should be revised to the two factors $\Gamma$ and size; (v) replacing $\Gamma$ by author concentration, which is independent of the module distribution, makes the $N(\Gamma)$ relation vanish across all repositories ($R^2$ uniformly negative)---the module-entropy version of the relation cannot be excluded from being a construct artifact sharing origin with $N$; the empirical test of \eqref{eq:51} is premised on an independently valid measurement of $\Gamma$; and a paired before/after test on long-lived features ($\ge 180$ days; 51 cases, all open source) found no systematic $\Gamma$ decline---the drift dynamics of Proposition~12 are untestable at feature granularity and must be tested on module-level time series across features. (vi) Beyond these negative results, \textbf{the placement regime itself is predictable}: a logistic model with change count and author concentration as covariates predicts the dispersion regime ($N_1 \ge 3$) on the 19 repositories with cross-validated AUC median 0.62 and pooled leave-one-repository-out transfer AUC 0.63 (change count $\beta = 0.93 \pm 0.07$; author concentration $\beta = -0.61 \pm 0.16$)---the latter a cross-dimensional prediction from the organizational dimension to a structural outcome, providing the empirical basis for the thresholding of R$1'$/R$2'$ in Section~\ref{subsec:decision-view}; meanwhile the power-law fit of $\Phi$ on change count is unstable across repositories ($R^2$ median 0.09), so $\Phi$ governance uses a local quantile budget rather than a global cap. (vii) The regime law was then tested out-of-sample on a complete microservice system that never participated in fitting (74 repositories, 2,882 feature units, spanning common layer, business layer, and frontend): the frozen pooled coefficients transfer at AUC median 0.586 (Java business repositories 0.60--0.85; frontend repositories about 0.51), nearly identical to the local refit's 0.592---direct evidence that the two-tier calibration architecture's ``cold-start prior is usable''; the same test found 33\% of features dispersed across $\ge 2$ repositories, highly concentrated in shared-entity and common-layer repositories---every placement into the common layer is the main entry point of the dispersion regime, which fixes where the R$1'$ guardrail deploys; frontend repositories predict weakly, so the application protocol requires local recalibration before enabling thresholds. A subsequent guardrail replay drill then produced the first positive result for decision validity: replaying the R$1'$ rule of Section~\ref{subsec:decision-view} over all 2026 merge requests of 26 Java business repositories (using only pre-merge history and frozen pooled coefficients), the guardrail fired 164 times in ten months at local base rate $\tau = 0.38$; features of flagged ``new-module placements'' ended heavily dispersed ($N_1 \ge 6$) 0.81 of the time versus 0.43 for unflagged controls (lift 1.88; 1.64 by the upper tercile of landing counts)---that is, the alarms genuinely enriched placements that later deteriorated, though this remains correlational evidence (the model identifies dispersion risk, not the causal effect of placement). The mechanical coupling of the outcome construction must also be noted: R$1'$ triggers on ``new-module placement,'' and the new landing itself counts into $N_1$, so the enrichment reading carries an accounting component; the clean outcome is ``subsequent new landings after excluding the triggering merge's own landing,'' and that recomputation, together with the synchronization-cost validity test, ranks first among future work (falsifiable prediction F3). (viii) The decision protocol was then deployed end to end on a DDD-layered single repository that took part in no fitting (402 mainline merges, 2023--2026; of the 402 merges, 383 [95.3\%] carry a requirement key in the branch name, aggregating to 142 story-features, 138 entering the fit after business-package unitization), exposing a third normative structure: when Maven modules are themselves architectural layers (adapter/application/domain/infrastructure), the module-level dispersion label fully degenerates (94\% of features with nMR $\ge 2$ cross $\ge 3$ modules)---layer crossing is norm, not dispersion, isomorphic to the frontend operationalization ``layer crossing doesn't count; only crossing pages does.'' After re-operationalizing the placement unit as business-package segments (stripping the repository-wide common package prefix and module-name segment; skipping technical boilerplate packages like dto/service/mapper), the main driver of the regime law reproduced in the same direction (local refit $\beta_1 = +0.69 \pm 0.53$ versus pooled 0.93; $\beta_{\mathrm{GA}}$ not significant at $n = 75$---another instance of ``magnitudes do not extrapolate''), and the guardrail replay's alarm precision replicated the corpus result: flagged features ended heavily dispersed 0.69 versus 0.37 unflagged (lift 1.87), nearly identical to the 1.88 of (vii). Decision validity holding across ``different systems, different unit operationalizations'' is the most direct robustness evidence to date for this validity criterion; accordingly, the application protocol adds a deployment self-check---the calibration layer must detect dispersion-label degeneration (alarm at base rate $\ge 0.90$ and require unit re-operationalization), implemented in the companion artifact. (ix) The fourth operationalization appears on a repository type with no service code---the data-warehouse script repository: scripts are named after their target table, the placement unit is the business subject in that name (\texttt{layer\_domain\_subject}), and crossings between layers do not count. The 1,226 mainline merges (2023--2026) group into 275 requirements, 140 of which enter the fit. The local refit gives $\beta_1 = +0.89 \pm 0.34$ and $\beta_{\mathrm{GA}} = -0.90 \pm 0.53$, the same in direction and close in magnitude to the pooled 0.93 and $-0.61$ (bootstrap 95\% intervals 0.28--1.52 and $-1.50$ to $-0.35$); the median AUC over 200 repeats of 5-fold cross-validation is 0.63, and the cold transfer of the frozen pooled coefficients reaches 0.67, not below the local refit---the two-tier calibration (Section~\ref{subsec:method-evidence}) holds once more on a repository type far from the service ecosystem; refitted on history truncated at August 2026, the coefficients are $+0.86$ and $-0.70$. The composition of the label was checked under four alternative labellings---the layer as unit, requirements with bulk landings removed, rare units dropped, synchronization scripts not counted---with $\beta_1$ between $+0.57$ and $+1.06$ and $\beta_{\mathrm{GA}}$ between $-1.08$ and $-0.85$, never a sign change; when synchronization scripts are not counted the positives fall from 55 to 26, i.e., more than half of the dispersion in this repository is the multiple-copy shape of Section~\ref{subsec:data-lineage}. The guardrail replay's alarm enrichment is 0.82 against 0.31 (22 versus 118 features), but the top-tercile threshold for ``heavy'' in this repository is exactly 3 and coincides with the dispersion label, so that reading contains bookkeeping and is not offered as independent evidence. One point runs opposite to (viii): the layers do not degenerate here (67.5\% of landed merges cross one layer; with layers as units the base rate would be 43\%), so not counting layers is a normative choice, not an empirical necessity. A single repository with 140 calibration units: nothing beyond the coefficient directions should be extrapolated. Figure~\ref{fig:eco} summarizes the ecosystem stratification of per-repository $N(\Gamma)$ linear-fit strength (corresponding to (ii)/(v)); Figure~\ref{fig:regime} gives the regime law's within-repository predictive power and the R$1'$ guardrail's alarm precision replicated on two systems (corresponding to (vi)--(viii)).

\para{Sixth, the evidence for change grading comes from a single institution, and levels are decided by rules.} The $\zeta$ of Definition~2 and the readings of Table~\ref{tab:level-components}, Section~\ref{subsec:data-lineage}, and Table~\ref{tab:level-compat} come from a multi-system requirement pool of the authors' institution (12,848 requirements, 6,990 leaf cards) and from the data-platform script repository: the samples are large, but the process, toolchain, and layering conventions are those of one organization; the conclusions---in particular the budget values ``8 scripts'' and ``same-layer chain length 4''---should be read as direction and order of magnitude, with thresholds recalibrated by each team against its own distribution. The level of a leaf card is decided by the role markers of the card title; the 866 cards without a role marker did not enter the combination analysis; $\zeta = 2$ is under-identified at the requirement level (162 parent requirements), so its readings are conservative. The stage dates on the cards are maintained by the individual teams and are not fully consistent in meaning; ``0 days from submission for test to test completion'' may indicate that there is no separate testing step, or merely that completion was recorded the same day. Only completed parent requirements were counted, a survivorship bias. The lineage was parsed from the SQL syntax trees of the script repository and was not cross-checked against the scheduler's own lineage; the graph contains only offline SQL processing jobs, with real-time jobs and cross-engine synchronization excluded. The merge-level readings (Section~\ref{subsec:data-lineage}, item 5 (ix), and the third system of Section~\ref{subsec:triage}) read names only: about 18\% of the scripts land in no unit because their names carry no table, 15\% of the merges carry no requirement key, and synchronization scripts are recognized by engine directory and naming markers---all heuristics. Finally, $b$ of \eqref{eq:55} and the floors of Table~\ref{tab:level-compat} are first calibrations without out-of-sample tests; Proposition~14 is a definitional derivation whose empirical content (prediction F6) awaits testing against data-quality tickets.

\para{The duality of validity criteria.} Testing this model should report two kinds of validity, neither substitutable for the other. \textbf{Fit validity} measures agreement between model predictions and observations, graded above by the pilots; \textbf{decision validity} measures whether acting by the model-derived rules (R$1'$--R$3'$ of Section~\ref{subsec:decision-view}) is no worse than historical decisions---the second acceptance line for agent deployment. The author has run five retrospective tests on the corpus (marginal cost after landing-site expansion; debt signatures; size-matched concentrated/dispersed cost trajectories; defect-fix rates attributed by file overlap; and explicit requirement linkage from issue tracking): direction without exception (19/19 repositories; the direction itself is entailed by the definitions and is reported as a pipeline-consistency check, not counted again as evidence), but the \textbf{feature-level ``dispersion $\to$ quality decay'' was a null result under all three instruments} (diff size, title-prefix attribution, and explicit tracker linkage; the explicit-linkage subsample: 392 features, $\rho = -0.05$; limited by about 60\% requirement labeling of MRs, 12\% linkage coverage, low power). Two readings are possible and both must be recorded: dispersion's cost exists as silent inconsistency (Proposition~9's mechanism operating at site granularity) without showing up in feature-level defect rates---defect counts too coarse an instrument; or, equally seriously, the positive feature-level association genuinely does not exist in this corpus, and the empirical applicability of \eqref{eq:46b} should correspondingly narrow to site granularity. Distinguishing them needs site-level quality telemetry. More fundamentally, the guardrails' and triage's currency of justification need not pass through defect rates: the $\rho_{\Phi} (\Phi - 1) \sigma_{\mathrm{recon}}$ of \eqref{eq:46a} is a \textbf{pure cost proposition}---a dispersed feature touches $\Phi - 1$ extra sites per change and pays extra synchronization and reconciliation effort. It is directly measurable on existing git telemetry (per-story merge counts, cross-repository MRs, review-latency slopes for dispersed versus single-site features, controlling for size) and more proximate than defect rates. Until that test completes, R$1'$--R$3'$ and T2/T3 triage are normatively qualified as ``change-organization risk predictors'' (placement risk + synchronization cost), with \eqref{eq:46b}'s quality decay kept as a mechanism hypothesis awaiting calibration. The two validities differ in scope: the pilots' combined reading is---\textbf{directions and relative orderings are robust across both elite open source and internal business systems (19/19); magnitudes and shapes are population-dependent}. Hence the operational commitment: direction and ordering extrapolate; magnitudes do not; the latter must be recalibrated per deploying system under the two-tier architecture of Section~\ref{subsec:method-evidence}. Section~\ref{subsec:maintenance-decision} should accordingly be read as ``a formal framework, not yet calibrated, for module-placement decisions and debt governance,'' not a ready-made scale. This criterion has a runtime-domain precedent: Uber's failover architecture~\cite{b75} governs the runtime dual of the same structural problem---declared service tiers do not equal effective tiers; low-priority services with fail-close dependencies that propagate downstream errors verbatim become de facto critical-path (of its 620 billion weekly RPCs, about half flow from high to low priority, their Table 2)---governed by a three-layer deterministic pipeline of runtime correlation, static analysis, and canary-regression gates, with ``general-purpose large-scale fail-open auto-authentication'' explicitly listed as open. Our statistical guardrail is that authentication problem's \textbf{probabilistic route in the change domain}: rather than proving each placement safe, it gives an auditable decision line via local calibration, quantile budgets, and alarm enrichment (lift); the price is accepting the correlational boundary recorded in (vii). UFA also models the reporting discipline of decision validity---benefits and costs published in pairs (core-trip availability 99.97\% reported together with a first-hour eviction-rate peak about twice baseline); our lift results should be read likewise as ``alarms enriched true deterioration,'' whose costs (review burden, post-alarm delivery delay) must be accounted in pairs on the deploying system. The burden's order of magnitude can be booked now: 164 triggers / 10 months / 26 repositories $\approx 0.63$ triggers per repository-month, with 81\% of the alarmed group ending heavily dispersed---each trigger costs one T2 deep review or one T3 return; the sign of net benefit depends on the ratio of that cost to the expected synchronization cost of ``avoiding one heavy dispersion,'' whose numerator is exactly what the synchronization-cost test above will measure. The replay evidence for Section~\ref{subsec:triage}'s review triage follows the same discipline: triggers coupled to the outcome construction (multi-unit expansion) must be reported separately from the independent instrument (the size gate)---for the 60-repository system, pooled lift 4.2 versus the independent sub-instrument's 3.2; on the data-warehouse script repository the independent sub-instrument is null (0.96), recorded as such.

\para{Falsifiable predictions.} To turn ``unification'' from a definitional claim into an empirical commitment, eight falsifiable predictions with their refutation conditions---observing the condition refutes the component, with no immunity channels:

\begin{itemize}
\item \textbf{F1 (reliability compounding).} Controlling for task difficulty, end-to-end success decays exponentially in serial steps ($R \approx p^n$). If success is independent of $n$ or non-exponential on step-annotated real agent trajectories, \eqref{eq:26} and the calibration of $p$ fail.
\item \textbf{F2 (regime-law extrapolation).} Frozen pooled coefficients transfer at AUC $\ge 0.55$ on systems that did not participate in fitting (the two tested ecosystems: 0.586 and 0.63; the data-warehouse script repository: 0.67). If new system classes fall systematically to near 0.5, the two-tier calibration architecture and R$1'$ thresholding fail.
\item \textbf{F3 (decoupled guardrail enrichment).} Using ``subsequent new landings after excluding the triggering merge's own landing'' as the outcome, the flagged group remains enriched over controls. If the enrichment disappears, the guardrail reading is an accounting effect rather than prediction, and R$1'$ and T2/T3 triage fail.
\item \textbf{F4 (independent validity of $\Gamma$).} Measuring $\Gamma$ from non-module-entropy sources, the $N(\Gamma)$ relation should hold. If it vanishes (a replication of (v) with module entropy), Proposition~12 and \eqref{eq:51} degenerate into construct artifacts.
\item \textbf{F5 (sufficiency of Theorem 2).} If tasks with all four constraints met, decidable specifications, and deterministic verification environments still fail systematically without a human loop, then ``stepwise correct implies whole correct'' is broken by planning error, and Theorem~2 contracts to a pure necessary-condition set.
\item \textbf{F6 (the verification gap of pipeline changes).} After release, data-pipeline requirements show a higher share of data problems (wrong metric definitions, failed reconciliation) than plain-code requirements of the same size---because their verification is not in the testing step (median 0 days from submission for test to test completion). If data-quality tickets show no difference between the two, ``externalized verification'' in Proposition~14 is merely a convention of recording stage dates and should be withdrawn.
\item \textbf{F7 (the step in the degree of change).} Once the deployment-script count of a warehouse requirement exceeds 8, the overdue rate shows a step (here 90.6\% against 63\%--75\%), replicated in other periods and other teams. If the step disappears, or the threshold moves with team capacity, 8 should be read as a budget calibrated per team rather than a fixed value.
\item \textbf{F8 (slower version growth after flattening).} After merging the level-by-level roll-up into one GROUPING SETS job and computing the extended dimension tables directly from base tables, the version numbers of this group of tasks grow markedly more slowly than before (the monthly jobs are now at 15--17), and one change of a metric definition is made in one place. If the growth rate is unchanged after the merge, the attribution of maintenance difficulty to ``same-layer chaining plus multiple copies'' is refuted.
\end{itemize}

\section{Threats to Validity}\label{sec:threats}

\para{Construct validity.} Does operationalizing complexity as ``change cost'' lose something essential? Two things: complexity's independence as a \textbf{design attribute} (a highly complex system that never changes has zero change cost, yet calling it ``not complex'' offends intuition), and complexity's first-person character as \textbf{cognitive experience} (Ousterhout's ``reader's view'' reduced to a time measurement). Our defense: engineering decisions care exactly about change cost, not complexity per se; a system that never changes indeed poses no engineering problem. The defense has a boundary---valid for systems under long-term evolution, invalid for one-shot deliveries.

\para{Internal validity.} The back-inference of Section~\ref{subsec:calibration} depends on step-count estimates, which come from action-count anchors and are extrapolated via \eqref{eq:31p}; neither has been independently validated against agent trajectories. This is the paper's most fragile link. Three mitigations: the estimates of $\hat{p}$ come from readings on four benchmarks at three points in time (0.75 [Verified], 0.83 [Live], 0.91 [Pro, 2025], 0.965 [Pro, 2026]), rising monotonically with model generation---a systematic bias in the step anchors would shift all readings together, but cannot explain the cross-benchmark relative change; the absolute back-inferred value does not matter, the \textbf{relative change} (0.83 $\to$ 0.965) is what the paper uses; steps can be calibrated directly wherever trajectory data exist (recording agents' actual action sequences)---the most direct follow-up work.

\para{External validity.} Calibration data concentrate on Python, open source, English issues. Industrial settings differ in three ways: more private codebases, hence harder retrieval (SWE-bench Pro's commercial private set 5--8 points below the public set); fuzzier acceptance criteria (missing crisp issue descriptions); heavier compliance and review constraints. All three point the same way---lower $p$ and higher $n$ in industry, hence a narrower solvable region. The paper's strata thresholds should be read as \textbf{optimistic upper bounds}.

\para{Data validity.} Several 2026 data points come from vendor self-measurements or non-peer-reviewed industry reports (GitClear, Faros, DORA 2026), already marked as weak evidence. More serious is benchmark validity itself: SWE-bench Verified stopped being reported in February 2026 because 59.4\% of hard problems had substantive defects and contamination allowed gold patches to be reproduced from task IDs~\cite{b48}. Our countermeasures: prefer contamination-resistant benchmarks (SWE-bench-Live monthly refresh; SWE-bench Pro's private set) and randomized controlled experiments (METR, Peng, Cui), and always annotate harness and difficulty distribution when citing scores. Even so, any inference taking ``resolution rate'' as input should be considered provisional.

\para{Construct and internal validity of the grading evidence.} Table~\ref{tab:level-components}, \eqref{eq:55}, and Section~\ref{subsec:data-lineage} use the stage dates of requirement cards as a proxy for cost, with no effort data (3\% filled in) to confirm them; levels and compatibility directions are decided by rules (role markers of card titles, content scans of scripts and entities), without systematic human annotation; after controlling for business-side card count, the parent requirements with a data-pipeline change number only 63, 49, and 89, and the magnitudes are not stable across the two versions of role assignment (the direction is). We therefore use these readings only for direction and ordering, not for extrapolating magnitudes, and treat the thresholds as initial values awaiting calibration by each team.

\para{A self-reference to note.} This paper's writing itself used AI-assisted retrieval and organization. By the analysis of Section~\ref{subsec:ai-imbalance}, that raises the risk of semantic coupling (duplicated statements, source confusion). All key numbers have therefore been traced to primary sources; the untraceable were excluded (see the appendix), and misattributions in the literature are flagged. This self-reference is not a disclaimer but a reminder: this paper's methodological claims apply equally to its own production.

\section{Conclusion}\label{sec:conclusion}

This paper began from one observation: software complexity research speaks four incommensurable languages; engineering practice chose the most computable one; and large-sample empirics have shown that language loses discriminative power on the ``bad'' side. Meanwhile, coding agents have turned ``how complex is this code'' from an academic question into a daily engineering decision---because it decides ``can it be handed over.''

Our answer redefines complexity as \textbf{change cost}: not a property of the system but of the ``system--change--executor'' triple. The definition is not new (Ousterhout already said complexity is what ``makes software hard to understand and modify''), but once formalized it yields several non-trivial consequences.

First, the essential/accidental debate acquires a decision procedure for the first time: essential complexity is the infimum of change cost over all feasible architectural partitions. Second, the four architectural paradigms become solutions of one graph-partitioning problem under different constraints, so ``which architecture is better'' is ill-posed until constraints are fixed. Third, the classic rules of data modeling (constraints, normalization, aggregate boundaries, expand-contract) receive a unified cost-theoretic reading, with Theorem~1 locating the benefit of aggregate boundaries in verification rather than understanding. Fourth, the capability boundary of agents receives a structural explanation: not ``the model isn't smart enough'' but the arithmetic of $p^n$---at per-step reliability 0.83, a 20-step task succeeds 2.4\% of the time, and zero was measured (stratum sizes undisclosed; read as non-refuting; see Section~\ref{subsec:calibration}). Fifth, the AI-era pattern of ``locally simpler, globally more coupled'' is located in the combined force of an unmodeled component (semantic coupling) and a suppressed offset (refactoring). Sixth, once changes are graded by the design surface they touch, the level changes how many surfaces a requirement must touch, not the duration of a single surface; and the difficulty of data pipelines lies not in layering but in the depth of same-layer chaining compounded by multiple copies of the same logic---layers account for only 3 of the 15 hops.

Most important is the less pleasant conclusion. Brooks did the arithmetic in 1986: if accidental work is at most nine-tenths of the total, eliminating all of it yields no order-of-magnitude gain. Forty years later, AI works mainly on accidental cost, and the measured results are numbers between $-19\%$ and $+56\%$, not tenfold. \textbf{The absence of a silver bullet is not a failure of engineering capability but a result of arithmetic.} Admitting this redirects attention to where the leverage really is---not making tools smarter, but making tasks smaller, more verifiable, and more reversible.

If this paper has one actionable conclusion, it is this: \textbf{governing complexity is not lowering complexity, but keeping it where it can be paid for---and paying, continuously.}

\appendix
\section{Circulating Claims Explicitly Excluded}\label{sec:appendix-excluded}

The following figures circulated widely in the 2023--2026 literature and industry reports but could not be traced to verifiable primary research; this paper does not use them as evidence. They are listed so readers can recognize them.

\begin{table}[h]
\centering
\footnotesize
\caption{Circulating claims excluded from this paper.}
\begin{tabular}{p{4.5cm}p{2.9cm}p{4.9cm}}
\toprule
Circulating claim & Usual attribution & Reason for exclusion \\
\midrule
``42\% of organizations merge microservices back into larger deployment units'' & CNCF 2025 survey & no public link to the primary report; multiple secondhand articles share near-identical wording \\
``Microservice teams spend 35\% more time debugging'' & DZone 2024 & no primary source \\
``Monoliths are 40\% faster than microservices / microservices cost 3.75--6$\times$ more'' & multi-source analyses & no concrete provenance \\
``DDD improves modularity 20--35\% and reduces coupling 15--25\%'' & none & suspected generative-summary artifact \\
``Amazon abandons microservices'' & retelling of the Prime Video case & the original case consolidated components \emph{within} a single service; the scope is heavily exaggerated \\
``Ousterhout gives complexity = dependencies $\times$ obscurity'' & retelling of \emph{A Philosophy of Software Design} & the book's form is the linear weighted sum $C = \sum c_p t_p$; no product appears \\
\bottomrule
\end{tabular}
\end{table}

\section{Notation}\label{sec:appendix-symbols}

\begin{table}[h]
\centering
\footnotesize
\caption{Core symbols of the model.}
\label{tab:symbols-core}
\begin{tabular}{p{3.3cm}p{5.8cm}p{6.0cm}}
\toprule
Symbol & Meaning & Typical measurement \\
\midrule
$G = (V, E, w)$ & code-unit dependency graph & static analysis, bytecode parsing \\
$P$ & architectural partitioning & directory structure, module declarations \\
$\Delta$, $\delta$ & change distribution; single change & version history \\
$L, M, W, V, R$ & locate, model, write, verify, ripple costs & time measurement or proxies \\
$C_\theta(\Delta, G, P)$ & complexity (expected change cost) & sum over the five components \\
$C_{\mathrm{ess}}$, $C_{\mathrm{acc}}$ & essential, accidental complexity & infimum via partition optimization \\
$S, K, A, E$ & size, coupling, semantic, evolution axes & metrics listed in Table~\ref{tab:metrics-mapping} \\
$W_{\mathrm{eff}}, p, q, a_{\mathrm{ver}}$ & effective context, per-step reliability, retrieval hit rate, verification coverage & benchmark back-inference, experiment \\
$n(\delta)$ & serial step count & estimated by Eq.~\eqref{eq:31p} or trajectory calibration \\
$N(\delta)$, $D(\delta)$ & interface participation count; call/crossing depth & static call graphs, distributed tracing~\cite{b72} \\
$c_{\mathrm{hop}}$, $c_{\mathrm{ver}}$ & per-hop understanding token cost; per-hop verification cost & context analysis, trace sampling \\
$\kappa_{ND}$, $u_{\mathrm{cross}}$ & coefficient and unit of the $N \cdot D$ cross term & calibrated from \eqref{eq:42}, \eqref{eq:43} \\
$\Phi(\delta)$ & implementation dispersion (landing count) & duplicate/bypass detection, clone analysis \\
$\Theta(\delta)$ & change modification-set overlap & concurrent PR overlap, git collision \\
$Z(t)$ & expected silently inconsistent sites & estimated from \eqref{eq:45} over change count \\
$\sigma_{\mathrm{recon}}, d, \omega_{\Theta}, \nu_{\Theta}, \tau_{\Theta}$ & reconciliation scope; decay/overlap coefficients & calibrated from \eqref{eq:46a}--\eqref{eq:46b}, \eqref{eq:48a}--\eqref{eq:48c} \\
$K_{\mathrm{sem}}$ & semantic coupling (duplication rate) & duplicate-block detection \\
$\Omega(F)$ & option space of placements (modules where $F$ can reasonably sit) & module-ownership analysis, organizational constraints \\
$\Gamma(F, t)$ & feature cohesion (dynamic variable, 0--1) & module-ownership concentration, LCOM time series~\cite{b3} \\
$\mathrm{Debt}(F, t)$ & present value of placement debt (outstanding) & recurrence \eqref{eq:49}--\eqref{eq:50} \\
$\rho_{\mathrm{place}}, \rho_{\mathrm{reloc}}, \alpha_{\mathrm{debt}}$ & placement-debt generation, clearing, and surcharge coefficients & calibrated from \eqref{eq:49}--\eqref{eq:50} \\
$N_{\mathrm{spread}}, D_{\mathrm{spread}}, \Phi_{\max}$ & $N$/$D$/$\Phi$ upper bounds as $\Gamma \to 0$ & calibrated from \eqref{eq:51} \\
\bottomrule
\end{tabular}
\end{table}

\begin{table}[h]
\centering
\footnotesize
\caption{Decision-level, empirical, and change-grading symbols.}
\label{tab:symbols-decision}
\begin{tabular}{p{3.3cm}p{5.8cm}p{6.0cm}}
\toprule
Symbol & Meaning & Typical measurement \\
\midrule
$\mathrm{nMR}, \mathrm{GA}, N_1, \tau, \beta_0$--$\beta_2$ & empirical-layer symbols: per-feature merge count, author concentration, feature landing count, regime base rate, and regime-law coefficients (Section~\ref{subsec:limitations} item 5; Section~\ref{subsec:decision-view}) & git merge history aggregated by requirement key \\
$\gamma_{\mathrm{mod}}$ & module-count exponent of acceptance cost ($\ge 1$) & cross-module integration-test combination counts~\cite{b3} \\
$\lvert \mathrm{Mod}(\delta)\rvert$ & number of modules touched by the change & git diff module count \\
$\zeta(\delta)$ & change level: 1 plain code, 2 persistent-data schema, 3 data pipeline (Definition~2, Eq.~\eqref{eq:53}) & content decision on artifacts: ORM entities, mappers, DDL, script repository \\
$\zeta(R)$, $\lvert \mathrm{surf}(R)\rvert$, $b(\cdot)$ & level of a requirement (the highest), design-surface count, surface budget banded by level (Definition~17) & count of development leaf cards; $b$ calibrated per team \\
$\mathrm{Down}(\delta)$, $\mathrm{Back}(\delta)$, $\mathrm{Cons}(\delta)$ & downstream jobs in the lineage; historical partitions to recompute; downstream consumers (Proposition~14) & lineage graph (parsed from SQL syntax trees) \\
$\rho_{\mathrm{bf}}$, $V_{\mathrm{recon}}$, $t_{\mathrm{sched}}$, $t_{\mathrm{run}}$, $t_V$ & backfill coefficient, cost of one reconciliation, scheduler wait, running time, verification-completion time & first calibration, to be calibrated per team \\
$\Lambda_{\zeta}(\zeta, \mathrm{compat})$ & stratum floor by level $\times$ compatibility direction (Eq.~\eqref{eq:58}, Table~\ref{tab:level-compat}) & ex-ante decision of $\zeta$ and compat \\
$\mathbf{1}\{\cdot\}$ & indicator function (1 if the condition holds) & --- \\
\bottomrule
\end{tabular}
\end{table}

\end{document}